\documentclass[10pt,twocolumn,letterpaper]{article}
\usepackage[pagenumbers]{cvpr}
\usepackage{colortbl}
\usepackage{xr}

\usepackage{amsmath,amsfonts,bm}

\def\eqref#1{equation~\ref{#1}}

\def\1{\bm{1}}

\DeclareMathAlphabet{\mathsfit}{\encodingdefault}{\sfdefault}{m}{sl}
\SetMathAlphabet{\mathsfit}{bold}{\encodingdefault}{\sfdefault}{bx}{n}

\newcommand{\E}{\mathbb{E}}

\newcommand{\R}{\mathbb{R}}

\usepackage{amsthm}
\usepackage{graphicx,booktabs}
\usepackage{tabularx}
\usepackage{algorithm,algorithmic}
\usepackage{placeins}
\newenvironment{compactalg}{\small\raggedright}{}
\newtheorem{theorem}{Theorem}[section]
\newtheorem{lemma}[theorem]{Lemma}

\newtheorem{assumption}{Assumption}[section]
\newtheorem{remark}[theorem]{Remark}

\newcommand{\D}{\mathcal{D}}

\newcommand{\normF}[1]{\|#1\|_{\mathrm{F}}}
\newcommand{\normnuc}[1]{\|#1\|_{*}}
\newcommand{\normop}[1]{\|#1\|_{\mathrm{op}}}
\newcommand{\inner}[2]{\langle #1, #2 \rangle}
\newcommand{\tr}{\mathrm{tr}}
\newcommand{\SVD}{\mathrm{SVD}}

\definecolor{cvprblue}{rgb}{0.21,0.49,0.74}
\usepackage[pagebackref,breaklinks,colorlinks,allcolors=cvprblue]{hyperref}
\hypersetup{hypertexnames=false,pdfauthor={},pdfsubject={},pdfkeywords={}}

\ifdefined\MainPaperOnly
    \IfFileExists{supplement.aux}
        {\externaldocument[][nocite]{supplement}}
        {
\newlabel{app:common}{{A}{1}{\texorpdfstring {\hskip -1em.~}{}Common Notation and Lemmas}{section*.1}{}}
\newlabel{app:common@cref}{{[section][1][]A}{[1][1][]1}{}{}{}}
\newlabel{eq:sync-transport}{{S1}{1}{\texorpdfstring {\hskip -1em.~}{}Common Notation and Lemmas}{equation*.2}{}}
\newlabel{eq:sync-transport@cref}{{[equation][1][]S1}{[1][1][]1}{}{}{}}
\newlabel{eq:sync-overwrite}{{S2}{1}{\texorpdfstring {\hskip -1em.~}{}Common Notation and Lemmas}{equation*.3}{}}
\newlabel{eq:sync-overwrite@cref}{{[equation][2][]S2}{[1][1][]1}{}{}{}}
\newlabel{lem:rsvd}{{A.1}{1}{RSVD compression bounds}{lemma*.4}{}}
\newlabel{lem:rsvd@cref}{{[lemma][1][]A.1}{[1][1][]1}{}{}{}}
\newlabel{eq:rsvd-compressor-definition}{{S3}{1}{RSVD compression bounds}{equation*.5}{}}
\newlabel{eq:rsvd-compressor-definition@cref}{{[equation][3][]S3}{[1][1][]1}{}{}{}}
\newlabel{eq:rsvd-tail}{{S4}{2}{RSVD compression bounds}{equation*.6}{}}
\newlabel{eq:rsvd-tail@cref}{{[equation][4][]S4}{[1][1][]2}{}{}{}}
\newlabel{eq:rsvd-precisions}{{S5}{2}{RSVD compression bounds}{equation*.7}{}}
\newlabel{eq:rsvd-precisions@cref}{{[equation][5][]S5}{[1][1][]2}{}{}{}}
\newlabel{eq:rsvd-gamma2}{{S6}{2}{RSVD compression bounds}{equation*.8}{}}
\newlabel{eq:rsvd-gamma2@cref}{{[equation][6][]S6}{[1][2][]2}{}{}{}}
\newlabel{eq:rsvd-uplink-residual}{{S7}{2}{RSVD compression bounds}{equation*.9}{}}
\newlabel{eq:rsvd-uplink-residual@cref}{{[equation][7][]S7}{[1][2][]2}{}{}{}}
\newlabel{eq:rsvd-downlink-residual}{{S8}{2}{RSVD compression bounds}{equation*.10}{}}
\newlabel{eq:rsvd-downlink-residual@cref}{{[equation][8][]S8}{[1][2][]2}{}{}{}}
\newlabel{eq:rsvd-gamma1}{{S9}{2}{RSVD compression bounds}{equation*.11}{}}
\newlabel{eq:rsvd-gamma1@cref}{{[equation][9][]S9}{[1][2][]2}{}{}{}}
\newlabel{eq:rsvd-comparison-matrix}{{S10}{2}{\texorpdfstring {\hskip -1em.~}{}Common Notation and Lemmas}{equation*.12}{}}
\newlabel{eq:rsvd-comparison-matrix@cref}{{[equation][10][]S10}{[1][2][]2}{}{}{}}
\newlabel{eq:rsvd-truncation-bound}{{S11}{2}{\texorpdfstring {\hskip -1em.~}{}Common Notation and Lemmas}{equation*.13}{}}
\newlabel{eq:rsvd-truncation-bound@cref}{{[equation][11][]S11}{[1][2][]2}{}{}{}}
\newlabel{eq:rsvd-conditional-square}{{S12}{2}{\texorpdfstring {\hskip -1em.~}{}Common Notation and Lemmas}{equation*.14}{}}
\newlabel{eq:rsvd-conditional-square@cref}{{[equation][12][]S12}{[1][2][]2}{}{}{}}
\newlabel{eq:rsvd-conditional-error}{{S13}{2}{\texorpdfstring {\hskip -1em.~}{}Common Notation and Lemmas}{equation*.15}{}}
\newlabel{eq:rsvd-conditional-error@cref}{{[equation][13][]S13}{[1][2][]2}{}{}{}}
\newlabel{eq:rsvd-contraction}{{S14}{3}{\texorpdfstring {\hskip -1em.~}{}Common Notation and Lemmas}{equation*.16}{}}
\newlabel{eq:rsvd-contraction@cref}{{[equation][14][]S14}{[1][3][]3}{}{}{}}
\newlabel{eq:a1-aggregate}{{S15}{3}{\texorpdfstring {\hskip -1em.~}{}Common Notation and Lemmas}{equation*.17}{}}
\newlabel{eq:a1-aggregate@cref}{{[equation][15][]S15}{[1][3][]3}{}{}{}}
\newlabel{eq:rsvd-server-conditional}{{S16}{3}{\texorpdfstring {\hskip -1em.~}{}Common Notation and Lemmas}{equation*.18}{}}
\newlabel{eq:rsvd-server-conditional@cref}{{[equation][16][]S16}{[1][3][]3}{}{}{}}
\newlabel{eq:a1-sync-chain}{{S17}{3}{\texorpdfstring {\hskip -1em.~}{}Common Notation and Lemmas}{equation*.19}{}}
\newlabel{eq:a1-sync-chain@cref}{{[equation][17][]S17}{[1][3][]3}{}{}{}}
\newlabel{lem:common-descent}{{A.2}{3}{Muon descent inequality}{lemma*.20}{}}
\newlabel{lem:common-descent@cref}{{[lemma][2][]A.2}{[1][3][]3}{}{}{}}
\newlabel{eq:common-statement}{{S18}{3}{Muon descent inequality}{equation*.21}{}}
\newlabel{eq:common-statement@cref}{{[equation][18][]S18}{[1][3][]3}{}{}{}}
\newlabel{eq:common-inner-expansion}{{S19}{3}{\texorpdfstring {\hskip -1em.~}{}Common Notation and Lemmas}{equation*.22}{}}
\newlabel{eq:common-inner-expansion@cref}{{[equation][19][]S19}{[1][3][]3}{}{}{}}
\newlabel{eq:common-nuclear-lb}{{S20}{4}{\texorpdfstring {\hskip -1em.~}{}Common Notation and Lemmas}{equation*.23}{}}
\newlabel{eq:common-nuclear-lb@cref}{{[equation][20][]S20}{[1][4][]4}{}{}{}}
\newlabel{eq:common-cross-bounds}{{S21}{4}{\texorpdfstring {\hskip -1em.~}{}Common Notation and Lemmas}{equation*.24}{}}
\newlabel{eq:common-cross-bounds@cref}{{[equation][21][]S21}{[1][4][]4}{}{}{}}
\newlabel{eq:common-gap-decomp}{{S22}{4}{\texorpdfstring {\hskip -1em.~}{}Common Notation and Lemmas}{equation*.25}{}}
\newlabel{eq:common-gap-decomp@cref}{{[equation][22][]S22}{[1][4][]4}{}{}{}}
\newlabel{eq:common-inner-lb}{{S23}{4}{\texorpdfstring {\hskip -1em.~}{}Common Notation and Lemmas}{equation*.26}{}}
\newlabel{eq:common-inner-lb@cref}{{[equation][23][]S23}{[1][4][]4}{}{}{}}
\newlabel{eq:common-assembled}{{S24}{4}{\texorpdfstring {\hskip -1em.~}{}Common Notation and Lemmas}{equation*.27}{}}
\newlabel{eq:common-assembled@cref}{{[equation][24][]S24}{[1][4][]4}{}{}{}}
\newlabel{lem:common-drift}{{A.3}{5}{Bounded local model drift}{lemma*.28}{}}
\newlabel{lem:common-drift@cref}{{[lemma][3][]A.3}{[1][4][]5}{}{}{}}
\newlabel{lem:sync-norm-bridge}{{A.4}{5}{Synchronization upload norm}{lemma*.30}{}}
\newlabel{lem:sync-norm-bridge@cref}{{[lemma][4][]A.4}{[1][5][]5}{}{}{}}
\newlabel{eq:sync-norm-bridge}{{S26}{5}{Synchronization upload norm}{equation*.31}{}}
\newlabel{eq:sync-norm-bridge@cref}{{[equation][25][]S25}{[1][5][]5}{}{}{}}
\newlabel{app:fedlimuon}{{B}{6}{\texorpdfstring {\hskip -1em.~}{}Convergence Analysis of FedLiMuon with Exact SVD}{section*.33}{}}
\newlabel{app:fedlimuon@cref}{{[section][2][]B}{[1][6][]6}{}{}{}}
\newlabel{lem:app-nonvr-momentum-disagreement}{{B.1}{6}{Client momentum disagreement}{lemma*.34}{}}
\newlabel{lem:app-nonvr-momentum-disagreement@cref}{{[lemma][1][]B.1}{[1][6][]6}{}{}{}}
\newlabel{eq:app-nonvr-momentum-unrolled}{{S26}{7}{\texorpdfstring {\hskip -1em.~}{}Convergence Analysis of FedLiMuon with Exact SVD}{equation*.35}{}}
\newlabel{eq:app-nonvr-momentum-unrolled@cref}{{[equation][26][]S26}{[1][6][]7}{}{}{}}
\newlabel{eq:app-nonvr-grad-diff}{{S27}{7}{\texorpdfstring {\hskip -1em.~}{}Convergence Analysis of FedLiMuon with Exact SVD}{equation*.36}{}}
\newlabel{eq:app-nonvr-grad-diff@cref}{{[equation][27][]S27}{[1][7][]7}{}{}{}}
\newlabel{eq:app-nonvr-term-I}{{S28}{7}{\texorpdfstring {\hskip -1em.~}{}Convergence Analysis of FedLiMuon with Exact SVD}{equation*.37}{}}
\newlabel{eq:app-nonvr-term-I@cref}{{[equation][28][]S28}{[1][7][]7}{}{}{}}
\newlabel{eq:app-nonvr-rsvd-bound}{{S29}{7}{\texorpdfstring {\hskip -1em.~}{}Convergence Analysis of FedLiMuon with Exact SVD}{equation*.38}{}}
\newlabel{eq:app-nonvr-rsvd-bound@cref}{{[equation][29][]S29}{[1][7][]7}{}{}{}}
\newlabel{eq:app-nonvr-term-II}{{S30}{8}{\texorpdfstring {\hskip -1em.~}{}Convergence Analysis of FedLiMuon with Exact SVD}{equation*.39}{}}
\newlabel{eq:app-nonvr-term-II@cref}{{[equation][30][]S30}{[1][7][]8}{}{}{}}
\newlabel{eq:app-nonvr-momentum-final}{{S31}{8}{\texorpdfstring {\hskip -1em.~}{}Convergence Analysis of FedLiMuon with Exact SVD}{equation*.40}{}}
\newlabel{eq:app-nonvr-momentum-final@cref}{{[equation][30][]S30}{[1][8][]8}{}{}{}}
\newlabel{lem:app-nonvr-momentum-error}{{B.2}{8}{Averaged momentum estimation error}{lemma*.41}{}}
\newlabel{lem:app-nonvr-momentum-error@cref}{{[lemma][2][]B.2}{[1][8][]8}{}{}{}}
\newlabel{eq:app-nonvr-error-repaired}{{S31}{8}{Averaged momentum estimation error}{equation*.42}{}}
\newlabel{eq:app-nonvr-error-repaired@cref}{{[equation][31][]S31}{[1][8][]8}{}{}{}}
\newlabel{eq:nonvr-sync-transition}{{S32}{9}{\texorpdfstring {\hskip -1em.~}{}Convergence Analysis of FedLiMuon with Exact SVD}{equation*.43}{}}
\newlabel{eq:nonvr-sync-transition@cref}{{[equation][32][]S32}{[1][8][]9}{}{}{}}
\newlabel{eq:app-nonvr-gap-expansion}{{S33}{9}{\texorpdfstring {\hskip -1em.~}{}Convergence Analysis of FedLiMuon with Exact SVD}{equation*.44}{}}
\newlabel{eq:app-nonvr-gap-expansion@cref}{{[equation][33][]S33}{[1][9][]9}{}{}{}}
\newlabel{thm:nonvr}{{B.3}{11}{FedLiMuon convergence}{theorem*.45}{}}
\newlabel{thm:nonvr@cref}{{[theorem][3][2]B.3}{[1][11][]11}{}{}{}}
\newlabel{eq:app-nonvr-bound}{{S34}{11}{FedLiMuon convergence}{equation*.46}{}}
\newlabel{eq:app-nonvr-bound@cref}{{[equation][34][]S34}{[1][11][]11}{}{}{}}
\newlabel{eq:app-nonvr-cancellation}{{S35}{12}{\texorpdfstring {\hskip -1em.~}{}Convergence Analysis of FedLiMuon with Exact SVD}{equation*.47}{}}
\newlabel{eq:app-nonvr-cancellation@cref}{{[equation][35][]S35}{[1][12][]12}{}{}{}}
\newlabel{eq:nonvr-certified-horizon}{{S36}{12}{\texorpdfstring {\hskip -1em.~}{}Convergence Analysis of FedLiMuon with Exact SVD}{equation*.48}{}}
\newlabel{eq:nonvr-certified-horizon@cref}{{[equation][36][]S36}{[1][12][]12}{}{}{}}
\newlabel{app:convergence}{{C}{12}{\texorpdfstring {\hskip -1em.~}{}Convergence Analysis of \texorpdfstring {FedLiMuon$^+$}{FedLiMuon+} Under Regular Noise}{section*.49}{}}
\newlabel{app:convergence@cref}{{[section][3][]C}{[1][12][]12}{}{}{}}
\newlabel{lem:app-vr-storm}{{C.1}{12}{Client momentum disagreement}{lemma*.50}{}}
\newlabel{lem:app-vr-storm@cref}{{[lemma][1][]C.1}{[1][12][]12}{}{}{}}
\newlabel{eq:app-vr-momentum-bound}{{S37}{13}{Client momentum disagreement}{equation*.51}{}}
\newlabel{eq:app-vr-momentum-bound@cref}{{[equation][36][]S36}{[1][12][]13}{}{}{}}
\newlabel{eq:app-vr-contrast-weight}{{S37}{13}{Client momentum disagreement}{equation*.52}{}}
\newlabel{eq:app-vr-contrast-weight@cref}{{[equation][37][]S37}{[1][13][]13}{}{}{}}
\newlabel{eq:app-vr-storm-recursion}{{S38}{13}{\texorpdfstring {\hskip -1em.~}{}Convergence Analysis of \texorpdfstring {FedLiMuon$^+$}{FedLiMuon+} Under Regular Noise}{equation*.53}{}}
\newlabel{eq:app-vr-storm-recursion@cref}{{[equation][38][]S38}{[1][13][]13}{}{}{}}
\newlabel{eq:app-vr-momentum-recursion}{{S39}{13}{\texorpdfstring {\hskip -1em.~}{}Convergence Analysis of \texorpdfstring {FedLiMuon$^+$}{FedLiMuon+} Under Regular Noise}{equation*.54}{}}
\newlabel{eq:app-vr-momentum-recursion@cref}{{[equation][39][]S39}{[1][13][]13}{}{}{}}
\newlabel{eq:app-vr-coupled-drift}{{S40}{13}{\texorpdfstring {\hskip -1em.~}{}Convergence Analysis of \texorpdfstring {FedLiMuon$^+$}{FedLiMuon+} Under Regular Noise}{equation*.55}{}}
\newlabel{eq:app-vr-coupled-drift@cref}{{[equation][40][]S40}{[1][13][]13}{}{}{}}
\newlabel{eq:app-vr-batch-variance}{{S41}{14}{\texorpdfstring {\hskip -1em.~}{}Convergence Analysis of \texorpdfstring {FedLiMuon$^+$}{FedLiMuon+} Under Regular Noise}{equation*.56}{}}
\newlabel{eq:app-vr-batch-variance@cref}{{[equation][40][]S40}{[1][14][]14}{}{}{}}
\newlabel{eq:app-vr-momentum-final}{{S41}{15}{\texorpdfstring {\hskip -1em.~}{}Convergence Analysis of \texorpdfstring {FedLiMuon$^+$}{FedLiMuon+} Under Regular Noise}{equation*.57}{}}
\newlabel{eq:app-vr-momentum-final@cref}{{[equation][41][]S41}{[1][14][]15}{}{}{}}
\newlabel{lem:app-vr-momentum-error}{{C.2}{15}{Averaged momentum estimation error}{lemma*.58}{}}
\newlabel{lem:app-vr-momentum-error@cref}{{[lemma][2][]C.2}{[1][15][]15}{}{}{}}
\newlabel{eq:app-vr-momentum-assembled}{{S42}{15}{Averaged momentum estimation error}{equation*.59}{}}
\newlabel{eq:app-vr-momentum-assembled@cref}{{[equation][42][]S42}{[1][15][]15}{}{}{}}
\newlabel{eq:vr-sync-transition}{{S43}{16}{\texorpdfstring {\hskip -1em.~}{}Convergence Analysis of \texorpdfstring {FedLiMuon$^+$}{FedLiMuon+} Under Regular Noise}{equation*.60}{}}
\newlabel{eq:vr-sync-transition@cref}{{[equation][43][]S43}{[1][16][]16}{}{}{}}
\newlabel{eq:vr-gap-expansion-repaired}{{S45}{16}{\texorpdfstring {\hskip -1em.~}{}Convergence Analysis of \texorpdfstring {FedLiMuon$^+$}{FedLiMuon+} Under Regular Noise}{equation*.62}{}}
\newlabel{eq:vr-gap-expansion-repaired@cref}{{[equation][45][]S45}{[1][16][]16}{}{}{}}
\newlabel{eq:sync-transport-variance}{{S46}{18}{\texorpdfstring {\hskip -1em.~}{}Convergence Analysis of \texorpdfstring {FedLiMuon$^+$}{FedLiMuon+} Under Regular Noise}{equation*.63}{}}
\newlabel{eq:sync-transport-variance@cref}{{[equation][46][]S46}{[1][17][]18}{}{}{}}
\newlabel{eq:sync-transport-column-sum}{{S47}{18}{\texorpdfstring {\hskip -1em.~}{}Convergence Analysis of \texorpdfstring {FedLiMuon$^+$}{FedLiMuon+} Under Regular Noise}{equation*.64}{}}
\newlabel{eq:sync-transport-column-sum@cref}{{[equation][47][]S47}{[1][18][]18}{}{}{}}
\newlabel{thm:vr}{{C.3}{19}{FedLiMuon$^+$ convergence}{theorem*.65}{}}
\newlabel{thm:vr@cref}{{[theorem][3][3]C.3}{[1][19][]19}{}{}{}}
\newlabel{eq:app-vr-bound}{{S48}{19}{FedLiMuon$^+$ convergence}{equation*.66}{}}
\newlabel{eq:app-vr-bound@cref}{{[equation][48][]S48}{[1][19][]19}{}{}{}}
\newlabel{eq:vr-certified-horizon}{{S49}{20}{\texorpdfstring {\hskip -1em.~}{}Convergence Analysis of \texorpdfstring {FedLiMuon$^+$}{FedLiMuon+} Under Regular Noise}{equation*.67}{}}
\newlabel{eq:vr-certified-horizon@cref}{{[equation][49][]S49}{[1][20][]20}{}{}{}}
\newlabel{app:ns-common}{{D}{20}{\texorpdfstring {\hskip -1em.~}{}Common Definitions and Lemmas for Newton--Schulz Updates}{section*.68}{}}
\newlabel{app:ns-common@cref}{{[section][4][]D}{[1][20][]20}{}{}{}}
\newlabel{eq:app-ns-direction-properties}{{S50}{20}{\texorpdfstring {\hskip -1em.~}{}Common Definitions and Lemmas for Newton--Schulz Updates}{equation*.69}{}}
\newlabel{eq:app-ns-direction-properties@cref}{{[equation][50][]S50}{[1][20][]20}{}{}{}}
\newlabel{eq:ns-iteration}{{S51}{20}{\texorpdfstring {\hskip -1em.~}{}Common Definitions and Lemmas for Newton--Schulz Updates}{equation*.70}{}}
\newlabel{eq:ns-iteration@cref}{{[equation][51][]S51}{[1][20][]20}{}{}{}}
\newlabel{lem:ns-direction}{{D.1}{21}{NS direction bounds}{lemma*.71}{}}
\newlabel{lem:ns-direction@cref}{{[lemma][1][]D.1}{[1][20][]21}{}{}{}}
\newlabel{eq:ns-direction-constants}{{S52}{21}{NS direction bounds}{equation*.72}{}}
\newlabel{eq:ns-direction-constants@cref}{{[equation][52][]S52}{[1][20][]21}{}{}{}}
\newlabel{eq:ns-remainders}{{S53}{21}{\texorpdfstring {\hskip -1em.~}{}Common Definitions and Lemmas for Newton--Schulz Updates}{equation*.73}{}}
\newlabel{eq:ns-remainders@cref}{{[equation][53][]S53}{[1][21][]21}{}{}{}}
\newlabel{lem:ns-descent}{{D.2}{21}{NS descent and model drift}{lemma*.74}{}}
\newlabel{lem:ns-descent@cref}{{[lemma][2][]D.2}{[1][21][]21}{}{}{}}
\newlabel{eq:ns-master}{{S54}{21}{NS descent and model drift}{equation*.75}{}}
\newlabel{eq:ns-master@cref}{{[equation][54][]S54}{[1][21][]21}{}{}{}}
\newlabel{eq:ns-one-step-descent}{{S55}{22}{\texorpdfstring {\hskip -1em.~}{}Common Definitions and Lemmas for Newton--Schulz Updates}{equation*.76}{}}
\newlabel{eq:ns-one-step-descent@cref}{{[equation][55][]S55}{[1][22][]22}{}{}{}}
\newlabel{eq:ns-adapted-step-bounds}{{S56}{23}{\texorpdfstring {\hskip -1em.~}{}Common Definitions and Lemmas for Newton--Schulz Updates}{equation*.77}{}}
\newlabel{eq:ns-adapted-step-bounds@cref}{{[equation][56][]S56}{[1][23][]23}{}{}{}}
\newlabel{lem:ns-compression}{{D.3}{23}{Accumulated compression error}{lemma*.78}{}}
\newlabel{lem:ns-compression@cref}{{[lemma][3][]D.3}{[1][23][]23}{}{}{}}
\newlabel{eq:ns-upload-bridge}{{S57}{23}{Accumulated compression error}{equation*.79}{}}
\newlabel{eq:ns-upload-bridge@cref}{{[equation][57][]S57}{[1][23][]23}{}{}{}}
\newlabel{eq:ns-compression-sum}{{S58}{23}{Accumulated compression error}{equation*.80}{}}
\newlabel{eq:ns-compression-sum@cref}{{[equation][58][]S58}{[1][23][]23}{}{}{}}
\newlabel{eq:ns-geometric-sums}{{S59}{23}{\texorpdfstring {\hskip -1em.~}{}Common Definitions and Lemmas for Newton--Schulz Updates}{equation*.81}{}}
\newlabel{eq:ns-geometric-sums@cref}{{[equation][59][]S59}{[1][23][]23}{}{}{}}
\newlabel{eq:ns-residual-bounds}{{S60}{23}{\texorpdfstring {\hskip -1em.~}{}Common Definitions and Lemmas for Newton--Schulz Updates}{equation*.82}{}}
\newlabel{eq:ns-residual-bounds@cref}{{[equation][60][]S60}{[1][23][]23}{}{}{}}
\newlabel{lem:ns-sampling}{{D.4}{25}{Initialization and gradient noise}{lemma*.83}{}}
\newlabel{lem:ns-sampling@cref}{{[lemma][4][]D.4}{[1][25][]25}{}{}{}}
\newlabel{eq:ns-initial-noise-bounds}{{S61}{25}{Initialization and gradient noise}{equation*.84}{}}
\newlabel{eq:ns-initial-noise-bounds@cref}{{[equation][61][]S61}{[1][25][]25}{}{}{}}
\newlabel{app:ns-base}{{E}{25}{\texorpdfstring {\hskip -1em.~}{}Convergence Analysis of FedLiMuon with Newton--Schulz}{section*.85}{}}
\newlabel{app:ns-base@cref}{{[section][5][]E}{[1][25][]25}{}{}{}}
\newlabel{lem:ns-base-disagreement}{{E.1}{25}{Client momentum disagreement}{lemma*.86}{}}
\newlabel{lem:ns-base-disagreement@cref}{{[lemma][1][]E.1}{[1][25][]25}{}{}{}}
\newlabel{eq:ns-D-base}{{S62}{25}{Client momentum disagreement}{equation*.87}{}}
\newlabel{eq:ns-D-base@cref}{{[equation][62][]S62}{[1][25][]25}{}{}{}}
\newlabel{ns-style-base-eq:app-nonvr-momentum-unrolled}{{S63}{26}{\texorpdfstring {\hskip -1em.~}{}Convergence Analysis of FedLiMuon with Newton--Schulz}{equation*.88}{}}
\newlabel{ns-style-base-eq:app-nonvr-momentum-unrolled@cref}{{[equation][63][]S63}{[1][26][]26}{}{}{}}
\newlabel{ns-style-base-eq:app-nonvr-grad-diff}{{S64}{26}{\texorpdfstring {\hskip -1em.~}{}Convergence Analysis of FedLiMuon with Newton--Schulz}{equation*.89}{}}
\newlabel{ns-style-base-eq:app-nonvr-grad-diff@cref}{{[equation][64][]S64}{[1][26][]26}{}{}{}}
\newlabel{ns-style-base-eq:app-nonvr-term-I}{{S65}{26}{\texorpdfstring {\hskip -1em.~}{}Convergence Analysis of FedLiMuon with Newton--Schulz}{equation*.90}{}}
\newlabel{ns-style-base-eq:app-nonvr-term-I@cref}{{[equation][65][]S65}{[1][26][]26}{}{}{}}
\newlabel{ns-style-base-eq:app-nonvr-rsvd-bound}{{S66}{26}{\texorpdfstring {\hskip -1em.~}{}Convergence Analysis of FedLiMuon with Newton--Schulz}{equation*.91}{}}
\newlabel{ns-style-base-eq:app-nonvr-rsvd-bound@cref}{{[equation][66][]S66}{[1][26][]26}{}{}{}}
\newlabel{ns-style-base-eq:app-nonvr-term-II}{{S67}{27}{\texorpdfstring {\hskip -1em.~}{}Convergence Analysis of FedLiMuon with Newton--Schulz}{equation*.92}{}}
\newlabel{ns-style-base-eq:app-nonvr-term-II@cref}{{[equation][67][]S67}{[1][26][]27}{}{}{}}
\newlabel{ns-style-base-eq:app-nonvr-momentum-final}{{S68}{27}{\texorpdfstring {\hskip -1em.~}{}Convergence Analysis of FedLiMuon with Newton--Schulz}{equation*.93}{}}
\newlabel{ns-style-base-eq:app-nonvr-momentum-final@cref}{{[equation][68][]S68}{[1][27][]27}{}{}{}}
\newlabel{lem:ns-base-error}{{E.2}{27}{Averaged momentum estimation error}{lemma*.94}{}}
\newlabel{lem:ns-base-error@cref}{{[lemma][2][]E.2}{[1][27][]27}{}{}{}}
\newlabel{eq:ns-V-base}{{S69}{27}{Averaged momentum estimation error}{equation*.95}{}}
\newlabel{eq:ns-V-base@cref}{{[equation][69][]S69}{[1][27][]27}{}{}{}}
\newlabel{ns-style-base-eq:nonvr-sync-transition}{{S70}{28}{\texorpdfstring {\hskip -1em.~}{}Convergence Analysis of FedLiMuon with Newton--Schulz}{equation*.96}{}}
\newlabel{ns-style-base-eq:nonvr-sync-transition@cref}{{[equation][70][]S70}{[1][27][]28}{}{}{}}
\newlabel{ns-style-base-eq:app-nonvr-gap-expansion}{{S71}{28}{\texorpdfstring {\hskip -1em.~}{}Convergence Analysis of FedLiMuon with Newton--Schulz}{equation*.97}{}}
\newlabel{ns-style-base-eq:app-nonvr-gap-expansion@cref}{{[equation][71][]S71}{[1][28][]28}{}{}{}}
\newlabel{thm:app-ns-base}{{E.3}{30}{Convergence of FedLiMuon with NS}{theorem*.98}{}}
\newlabel{thm:app-ns-base@cref}{{[theorem][3][5]E.3}{[1][30][]30}{}{}{}}
\newlabel{eq:app-ns-base-conditions}{{S72}{30}{Convergence of FedLiMuon with NS}{equation*.99}{}}
\newlabel{eq:app-ns-base-conditions@cref}{{[equation][72][]S72}{[1][30][]30}{}{}{}}
\newlabel{eq:app-ns-base-bound}{{S73}{30}{Convergence of FedLiMuon with NS}{equation*.100}{}}
\newlabel{eq:app-ns-base-bound@cref}{{[equation][73][]S73}{[1][30][]30}{}{}{}}
\newlabel{eq:ns-base-absorption}{{S74}{31}{\texorpdfstring {\hskip -1em.~}{}Convergence Analysis of FedLiMuon with Newton--Schulz}{equation*.101}{}}
\newlabel{eq:ns-base-absorption@cref}{{[equation][74][]S74}{[1][30][]31}{}{}{}}
\newlabel{eq:ns-base-horizon}{{S75}{31}{\texorpdfstring {\hskip -1em.~}{}Convergence Analysis of FedLiMuon with Newton--Schulz}{equation*.102}{}}
\newlabel{eq:ns-base-horizon@cref}{{[equation][75][]S75}{[1][31][]31}{}{}{}}
\newlabel{eq:ns-base-schedule-terms}{{S76}{31}{\texorpdfstring {\hskip -1em.~}{}Convergence Analysis of FedLiMuon with Newton--Schulz}{equation*.103}{}}
\newlabel{eq:ns-base-schedule-terms@cref}{{[equation][76][]S76}{[1][31][]31}{}{}{}}
\newlabel{app:ns-plus}{{F}{33}{\texorpdfstring {\hskip -1em.~}{}Convergence Analysis of \texorpdfstring {FedLiMuon$^+$}{FedLiMuon+} with Newton--Schulz}{section*.104}{}}
\newlabel{app:ns-plus@cref}{{[section][6][]F}{[1][33][]33}{}{}{}}
\newlabel{lem:ns-plus-disagreement}{{F.1}{33}{Client momentum disagreement}{lemma*.105}{}}
\newlabel{lem:ns-plus-disagreement@cref}{{[lemma][1][]F.1}{[1][33][]33}{}{}{}}
\newlabel{eq:ns-D-plus}{{S77}{33}{Client momentum disagreement}{equation*.106}{}}
\newlabel{eq:ns-D-plus@cref}{{[equation][77][]S77}{[1][33][]33}{}{}{}}
\newlabel{ns-style-plus-eq:app-vr-storm-recursion}{{S78}{33}{\texorpdfstring {\hskip -1em.~}{}Convergence Analysis of \texorpdfstring {FedLiMuon$^+$}{FedLiMuon+} with Newton--Schulz}{equation*.107}{}}
\newlabel{ns-style-plus-eq:app-vr-storm-recursion@cref}{{[equation][78][]S78}{[1][33][]33}{}{}{}}
\newlabel{ns-style-plus-eq:app-vr-momentum-recursion}{{S79}{33}{\texorpdfstring {\hskip -1em.~}{}Convergence Analysis of \texorpdfstring {FedLiMuon$^+$}{FedLiMuon+} with Newton--Schulz}{equation*.108}{}}
\newlabel{ns-style-plus-eq:app-vr-momentum-recursion@cref}{{[equation][79][]S79}{[1][33][]33}{}{}{}}
\newlabel{ns-style-plus-eq:app-vr-coupled-drift}{{S80}{33}{\texorpdfstring {\hskip -1em.~}{}Convergence Analysis of \texorpdfstring {FedLiMuon$^+$}{FedLiMuon+} with Newton--Schulz}{equation*.109}{}}
\newlabel{ns-style-plus-eq:app-vr-coupled-drift@cref}{{[equation][80][]S80}{[1][33][]33}{}{}{}}
\newlabel{ns-style-plus-eq:app-vr-batch-variance}{{S81}{34}{\texorpdfstring {\hskip -1em.~}{}Convergence Analysis of \texorpdfstring {FedLiMuon$^+$}{FedLiMuon+} with Newton--Schulz}{equation*.110}{}}
\newlabel{ns-style-plus-eq:app-vr-batch-variance@cref}{{[equation][81][]S81}{[1][34][]34}{}{}{}}
\newlabel{ns-style-plus-eq:app-vr-momentum-final}{{S82}{35}{\texorpdfstring {\hskip -1em.~}{}Convergence Analysis of \texorpdfstring {FedLiMuon$^+$}{FedLiMuon+} with Newton--Schulz}{equation*.111}{}}
\newlabel{ns-style-plus-eq:app-vr-momentum-final@cref}{{[equation][82][]S82}{[1][35][]35}{}{}{}}
\newlabel{lem:ns-plus-error}{{F.2}{35}{Averaged momentum estimation error}{lemma*.112}{}}
\newlabel{lem:ns-plus-error@cref}{{[lemma][2][]F.2}{[1][35][]35}{}{}{}}
\newlabel{eq:ns-V-plus}{{S83}{36}{Averaged momentum estimation error}{equation*.113}{}}
\newlabel{eq:ns-V-plus@cref}{{[equation][83][]S83}{[1][35][]36}{}{}{}}
\newlabel{ns-style-plus-eq:vr-sync-transition}{{S84}{36}{\texorpdfstring {\hskip -1em.~}{}Convergence Analysis of \texorpdfstring {FedLiMuon$^+$}{FedLiMuon+} with Newton--Schulz}{equation*.114}{}}
\newlabel{ns-style-plus-eq:vr-sync-transition@cref}{{[equation][84][]S84}{[1][36][]36}{}{}{}}
\newlabel{ns-style-plus-eq:vr-gap-expansion-repaired}{{S86}{36}{\texorpdfstring {\hskip -1em.~}{}Convergence Analysis of \texorpdfstring {FedLiMuon$^+$}{FedLiMuon+} with Newton--Schulz}{equation*.116}{}}
\newlabel{ns-style-plus-eq:vr-gap-expansion-repaired@cref}{{[equation][86][]S86}{[1][36][]36}{}{}{}}
\newlabel{ns-style-plus-eq:sync-transport-variance}{{S87}{38}{\texorpdfstring {\hskip -1em.~}{}Convergence Analysis of \texorpdfstring {FedLiMuon$^+$}{FedLiMuon+} with Newton--Schulz}{equation*.117}{}}
\newlabel{ns-style-plus-eq:sync-transport-variance@cref}{{[equation][87][]S87}{[1][38][]38}{}{}{}}
\newlabel{ns-style-plus-eq:sync-transport-column-sum}{{S88}{38}{\texorpdfstring {\hskip -1em.~}{}Convergence Analysis of \texorpdfstring {FedLiMuon$^+$}{FedLiMuon+} with Newton--Schulz}{equation*.118}{}}
\newlabel{ns-style-plus-eq:sync-transport-column-sum@cref}{{[equation][88][]S88}{[1][38][]38}{}{}{}}
\newlabel{thm:app-ns-plus}{{F.3}{40}{Convergence of FedLiMuon$^+$ with NS}{theorem*.119}{}}
\newlabel{thm:app-ns-plus@cref}{{[theorem][3][6]F.3}{[1][40][]40}{}{}{}}
\newlabel{eq:app-ns-plus-conditions}{{S89}{40}{Convergence of FedLiMuon$^+$ with NS}{equation*.120}{}}
\newlabel{eq:app-ns-plus-conditions@cref}{{[equation][89][]S89}{[1][40][]40}{}{}{}}
\newlabel{eq:app-ns-plus-bound}{{S90}{40}{Convergence of FedLiMuon$^+$ with NS}{equation*.121}{}}
\newlabel{eq:app-ns-plus-bound@cref}{{[equation][90][]S90}{[1][40][]40}{}{}{}}
\newlabel{eq:ns-plus-absorption}{{S91}{40}{\texorpdfstring {\hskip -1em.~}{}Convergence Analysis of \texorpdfstring {FedLiMuon$^+$}{FedLiMuon+} with Newton--Schulz}{equation*.122}{}}
\newlabel{eq:ns-plus-absorption@cref}{{[equation][91][]S91}{[1][40][]40}{}{}{}}
\newlabel{eq:ns-plus-horizon}{{S92}{41}{\texorpdfstring {\hskip -1em.~}{}Convergence Analysis of \texorpdfstring {FedLiMuon$^+$}{FedLiMuon+} with Newton--Schulz}{equation*.123}{}}
\newlabel{eq:ns-plus-horizon@cref}{{[equation][92][]S92}{[1][41][]41}{}{}{}}
\newlabel{eq:ns-plus-schedule-terms}{{S93}{41}{\texorpdfstring {\hskip -1em.~}{}Convergence Analysis of \texorpdfstring {FedLiMuon$^+$}{FedLiMuon+} with Newton--Schulz}{equation*.124}{}}
\newlabel{eq:ns-plus-schedule-terms@cref}{{[equation][93][]S93}{[1][41][]41}{}{}{}}
\newlabel{app:exp_supp}{{G}{42}{\texorpdfstring {\hskip -1em.~}{}Experimental Supplement}{section*.125}{}}
\newlabel{app:exp_supp@cref}{{[section][7][]G}{[1][42][]42}{}{}{}}
\newlabel{app:setup}{{G.1}{42}{\texorpdfstring {\hskip -1em.~}{}Experimental Setup}{subsection*.126}{}}
\newlabel{app:setup@cref}{{[subsection][1][7]G.1}{[1][42][]42}{}{}{}}
\newlabel{tab:setup_summary}{{S1}{42}{Experimental settings}{table.caption.127}{}}
\newlabel{tab:setup_summary@cref}{{[table][1][]S1}{[1][42][]42}{}{}{}}
\newlabel{app:implementation}{{G.2}{42}{\texorpdfstring {\hskip -1em.~}{}Hyperparameters}{subsection*.128}{}}
\newlabel{app:implementation@cref}{{[subsection][2][7]G.2}{[1][42][]42}{}{}{}}
\newlabel{tab:hp-vit}{{S2}{43}{Hyperparameters for ViT-Tiny}{table.caption.129}{}}
\newlabel{tab:hp-vit@cref}{{[table][2][]S2}{[1][42][]43}{}{}{}}
\newlabel{tab:hp_cifar10}{{S3}{43}{Hyperparameters for ResNet-18}{table.caption.129}{}}
\newlabel{tab:hp_cifar10@cref}{{[table][3][]S3}{[1][42][]43}{}{}{}}
\newlabel{tab:hp-gpt}{{S4}{43}{Hyperparameters for NanoGPT}{table.caption.130}{}}
\newlabel{tab:hp-gpt@cref}{{[table][4][]S4}{[1][42][]43}{}{}{}}
\newlabel{tab:hp-cgluon}{{S5}{43}{Hyperparameters for Compressed Gluon}{table.caption.130}{}}
\newlabel{tab:hp-cgluon@cref}{{[table][5][]S5}{[1][42][]43}{}{}{}}
\newlabel{app:full_results}{{G.3}{43}{\texorpdfstring {\hskip -1em.~}{}Supplementary Training Curves}{subsection*.131}{}}
\newlabel{app:full_results@cref}{{[subsection][3][7]G.3}{[1][43][]43}{}{}{}}
\newlabel{app:training_curves}{{G.3}{43}{\texorpdfstring {\hskip -1em.~}{}Supplementary Training Curves}{subsection*.131}{}}
\newlabel{app:training_curves@cref}{{[subsection][3][7]G.3}{[1][43][]43}{}{}{}}
\newlabel{fig:vit_complete}{{S1}{43}{Performance comparison on ViT-Tiny}{figure.caption.133}{}}
\newlabel{fig:vit_complete@cref}{{[figure][1][]S1}{[1][43][]43}{}{}{}}
\newlabel{fig:resnet_main_communication}{{S2}{44}{Communication efficiency on ResNet-18}{figure.caption.135}{}}
\newlabel{fig:resnet_main_communication@cref}{{[figure][2][]S2}{[1][44][]44}{}{}{}}
\newlabel{fig:cifar10}{{S3}{45}{Performance comparison and communication efficiency on ResNet-18}{figure.caption.136}{}}
\newlabel{fig:cifar10@cref}{{[figure][3][]S3}{[1][44][]45}{}{}{}}
\newlabel{fig:resnet_communication}{{S3}{45}{Performance comparison and communication efficiency on ResNet-18}{figure.caption.136}{}}
\newlabel{fig:resnet_communication@cref}{{[figure][3][]S3}{[1][44][]45}{}{}{}}
\newlabel{fig:nanogpt}{{S4}{46}{Performance comparison on NanoGPT}{figure.caption.138}{}}
\newlabel{fig:nanogpt@cref}{{[figure][4][]S4}{[1][46][]46}{}{}{}}
\newlabel{fig:nanogpt_comm_new}{{S5}{46}{Communication efficiency on NanoGPT}{figure.caption.139}{}}
\newlabel{fig:nanogpt_comm_new@cref}{{[figure][5][]S5}{[1][46][]46}{}{}{}}
\newlabel{app:rr_curves}{{G.4}{47}{\texorpdfstring {\hskip -1em.~}{}Full Dual-Rank Analysis}{subsection*.140}{}}
\newlabel{app:rr_curves@cref}{{[subsection][4][7]G.4}{[1][46][]47}{}{}{}}
\newlabel{tab:vit_rank_allocation}{{S6}{47}{Rank sensitivity on ViT-Tiny}{table.caption.142}{}}
\newlabel{tab:vit_rank_allocation@cref}{{[table][6][]S6}{[1][47][]47}{}{}{}}
\newlabel{fig:vit_rank_loss}{{S6}{48}{Training loss under different ranks on ViT-Tiny}{figure.caption.143}{}}
\newlabel{fig:vit_rank_loss@cref}{{[figure][6][]S6}{[1][47][]48}{}{}{}}
\newlabel{fig:vit_rank}{{S7}{48}{Test accuracy under different ranks on ViT-Tiny}{figure.caption.143}{}}
\newlabel{fig:vit_rank@cref}{{[figure][7][]S7}{[1][47][]48}{}{}{}}
\newlabel{fig:resnet_rank_loss}{{S8}{49}{Training loss under different ranks on ResNet-18}{figure.caption.145}{}}
\newlabel{fig:resnet_rank_loss@cref}{{[figure][8][]S8}{[1][48][]49}{}{}{}}
\newlabel{fig:resnet_rank_accuracy}{{S9}{49}{Test accuracy under different ranks on ResNet-18}{figure.caption.145}{}}
\newlabel{fig:resnet_rank_accuracy@cref}{{[figure][9][]S9}{[1][48][]49}{}{}{}}
\newlabel{fig:nanogpt_rank}{{S11}{50}{Training loss under different ranks on NanoGPT}{figure.caption.148}{}}
\newlabel{fig:nanogpt_rank@cref}{{[figure][11][]S11}{[1][49][]50}{}{}{}}
\newlabel{fig:nanogpt_rank_ppl}{{S12}{50}{Test perplexity under different ranks on NanoGPT}{figure.caption.148}{}}
\newlabel{fig:nanogpt_rank_ppl@cref}{{[figure][12][]S12}{[1][49][]50}{}{}{}}
}
\fi

\def\confName{CVPR}
\def\confYear{2027}

\title{FedLiMuon: Memory-Efficient and Communication-Efficient Federated Muon Algorithms}
\author{
Zijun Ye$^{1}$, Feihu~Huang$^{1,2}$\thanks{Feihu Huang is the corresponding author.}\\
1.College of Computer Science and Technology, Nanjing University of Aeronautics and Astronautics,\\
211106, Nanjing, China. \\
2.MIIT Key Laboratory of Pattern Analysis and Machine Intelligence,\\
211106, Nanjing, China. \\
{\tt\small huangfeihu2018@gmail.com}
}

\begin{document}
\maketitle
\raggedbottom
\begin{abstract}
The Muon optimizer, which updates matrix parameters via orthogonalized gradient momentum, has recently surpassed the popular AdamW optimizer in pre-training large matrix-valued models. Meanwhile, its federated variants have been developed to solve distributed large models. 
However, these existing federated Muon algorithms still suffer from high state memory and high communication complexity in training large models. 
In the paper, thus, we propose a  
memory-efficient and communication-efficient federated Muon algorithms (FedLiMuon) algorithm for training large models. 
Specifically, our 
FedLiMuon builds on the low-rank compression of momentum to obtain reduce state memory and a bidirectional compressed communication protocol that simultaneously reduces both uplink and downlink communication of momentum from $\mathcal{O}(mn)$ to $\mathcal{O}((m+n)\hat{r})$, where $\hat{r} = \hat{r}_1+\hat{r}_2$, and $\hat{r}_1 \ll \min(m,n)$ and $\hat{r}_2 \ll \min(m,n)$ are target low ranks for the global and local momentum, respectively. 
Meanwhile, we proposed an accelerated  variant of FedLiMuon (FedLiMuon$^+$) based on the momentum-based variance reduced technique. In theory, we provide a solid convergence analysis of our methods. In particular, we prove that for finding an 
$\varepsilon$-stationary solution of non-convex optimization, 
our FedLiMuon$^+$ simultaneously has a lower sample complexity of $\mathcal{O}(\varepsilon^{-3})$, a lower 
communication complexity of $\mathcal{O}((m+n)\hat{r}\varepsilon^{-2})$ and a lower memory of $\mathcal{O}((m+n)\hat{r}_2)$. 
Extensive experimental results on pre-training CNNs, ViT and NanoGPT validate effectiveness of our methods.
\end{abstract}

\section{Introduction}
Federated learning (FL)~\citep{konevcny2016federated,mcmahan2017communication} is a famous distributed learning paradigm without sharing privacy-sensitive data, whose is wildly used in many machine learning tasks such as  mobile keyboard prediction~\citep{hard2018federated}, healthcare analytics~\citep{rieke2020future} and training large language models~\citep{learningopenfedllm}. 
In fact, a major problem with federated training is that model updates must be repeatedly synchronized between a central server and multiple distributed workers over bandwidth-limited links, so its communication rather than computation dominates the cost of training~\citep{mcmahan2017communication,you2018imagenet}. Recently, many federated algorithms~\citep{mcmahan2017communication,yu2019parallel,yu2019linear,khanduri2021stem,hyeon2021fedpara,yan2025problem} have been proposed to mitigate this high communication complexity in federated learning. 
For example, the first federated algorithm, i.e.,  FedAvg~\citep{mcmahan2017communication} reduces it communication rounds to obtain low communication complexity. 
Subsequently, STEM~\citep{khanduri2021stem} uses variance reduced technique to 
reach communication efficiency. Meanwhile, FedPara~\citep{hyeon2021fedpara} applies low-rank Hadamard product to model parameter for communication-efficient federated learning. On the other hand,  some federated learning  algorithms~\citep{karimireddy2020scaffold,li2020federated,li2021model,acar2021federated} have been developed to deal with heterogeneous data in federated learning. 
For example, SCAFFOLD~\citep{karimireddy2020scaffold} uses control variates to correct for the ``client-drift'' in its local updates. 

\begin{table*}[!htbp]
	\centering
	\caption{Comparison of federated algorithms for solving the distributed matrix-wise optimization problem~(\ref{eq:problem}). Here, $K$: number of workers; $\varepsilon$: target accuracy; target low ranks $\hat{r} = \hat{r}_1+\hat{r}_2$, $\hat{r}_1, \hat{r}_2 \ll \min(m,n)$. Stochastic first-order Oracle (SFO) or sample complexity measures per-worker stochastic gradient queries to reach $\E\|\nabla F(W)\|_F \leq \varepsilon$. For Compressed Gluon, we unify its notation ($n$ workers, $K$ iterations) to our convention ($K$ workers, $T$ iterations).}
	\label{tab:1}
	\renewcommand{\arraystretch}{1.2}
	\resizebox{0.90\textwidth}{!}{
		\begin{tabular}{@{}lccccc@{}}
			\toprule
			\textbf{Algorithm} & \textbf{Convergence} & \textbf{Momentum Comm.} & \textbf{Parameter Comm.} & \textbf{Per-Worker} & \textbf{State} \\
			& \textbf{Rate} & \textbf{Complexity} & \textbf{Complexity} & \textbf{SFO  Complexity} & \textbf{Memory} \\
			\midrule
			FedAvg \citep{mcmahan2017communication,yu2019parallel} & $\mathcal{O}\!\left(\frac{1}{(KT)^{1/4}}\right)$ & --- & $\mathcal{O}(mn/\varepsilon^{3})$ & $\mathcal{O}(1/\varepsilon^{4})$ & --- \\
			FedAdam~\citep{reddi2020adaptive} & $\mathcal{O}\!\left(\frac{1}{(KT)^{1/4}}\right)$ & --- & $\mathcal{O}(mn/\varepsilon^{3})$ & $\mathcal{O}(1/\varepsilon^{4})$ & --- \\
			FedProx~\citep{li2020federated} & $\mathcal{O}\!\left(\frac{1}{(KT)^{1/4}}\right)$ & --- & $\mathcal{O}(mn/\varepsilon^{3})$ & $\mathcal{O}(1/\varepsilon^{4})$ & $mn$\\
			SCAFFOLD \citep{karimireddy2020scaffold} & $\mathcal{O}\!\left(\frac{1}{(KT)^{1/4}}\right)$ & $\mathcal{O}(mn/\varepsilon^{3})$ & $\mathcal{O}(mn/\varepsilon^{3})$ & $\mathcal{O}(1/\varepsilon^{4})$ & $2mn$ \\
			STEM \citep{khanduri2021stem} & $\mathcal{O}\!\left(\frac{1}{(KT)^{1/3}}\right)$ & $\mathcal{O}(mn/\varepsilon^{2})$ & $\mathcal{O}(mn/\varepsilon^{2})$ & $\mathcal{O}(1/\varepsilon^{3})$ & $mn$ \\
			\midrule 
			FedMuon \citep{zhang2025provable} & $\mathcal{O}\!\left(\frac{1}{(KT)^{1/4}}\right)$ & $\mathcal{O}(mn/\varepsilon^{3})$ & $\mathcal{O}(mn/\varepsilon^{3})$ & $\mathcal{O}(1/\varepsilon^{4})$ & $mn$ \\
			FedMuon \citep{liu2025fedmuon} & $\mathcal{O}\!\left(\frac{1}{(KT)^{1/4}}\right)$ & $\mathcal{O}(mn/\varepsilon^{3})$ & $\mathcal{O}(mn/\varepsilon^{3})$ & $\mathcal{O}(1/\varepsilon^{4})$ & $2mn$ \\
			FedMuon \citep{takezawa2026fedmuon} & $\mathcal{O}\!\left(\frac{1}{(KT)^{1/4}}\right)$ & $\mathcal{O}(mn/\varepsilon^{3})$ & $\mathcal{O}(mn/\varepsilon^{3})$ & $\mathcal{O}(1/\varepsilon^{4})$ & $2mn$ \\
			Compressed Gluon \citep{qian2026communication} & $\mathcal{O}\!\left(\frac{1}{(KT)^{1/4}}\right)$ & $\mathcal{O}(mn/\varepsilon^{2})$ & $\mathcal{O}(mn/\varepsilon^{2})$ & $\mathcal{O}(1/\varepsilon^{4})$ & $3mn$ \\
			\textbf{FedLiMuon (Ours)} & $\mathcal{O}\!\left(\frac{1}{(KT)^{1/4}}\right)$ & $\bm{\mathcal{O}((m+n)\hat{r}/\varepsilon^{3})}$ & $\mathcal{O}(mn/\varepsilon^{3})$ & $\mathcal{O}(1/\varepsilon^{4})$ & $\bm{(m+n)\hat{r}_2}$ \\
			\textbf{FedLiMuon$\bm{^+}$ (Ours)} & $\bm{\mathcal{O}\!\left(\frac{1}{(KT)^{1/3}}\right)}$ & $\bm{\mathcal{O}((m+n)\hat{r}/\varepsilon^{2})}$ & $\bm{\mathcal{O}(mn/\varepsilon^{2})}$ & $\bm{\mathcal{O}(1/\varepsilon^{3})}$ & $\bm{(m+n)\hat{r}_2}$ \\
			\bottomrule
		\end{tabular}
	}
\end{table*}

So far, the existing federated learning algorithms basically build on vector-wise optimizers such as stochastic gradient descent (SGD)~\citep{robbins1951stochastic}, momentum-based SGD (SGDM)~\citep{polyak1964some,sutskever2013importance} and Adam~\citep{kingma2014adam}. More recently, the matrix-wise optimizers such as Muon~\citep{jordan2024muon,gupta2018shampoo,an2026asgo} show better performances in pre-training large models~\citep{liu2025muon} comparing with the typical vector-wise optimizers such as Adam and  AdamW~\citep{loshchilov2017decoupled}. 
Meanwhile, some federated Muon algorithms~\citep{zhang2025provable,liu2025fedmuon,takezawa2026fedmuon,gruntkowska2026error,qian2026communication} have been developed for pre-training large models in the distributed setting.
For example, \citet{zhang2025provable} proposes a Muon-based federated algorithm (i.e., FedMuon) by combining Muon optimizer~\citep{jordan2024muon} with FedAvg algorithm~\citep{mcmahan2017communication}.
Simultaneously, \citet{liu2025fedmuon} proposes a FedMuon algorithm, which bridges matrix orthogonalization into federated learning with momentum aggregation and local-global alignment against client drift. 
Meanwhile, \citet{takezawa2026fedmuon} also  presents a FedMuon algorithm, which corrects the inherent bias of using Muon directly as the local LMO-based optimizer and analyze inexact oracles.
Subsequently, \citet{qian2026communication} develops a compressed Gluon algorithm by combining error feedback with variance reduction of SARAH~\citep{nguyen2017sarah}, further integrating momentum variance reduction to effectively reduce communication cost.
However, these existing federated Muon algorithms still suffer from high state memory and high communication complexity in training large models (Please see Table~\ref{tab:1}). 

To close this gap, we propose a 
memory-efficient and communication-efficient federated Muon (i.e., FedLiMuon) algorithm for training large models. Specifically, our 
FedLiMuon algorithm builds on the low-rank compression of momentum to obtain a bidirectional compressed communication protocol that simultaneously reduces both uplink and downlink communication of local and global momentum parameters, respectively (Please see Figure~\ref{fig:FedLiMuon}). In summary, our main contributions are given as follows:

\begin{figure}[!htbp]
  \centering
  \includegraphics[width=0.95\linewidth]{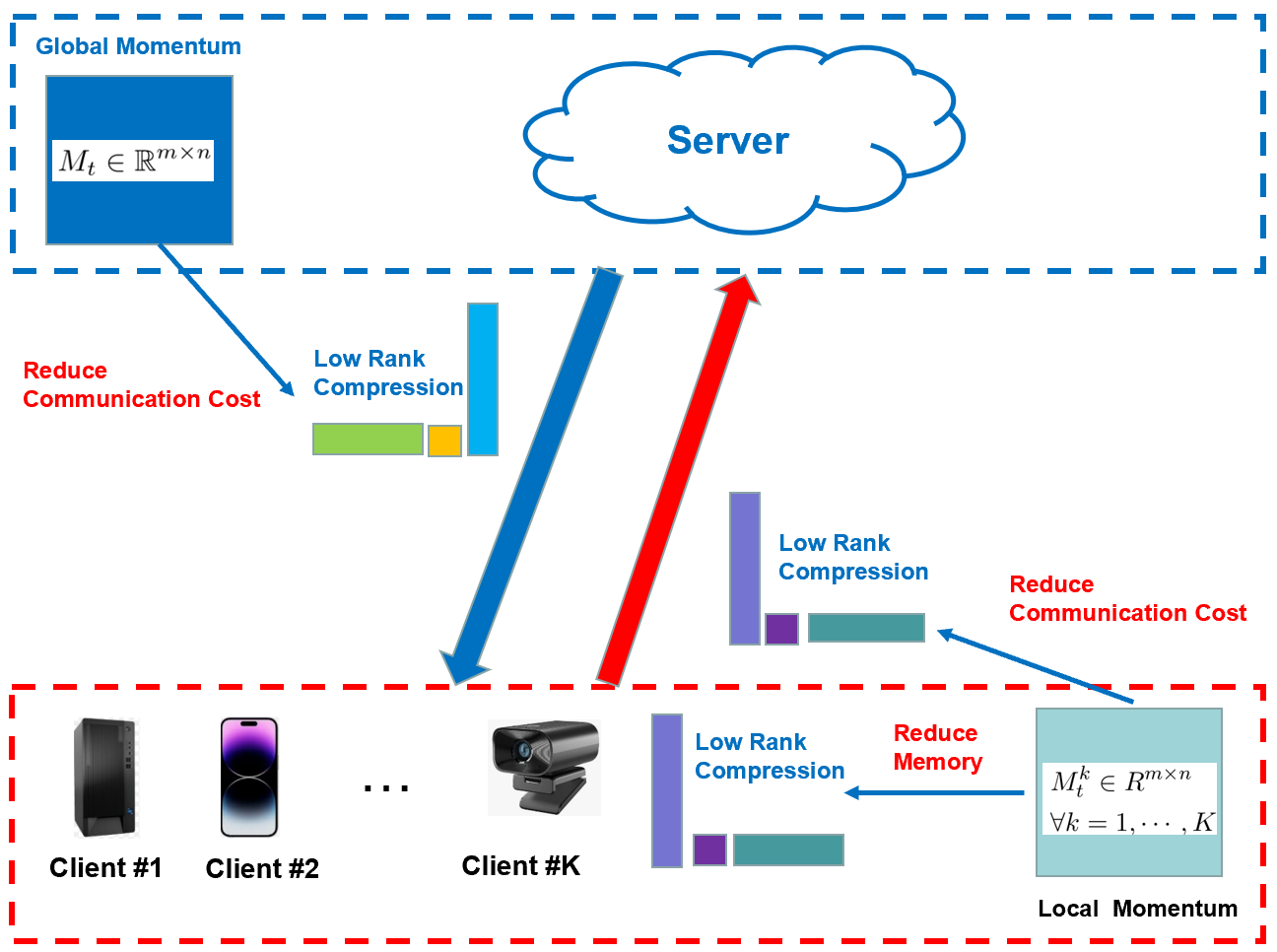}
  \caption{Framework of our FedLiMuon algorithms.}
  \label{fig:FedLiMuon}
\end{figure}

\begin{enumerate}
\item[(1)] We propose a novel FedLiMuon algorithm for the distributed matrix-wise optimization, which simultaneously has a lower per-round communication and a lower per-worker state memory than the existing FedMuon algorithms (see Table~\ref{tab:1}).
Meanwhile, we also propose an accelerated  variant of FedLiMuon (FedLiMuon$^+$) based on the momentum-based variance reduced technique~\citep{cutkosky2019momentum}.  

\item[(2)] We provide a solid convergence analysis of our algorithms, and prove that our FedLiMuon retains the $\mathcal{O}(1/(KT)^{1/4})$ convergence rate under low-rank compression for finding an $\varepsilon$-stationary solution of non-convex optimization.
In particular,  our FedLiMuon$^+$ simultaneously has a lower sample complexity of $\mathcal{O}(\varepsilon^{-3})$, a lower communication complexity of $\mathcal{O}((m+n)\hat{r}\varepsilon^{-2})$ and a lower memory of $\mathcal{O}((m+n)\hat{r}_2)$, where $\hat{r} = \hat{r}_1+\hat{r}_2$, and $\hat{r}_1$ and $\hat{r}_2$ are low target ranks for the global and local momentum, respectively.

\item[(3)] We conduct some numerical experiments on training CNNs, ViT and NanoGPT models under federated settings to verify the communication and memory efficiency of our FedLiMuon and FedLiMuon$^+$ algorithms.
\end{enumerate}

Note that although \citet{liu2025fedmuon} also mentioned that the proposed FedMuon algorithm could use low-rank compression to obtain efficient communication, it does not apply the low-rank compression to its algorithmic framework and theoretical analysis. 
To the best Knowledge, we are  first study convergence properties of the federated  algorithms with low-rank compression to simultaneously reduces both communication and memory costs.

\section{Related Works}\label{sec:related}

\subsection{Muon-based Optimizers}

Muon~\citep{jordan2024muon} updates matrix parameters by orthogonalizing gradient momentum. Recently, \citet{li2025note}, \citet{shen2025convergence} and \citet{pethick2025training} studied its convergence properties for nonconvex optimization. To accelerate Muon, \citet{sfyrakilions} proposed Muon$^{++}$ based on the momentum-based variance reduced technique of STORM~\citep{cutkosky2019momentum}. To reduce state memory, SUMO~\citep{refael2026sumo} and GaLore~\citep{zhao2024galore} use low-dimensional subspaces. The work most relevant to ours is LiMuon~\citep{huang2026limuon}, whose low-rank variant combines STORM with randomized SVD to reduce both sample complexity and momentum state memory. Meanwhile, DiON~\citep{ahn2025dion} and LoRDO~\citep{jovanovic2026lordo} study low-rank optimization for communication-efficient distributed training.

In the federated setting, \citet{zhang2025provable} proposed FedMuon and provided convergence guarantees. Meanwhile, \citet{liu2025fedmuon} developed FedMuon with momentum aggregation and local-global alignment. 
\citet{takezawa2026fedmuon} proposed a bias-corrected FedMuon and analyzed inexact LMO solutions. 
To reduce communication, \citet{gruntkowska2026error} developed error feedback methods for Muon, and \citet{qian2026communication} proposed Compressed Gluon with compression and variance reduction. More recently, 
\cite{yan2026fedcomuon} proposed a class of Muon-based federated learning algorithms for distributed compositional
optimization.

\subsection{Federated Learning Optimization}

To reduce synchronization frequency, FedAvg~\citep{mcmahan2017communication} and LocalSGDM~\citep{yu2019linear} perform multiple local updates between communication rounds. 
STEM~\citep{khanduri2021stem} further improves sample and communication efficiency using stochastic momentum estimators. 
To handle heterogeneous data, SCAFFOLD~\citep{karimireddy2020scaffold} uses control variates, while FedProx~\citep{li2020federated} and FedDyn~\citep{acar2021federated} use regularization to mitigate client drift.

To reduce per-round communication, QSGD~\citep{alistarh2017qsgd}, DGC~\citep{lin2017deep} and PowerSGD~\citep{vogels2019powersgd} use quantization, sparsification and low-rank gradient compression, respectively. Meanwhile, error feedback~\citep{richtarik2021ef21} controls biased compression errors, and bidirectional compression~\citep{philippenko2020bidirectional} reduces both uplink and downlink communication. 
These methods do not automatically reduce momentum state memory. Another line of work uses low-rank parameterization or federated fine-tuning, including FedPara~\citep{hyeon2021fedpara}, SLoRA~\citep{babakniya2023slora} and FedSVD~\citep{lee2026fedsvd}. 
Our methods instead compress momentum states while retaining full matrix-valued model parameters.

\section*{Notation}
For a matrix $A\in\R^{m\times n}$, we write $\normF{A}=\sqrt{\tr(A^\top A)}$ and let $[A]_{\hat r}$ denote its best approximation of rank at most $\hat r$.
$\E[\cdot]$ denotes expectation over all randomness and $\lfloor\cdot\rfloor$ the floor function.
We write $r=\min(m,n)$. The target ranks of local and global momentum are $\hat r_2$ and $\hat r_1$, respectively, with $\hat r_1,\hat r_2\ll r$ and $\hat r=\hat r_1+\hat r_2$.
$\tau$ denotes the number of local steps between communication rounds.

\section{Preliminaries}
In the paper, we consider $K$ workers (or clients) that jointly minimize the following nonconvex stochastic objective:
\begin{align}
\label{eq:problem}
\min_{W \in \R^{m \times n}} \; F(W) = \frac{1}{K} \sum_{k=1}^{K} f^{(k)}(W),
\end{align}
where $f^{(k)}(W) = \E_{\xi \sim \D^{(k)}}[f^{(k)}(W; \xi)]$, and $W$ is a matrix-valued model parameter, and $\D^{(k)}$ is the data distribution on the $k$-th worker. Here, each local objective $f^{(k)}(W)$ for all $k\in [K]$ is continuously differentiable and possibly nonconvex.

Next, we review the exact SVD form of FedMuon~\citep{zhang2025provable} as follows:  
At iteration $t$, the $k$-th worker  computes its update direction from the local momentum $M_t^{(k)}$ and updates the model and momentum as follows:
\begin{equation}\label{eq:fedmuon}
\begin{aligned}
&(U_t^{(k)}, \Sigma_t^{(k)}, V_t^{(k)}) = \SVD(M_t^{(k)}), \\
&W_{t+1}^{(k)} = W_t^{(k)} - \eta \cdot U_t^{(k)}(V_t^{(k)})^\top, \\
&M_{t+1}^{(k)} = (1-\beta_0) M_t^{(k)} + \beta_0 \cdot \nabla f^{(k)}(W_{t+1}^{(k)}; \xi_{t+1}^{(k)}),
\end{aligned}
\end{equation}
where $\eta$ is the step size and $\beta_0\in(0,1)$ is the momentum coefficient. The exact SVD direction has Frobenius norm $\sqrt r$. Every $\tau$ local steps, workers send their models and momentum matrices to the server, which averages them and broadcasts the results.

\begin{algorithm}[tbp]
    \caption{Communication-Efficient Federated Muon (FedLiMuon) Optimizer}
    \label{alg:fedlimuon}
    \begin{compactalg}
    \begin{algorithmic}[1]
    \STATE \textbf{Input}: $\eta > 0$, $\beta \in [0,\allowbreak 1)$, ranks $\hat{r}_1 < \min(m,\allowbreak n)$ (global) and $\hat{r}_2 < \min(m,\allowbreak n)$ (local), $s > 0$, $\tau > 0$
    \STATE \textbf{Initialize}: $W_0 \in \R^{m \times n}$, $W_0^k =\allowbreak  W_0$, $M_0^k =\allowbreak  \nabla f(W_0^k; \xi_0^k)$, $\xi_0^k \sim \D^k$, $k \in [K]$
    \FOR{$t = 0, 1, \ldots, T-1$}
        \IF{$t \bmod \tau = 0$}
            \STATE Receive $W_t^k$ and $(\hat{U}_t^k,\allowbreak  \hat{S}_t^k,\allowbreak  \hat{V}_t^k)$ from clients
            \STATE $\bar W_t =\allowbreak  \frac{1}{K} \sum_{k=1}^K W_t^k$, $\hat{M}_t =\allowbreak  \frac{1}{K} \sum_{k=1}^K \hat{U}_t^k \hat{S}_t^k (\hat{V}_t^k)^\top$
            \STATE $(\tilde{U}_t,\allowbreak  \tilde{S}_t,\allowbreak  \tilde{V}_t) =\allowbreak  \text{RSVD}(\hat{M}_t,\allowbreak  \hat{r}_1,\allowbreak  s)$ 
            \STATE Send $\tilde{W}_t$ and $(\tilde{U}_t,\allowbreak  \tilde{S}_t,\allowbreak  \tilde{V}_t)$ to clients
        \ENDIF
        \FOR{each client $k \in [K]$ (in parallel)}
            \STATE $(U_t^k,\allowbreak  \Sigma_t^k,\allowbreak  V_t^k) =\allowbreak  \text{SVD}(M_t^k)$ (Using Newton-Schulz in practice)
            \STATE $W_{t+1}^k =\allowbreak  W_t^k - \eta \, U_t^k (V_t^k)^\top$
            \STATE $(\hat{U}_t^k,\allowbreak  \hat{S}_t^k,\allowbreak  \hat{V}_t^k) =\allowbreak  \text{RSVD}(M_t^k,\allowbreak  \hat{r}_2,\allowbreak  s)$ 
            \STATE Draw a sample $\xi_{t+1}^k \sim \mathcal{D}^k$
            \STATE $M_{t+1}^k =\allowbreak  (1 - \beta)\hat{M}_t^k +\allowbreak  \beta\nabla f^k(W_{t+1}^k; \xi_{t+1}^k)$ with $\hat{M}_t^k =\allowbreak  \hat{U}_t^k \hat{S}_t^k (\hat{V}_t^k)^\top$
        \ENDFOR
    \ENDFOR
    \STATE \textbf{Output}: $\bar W_T$
    \end{algorithmic}
    \end{compactalg}
\end{algorithm}

\begin{algorithm}[tbp]
    \caption{Communication-Efficient Federated Variance-Reduced Muon (FedLiMuon$^+$) Optimizer}
    \label{alg:fedlimuonplus}
    \begin{compactalg}
    \begin{algorithmic}[1]
    \STATE \textbf{Input}: $\eta > 0$, $\beta \in [0,\allowbreak 1)$, ranks $\hat{r}_1 < \min(m,\allowbreak n)$ (global) and $\hat{r}_2 < \min(m,\allowbreak n)$ (local), $s > 0$, $\tau > 0$, $B=\allowbreak \tau$
    \STATE \textbf{Initialize}: $W_0 \in \R^{m \times n}$, $W_0^k =\allowbreak  W_0$, $M_0^k =\allowbreak  \nabla f(W_0^k,\allowbreak  \xi_0^k)$, $\xi_0^k \sim \D^k$, $D_0^k=\allowbreak 0$ for all $k\in[K]$;
    \FOR{$t = 0, 1, \ldots, T-1$}
        \IF{$t \bmod \tau = 0$}
            \STATE Receive $W_t^{k}$, compute and broadcast $\bar W_t=\allowbreak K^{-1}\sum_k W_t^{k}$ to clients;
            \FOR{each client $k \in [K]$ (in parallel)}
            \STATE Drawing $B=\tau$  independent samples $\{\xi_{t,b}^k\}_{b=1}^B$, and compute $D_t^k$ by~\textup{(\ref{eq:ag})};
            \STATE Compute $(\hat U_t^k,\allowbreak \hat S_t^k,\allowbreak \hat V_t^k)=\allowbreak \mathrm{RSVD}(M_t^{k}+\allowbreak D_t^k,\allowbreak \hat r_2,\allowbreak s)$;
            \ENDFOR
            \STATE Receive $(\hat U_t^k,\allowbreak \hat S_t^k,\allowbreak \hat V_t^k)$ from clients;
            \STATE $H_t=\allowbreak K^{-1}\sum_k\hat U_t^k\hat S_t^k(\hat V_t^k)^\top$
            \STATE $(\tilde U_t,\allowbreak \tilde S_t,\allowbreak \tilde V_t)=\allowbreak \mathrm{RSVD}(H_t,\allowbreak \hat r_1,\allowbreak s)$
            \STATE Broadcast $(\tilde U_t,\allowbreak \tilde S_t,\allowbreak \tilde V_t)$ to clients;
        \ENDIF
        \FOR{each client $k \in [K]$ (in parallel)}
            \STATE $(U_t^k,\allowbreak  \Sigma_t^k,\allowbreak  V_t^k) =\allowbreak  \text{SVD}(M_t^k)$ (Using Newton-Schulz in practice)
            \STATE $W_{t+1}^k =\allowbreak  W_t^k - \eta \, U_t^k (V_t^k)^\top$
            \STATE $(\hat{U}_t^k,\allowbreak  \hat{S}_t^k,\allowbreak  \hat{V}_t^k) =\allowbreak  \text{RSVD}(M_t^k,\allowbreak  \hat{r}_2,\allowbreak  s)$ 
            \STATE Draw a sample $\xi_{t+1}^k \sim \mathcal{D}^k$
             \STATE $M_{t+1}^k =\allowbreak  (1 - \beta)(\hat{M}_t^k - \nabla f^k(W_t^k,\allowbreak  \xi_{t+1}^k)) +\allowbreak  \nabla f^k(W_{t+1}^k,\allowbreak  \xi_{t+1}^k)$ with $\hat{M}_t^k =\allowbreak  \hat{U}_t^k \hat{S}_t^k (\hat{V}_t^k)^\top$
         \ENDFOR
     \ENDFOR
     \STATE \textbf{Output}: $\bar W_T$
    \end{algorithmic}
    \end{compactalg}
\end{algorithm}

\begin{algorithm}[tbp]
\caption{RSVD($A$, $\hat{r}$, $s$): Randomized Singular Value Decomposition~\citep{halko2011finding}}
\label{alg:rsvd}
\begin{compactalg}
\begin{algorithmic}[1]
\REQUIRE Matrix $A \in \R^{m \times n}$, target rank $\hat{r} > 0$, oversampling parameter $s \geq 2$.
\ENSURE $\hat{U} \in \R^{m \times \hat{r}}$, $\hat{\Sigma} \in \R^{\hat{r} \times \hat{r}}$, $\hat{V} \in \R^{n \times \hat{r}}$.
\STATE $l =\allowbreak  \hat{r} +\allowbreak  s$, draw a Gaussian matrix $\Omega \in \R^{n \times l}$.
\STATE $Y =\allowbreak  A\Omega \in \R^{m \times l}$, compute the QR decomposition $Y =\allowbreak  QR$.
\STATE $B =\allowbreak  Q^\top A \in \R^{l \times n}$.
\STATE Compute the leading $\hat r$ singular triplets $(\tilde U_{\hat r},\hat\Sigma,\hat V)$ of $B$.
\STATE $\hat U=Q\tilde U_{\hat r}$.
\RETURN $\hat{U},\allowbreak  \hat{\Sigma},\allowbreak  \hat{V}$.
\end{algorithmic}
\end{compactalg}
\end{algorithm}

Meanwhile, we introduce a useful randomized SVD~\citep{halko2011finding} for our methods. 
Algorithm~\ref{alg:rsvd} uses randomized SVD (RSVD) to construct a rank-$\hat r$ approximation of matrix $A$. It first obtains an orthonormal basis $Q$ from the Gaussian sketch $A\Omega$ and then computes the leading $\hat r$ singular triplets of $B=Q^\top A$. Writing $B=\widetilde U\Sigma_B V_B^\top$ for the economy-size SVD, the returned factors are
\begin{equation}
\label{eq:rsvd-return-factors}
\widehat U=Q\widetilde U_{[:,1:\hat r]},\, \widehat\Sigma=(\Sigma_B)_{[1:\hat r,1:\hat r]},\, \widehat V=(V_B)_{[:,1:\hat r]}.
\end{equation}
These factors reconstruct $Q[Q^\top A]_{\hat r}$. If the sketch is rank deficient, including when $A=0$, we complete $Q$ to $\hat r+s$ orthonormal columns. Each RSVD call draws a fresh standard Gaussian sketch independently of its input and all previous randomness. We use $s_1$ and $s_2$ for server and client oversampling, respectively. Algorithms~\ref{alg:fedlimuon} and~\ref{alg:fedlimuonplus} show the common setting $s_1=s_2=s$.

\section{Our Algorithms}
\label{sec:our_algo}
In this section, we propose an efficient FedLiMuon algorithm based on randomized SVD, and its variance-reduced variant FedLiMuon$^+$ based on variance reduced technique of STORM~\citep{cutkosky2019momentum}. 

\subsection{FedLiMuon Algorithm}
Algorithm~\ref{alg:fedlimuon} provides an  algorithmic framework of our FedLiMuon method. 

At lines~5--8 of Algorithm~\ref{alg:fedlimuon}, clients upload their models $\{W^k_t\}_{k=1}^K$, and RSVD factors $\{\hat{U}^k_t,\hat{S}^k_t,\hat{V}^k_t\}_{k=1}^K$ recomputed from the current momentum every $\tau$ steps. 
The server averages the models, reconstructs and averages the uploaded momentum, and then also use RSVD to compresses it for broadcast $\{\tilde{U}^k_t,\tilde{S}^k_t,\tilde{V}^k_t\}_{k=1}^K$. 
Clients then replace their models and momentum with the shared states. 
Momentum communication per client is $\mathcal O((m+n)(\hat r_1+\hat r_2))$ per synchronization.

At line~11 of Algorithm~\ref{alg:fedlimuon}, we use SVD to orthogonalize the momentum for the model update. In practice, we could use the cheap Newton-Schulz iterations instead of the expensive SVD. 
At line~13, we use RSVD to obtain the low-rank momentum $\hat M_t^k$ and store its factors for the recursion at line~15. 
Since $\hat r_2\ll\min(m,n)$, this requires $m\hat r_2+n\hat r_2+\hat r_2^2\ll mn$ entries. 
Thus, FedLiMuon reduces momentum state memory.

\subsection{FedLiMuon$^+$ Algorithm}
Algorithm~\ref{alg:fedlimuonplus} shows an  algorithmic framework of our FedLiMuon$^+$ method.

At line~7 of Algorithm~\ref{alg:fedlimuonplus}, after receiving the average model $\bar W_t$, each client draws $B=\tau$  samples independently of the preceding history and computes
\begin{align} \label{eq:ag}
D_t^k=\frac1B\sum_{b=1}^B\bigl[\nabla f^{(k)}(\bar W_t,\xi_{t,b}^k)-\nabla f^{(k)}(W_t^{k},\xi_{t,b}^k)\bigr].
\end{align}
Each gradient pair uses the same auxiliary sample. 

At line~20 of Algorithm~\ref{alg:fedlimuonplus}, we use the low-rank STORM estimate as in~\cite{huang2026limuon}:
\[
\begin{aligned}
M_{t+1}^k&=\nabla f^{(k)}(W_{t+1}^k,\xi_{t+1}^k)\\
&\quad+(1-\beta)\bigl(\hat M_t^k-\nabla f^{(k)}(W_t^k,\xi_{t+1}^k)\bigr).
\end{aligned}
\]

This correction adjusts the local momentum to account for the change in the gradient when the local model is replaced by the global average. 
The client adds $D_t^k$ to $M_t^{k}$ before compression and upload. 
At initialization, $D_0^k=0$ and no auxiliary samples are drawn.  
The correction can be accumulated one sample at a time, avoiding the need to retain computation graphs for all $B$ auxiliary samples at once.

\section{Convergence Analysis}

In this section, we provide convergence analysis for FedLiMuon and FedLiMuon$^+$ with exact SVD and finite Newton-Schulz steps for the model update, respectively. All detailed proofs are provided in Appendices~\ref*{app:common}--\ref*{app:ns-plus}. We first give the following assumptions.

\begin{assumption}[Lipschitz Smoothness]\label{asp:smooth}
For any $k \in \{1, \ldots, K\}$, the loss function $f^{(k)}(\cdot)$ is $L$-smooth with respect to the Frobenius norm, i.e., for any $W_1, W_2 \in \R^{m \times n}$,
\begin{equation}
\normF{\nabla f^{(k)}(W_1) - \nabla f^{(k)}(W_2)} \leq L \normF{W_1 - W_2},
\end{equation}
where $L > 0$ is the Lipschitz constant.
\end{assumption}

\begin{assumption}[Bounded variance]\label{asp:variance}
For any $k \in \{1, \ldots, K\}$, the stochastic gradient $\nabla f^{(k)}(W; \xi)$ is an unbiased estimator of the full gradient and satisfies:
\begin{equation}
\E_\xi\big[\normF{\nabla f^{(k)}(W; \xi) - \nabla f^{(k)}(W)}^2\big] \leq \sigma^2,
\end{equation}
where $\sigma > 0$ is the noise level.
\end{assumption}

\begin{assumption}[Bounded heterogeneity]\label{asp:heterogeneity}
The gradient heterogeneity across workers is bounded:
\begin{equation}
\frac{1}{K} \sum_{k=1}^{K} \E\big[\normF{\nabla f^{(k)}(W) - \nabla F(W)}^2\big] \leq \delta^2,
\end{equation}
where $\delta \geq 0$ quantifies the degree of data heterogeneity.
\end{assumption}

\begin{assumption}[Mean-squared smoothness]\label{asp:lms}
For any $k \in \{1,\ldots,K\}$, $\xi\in \mathcal{D}^k$ and $W_1, W_2 \in \R^{m \times n}$,
\begin{equation}
\E_\xi\big[\normF{\nabla f^{(k)}(W_1;\xi) - \nabla f^{(k)}(W_2;\xi)}^2\big] \le L^2 \normF{W_1 - W_2}^2.
\end{equation}

\end{assumption}

Assumptions~\ref{asp:smooth}--\ref{asp:heterogeneity} are standard conditions for federated optimization~\citep{zhang2025provable}. FedLiMuon$^+$ additionally uses Assumption~\ref{asp:lms} for STORM variance reduction~\citep{cutkosky2019momentum}.

We further assume that $F^*=\inf_W F(W)>-\infty$ and write $\Delta=F(W_0)-F^*$.
The coefficient $\gamma_2$ controls client-side momentum compression, and $\gamma_1$ controls the combined upload and broadcast error. For relative spectral-tail bounds $\theta_2$ on client inputs and $\theta_1$ on server inputs (Lemma~\ref*{lem:rsvd}), these coefficients are
\[
\gamma_2=\theta_2\sqrt{1+\frac{\hat r_2}{s_2-1}},\qquad
\gamma_1=\gamma_2+\theta_1\sqrt{1+\frac{\hat r_1}{s_1-1}}.
\]
Throughout this section, use the synchronization protocol of Section~\ref{sec:our_algo} and Appendix~\ref*{app:common}, constant $\eta_t=\eta>0$, $\beta_t=\beta\in(0,1)$, and $T=R\tau$ with $R,\tau\in\mathbb N$.

\subsection{Convergence of FedLiMuon with Exact SVD}

\begin{theorem}[Convergence of FedLiMuon]\label{thm:fedlimuon}
Under Assumptions~\ref{asp:smooth}--\ref{asp:heterogeneity} and the conditions of Lemma~\ref*{lem:rsvd}, consider Algorithm~\ref{alg:fedlimuon}. If $\gamma_2\le\beta/(24\sqrt r(1-\beta))$ and $\gamma_1\le\beta/(8\sqrt r)$, we have
\begingroup
\setlength{\abovedisplayskip}{6pt}
\setlength{\belowdisplayskip}{6pt}
\setlength{\abovedisplayshortskip}{4pt}
\setlength{\belowdisplayshortskip}{6pt}
\setlength{\jot}{1pt}
\begin{equation}\label{eq:main-nonvr-repaired}
\begin{aligned}
&\frac1T\sum_{t=0}^{T-1}\E\normF{\nabla F(\bar W_t)}\\
&\le\frac1{1-4\sqrt r\gamma_1}\Bigl[\frac{2\Delta}{\eta T}\\
&\quad +\eta rL+8\eta\tau rL
+16\beta\eta\tau^2rL\\
&\quad+8\beta\tau\sqrt r\sigma+4\beta\tau\sqrt r\delta
+\frac{4\sqrt r\sigma}{\beta T}+\frac{12\eta rL}{\beta}\\
&\quad+\frac{4\sqrt\beta\sqrt r\sigma}{\sqrt K}
+\frac{4\sqrt r\gamma_1}{\beta}\bigl(5L\eta\sqrt r\\
&\quad +\frac{\beta(\delta+\sigma)}\tau+\frac{\sqrt{2L\Delta}+\delta+\sigma}T\bigr)\Bigr],
\end{aligned}
\end{equation}
\endgroup
where $1-4\sqrt r\gamma_1\ge1/2$.
\end{theorem}

\begin{remark}\label{rem:decoupled_nonvr}
From Theorem~\ref{thm:fedlimuon}, let $\eta=K^{1/4}T^{-3/4}$, $\beta=K^{1/2}T^{-1/2}$ and $\tau=\lfloor T^{1/4}K^{-3/4}\rfloor$. Choose $T\ge K^3$ with $T>K$ so that $\tau$ divides $T$ and the compression bounds of Theorem~\ref{thm:fedlimuon} hold. On this interval,
\begingroup
\setlength{\abovedisplayskip}{6pt}
\setlength{\belowdisplayskip}{6pt}
\setlength{\abovedisplayshortskip}{4pt}
\setlength{\belowdisplayshortskip}{6pt}
\setlength{\jot}{1pt}
\begin{equation}
\frac1T\sum_{t=0}^{T-1}\E\normF{\nabla F(\bar W_t)}\le\mathcal O((KT)^{-1/4}).
\end{equation}
\endgroup
Thus, our FedLiMuon retains the convergence rate of uncompressed FedMuon~\citep{zhang2025provable}. Taking $T=\Theta(1/(K\varepsilon^4))$ within this interval gives $T=\mathcal O(1/(K\varepsilon^4))$ SFO queries per worker and $T/\tau=\mathcal O(\varepsilon^{-3})$ synchronization events.
\end{remark}

\subsection{Convergence of \texorpdfstring{FedLiMuon$^+$}{FedLiMuon+} with Exact SVD}

\begin{theorem}[Convergence of FedLiMuon$^+$]\label{thm:main}
Under Assumptions~\ref{asp:smooth}--\ref{asp:heterogeneity}, \ref{asp:lms} and the conditions of Lemma~\ref*{lem:rsvd}, consider Algorithm~\ref{alg:fedlimuonplus} with $\beta\tau\le1$ and $B=\tau$. If $\gamma_2\le\beta/(48\sqrt r)$ and $\gamma_1\le\beta/(16\sqrt r)$, we have
\begin{align}
&\frac1T\sum_{t=0}^{T-1}\E\normF{\nabla F(\bar W_t)}\notag\\
&\le\frac1{1-4\sqrt r\gamma_1}\Bigl[\frac{2\Delta}{\eta T}+ rL\eta\bigl(1+8(1+\sqrt2)\tau+16\beta\tau^2\bigr)\notag\\
&\quad+\frac{4\sqrt r\delta}{T}\sum_{t=0}^{T-1}
\bigl[1-(1-\beta)^{t-\lfloor t/\tau\rfloor\tau}\bigr]\notag\\
&\quad+4\sqrt r\sigma\beta\sqrt\tau
+\frac{4\sqrt r\gamma_1}{\beta}\Bigl(5L\eta\sqrt r\notag\\
&\quad+\frac{\beta(\delta+\sigma)}\tau
+\frac{\sqrt{2L\Delta}+\delta+\sigma}T\Bigr)\notag\\
&\quad+\frac{4\sqrt r}{\sqrt K}\Bigl(\frac\sigma{\beta T}
+\frac{\beta\sigma+3L\eta\sqrt r}{\sqrt{\beta(2-\beta)}}\Bigr)\Bigr],
\label{eq:main-vr-repaired}
\end{align}
where $1-4\sqrt r\gamma_1\ge3/4$.
\end{theorem}

\begin{remark}\label{rem:decoupled_vr}
From Theorem~\ref{thm:main}, let $\eta=c_\eta K^{1/3}T^{-2/3}$, $\beta=c_\beta K^{1/3}T^{-2/3}$ and $\tau=\lfloor c_\tau T^{1/3}K^{-2/3}\rfloor$, where $c_\eta,c_\beta,c_\tau>0$ are fixed. Choose $T$ divisible by $\tau$ with $\tau\ge1$, $\beta<1$ and $\beta\tau\le1$, subject to the compression bounds of Theorem~\ref{thm:main}. On this interval,
\begin{equation}
\frac1T\sum_{t=0}^{T-1}\E\normF{\nabla F(\bar W_t)}\le\mathcal O((KT)^{-1/3}).
\end{equation}
Taking $T=\Theta(1/(K\varepsilon^3))$ within this interval gives at most $2T+2B T/\tau = 4T=\mathcal O(1/(K\varepsilon^3))$ SFO queries per worker, including the auxiliary synchronization queries, and $T/\tau=\mathcal O(\varepsilon^{-2})$ synchronization events. For fixed $\gamma=\max\{\gamma_1,\gamma_2\}>0$, the upper bound on $T$ requires $\varepsilon\ge c\sqrt{\gamma/K}$ for a constant $c>0$ depending only on the problem and schedule constants.
\end{remark}

\subsection{Convergence with Newton--Schulz Steps}\label{sec:ns}

For Newton--Schulz (NS) steps, in Algorithms~\ref{alg:fedlimuon} and~\ref{alg:fedlimuonplus}, replace the SVD model update by
\begin{equation}
\label{eq:ns-model-update}
O_t^k=\operatorname{NS}_q(M_t^{k}),\quad W_{t+1}^{k}=W_t^{k}-\eta O_t^k.
\end{equation}
The momentum recursions and synchronization operations remain the same. We use the following condition on the update direction.

\begin{assumption}[NS direction bounds]~\label{asp:ns-direction} (Lemma 2 of~\cite{wang2026practicalmuon})
There are fixed constants $0<a\le b$ such that, almost surely, for every $0\le t<T$ and $1\le k\le K$,
\begin{equation}
\label{eq:ns-direction-condition}
\inner{M_t^{k}}{O_t^k}\ge a\normF{M_t^{k}},\quad \normop{O_t^k}\le b.
\end{equation}
The direction is determined before the next fresh gradient sample is drawn, and $\operatorname{NS}_q(0)=0$.
\end{assumption}
Assumption~\ref{asp:ns-direction} follows 
Lemma 2 of~\cite{wang2026practicalmuon}. 
Lemma~\ref*{lem:ns-direction} verifies this condition for every fixed $q\ge1$, with $(a,b)=(1,1)$ for Taylor NS and $(a,b)=(2/3,5/4)$ for the Muon polynomial under the normalization in Appendix~\ref*{app:ns-common}. In particular,
\begin{equation}
\label{eq:ns-direction-properties}
\normF{O_t^k}\le b\sqrt r,\quad \normF{W_{t+1}^{k,-}-W_t^{k,+}}\le b\eta\sqrt r.
\end{equation}

\subsubsection{FedLiMuon with NS}

\begin{theorem}[Convergence of FedLiMuon with NS]\label{thm:ns-base}
Under Assumptions~\ref{asp:smooth}--\ref{asp:heterogeneity}, \ref{asp:ns-direction} and the conditions of Lemma~\ref*{lem:rsvd}, let Algorithm~\ref{alg:fedlimuon} use~(\ref{eq:ns-model-update}). If
\begin{equation}
\label{eq:ns-base-conditions}
\gamma_2\le\frac{a\beta}{24b\sqrt r(1-\beta)},
\quad \gamma_1\le\frac{a\beta}{8b\sqrt r},
\end{equation}
then
\begin{align}
&\frac1T\sum_{t=0}^{T-1}\E\normF{\nabla F(\bar W_t)}
\le\frac1{a-4b\sqrt r\gamma_1}
\Bigl[\frac{2\Delta}{\eta T}\notag\\
&\quad+\eta b^2rL
+8\eta b^2\tau rL
+16\beta \eta b^2\tau^2rL\notag\\
&\quad+8\beta\tau b\sqrt r\sigma
+4\beta\tau b\sqrt r\delta
+\frac{4b\sqrt r\sigma}{\beta T}\notag\\
&\quad+\frac{12\eta b^2rL}{\beta}
+\frac{4b\sqrt{\beta}\sqrt r\sigma}{\sqrt K}\notag\\
&\quad+\frac{4b\sqrt r\gamma_1}{\beta}
\bigl(5Lb\eta\sqrt r+\frac{\beta(\delta+\sigma)}\tau
\notag\\
&\quad +\frac{\sqrt{2L\Delta}+\delta+\sigma}T\bigr)\Bigr],
\label{eq:ns-base-bound}
\end{align}
where $a-4b\sqrt r\gamma_1\ge a/2$.
\end{theorem}

\begin{remark}
From Theorem~\ref{thm:ns-base}, let $\eta=K^{1/4}T^{-3/4}$, $\beta=K^{1/2}T^{-1/2}$ and $\tau=\lfloor T^{1/4}K^{-3/4}\rfloor$. Choose $T\ge K^3$ with $T>K$ and $\tau$ dividing $T$. The NS compression conditions impose an upper bound on $T$ that depends on $a/b$. On this interval,
\begin{equation}
\frac1T\sum_{t=0}^{T-1}\E\normF{\nabla F(\bar W_t)}
\le\mathcal O\bigl((KT)^{-1/4}\bigr).
\end{equation}
Taking $T=\Theta(1/(K\varepsilon^4))$ within this interval gives $T=\mathcal O(1/(K\varepsilon^4))$ SFO queries per worker and $\mathcal O(\varepsilon^{-3})$ synchronization events.
\end{remark}

\subsubsection{\texorpdfstring{FedLiMuon$^+$}{FedLiMuon+} with NS}

\begin{theorem}[Convergence of FedLiMuon$^+$ with NS]\label{thm:ns-plus}
Under Assumptions~\ref{asp:smooth}--\ref{asp:heterogeneity}, \ref{asp:lms}, \ref{asp:ns-direction} and the conditions of Lemma~\ref*{lem:rsvd}, let Algorithm~\ref{alg:fedlimuonplus} use~(\ref{eq:ns-model-update}), with $\beta\tau\le1$ and $B=\tau$. If
\begin{equation}
\label{eq:ns-plus-conditions}
\gamma_2\le\frac{a\beta}{48b\sqrt r},
\quad \gamma_1\le\frac{a\beta}{16b\sqrt r},
\end{equation}
then
\begin{align}
&\frac1T\sum_{t=0}^{T-1}\E\normF{\nabla F(\bar W_t)}\notag\\
&\le\frac1{a-4b\sqrt r\gamma_1}\Bigl[\frac{2\Delta}{\eta T}+b^2 rL\eta\bigl(1+8(1+\sqrt2)\tau+16\beta\tau^2\bigr)\notag\\
&\quad+\frac{4b\sqrt r\delta}{T}\sum_{t=0}^{T-1}
\bigl[1-(1-\beta)^{t-\lfloor t/\tau\rfloor\tau}\bigr]\notag\\
&\quad+4b\sqrt r\sigma\beta\sqrt\tau
+\frac{4b\sqrt r\gamma_1}{\beta}\Bigl(5Lb\eta\sqrt r\notag\\
&\quad+\frac{\beta(\delta+\sigma)}\tau
+\frac{\sqrt{2L\Delta}+\delta+\sigma}T\Bigr)\notag\\
&\quad+\frac{4b\sqrt r}{\sqrt K}\Bigl(\frac\sigma{\beta T}
+\frac{\beta\sigma+3Lb\eta\sqrt r}{\sqrt{\beta(2-\beta)}}\Bigr)\Bigr],
\label{eq:ns-plus-bound}
\end{align}
where $a-4b\sqrt r\gamma_1\ge3a/4$.
\end{theorem}

\begin{remark}
From Theorem~\ref{thm:ns-plus}, let $\eta=c_\eta K^{1/3}T^{-2/3}$, $\beta=c_\beta K^{1/3}T^{-2/3}$ and $\tau=\lfloor c_\tau T^{1/3}K^{-2/3}\rfloor$. Choose $T$ divisible by $\tau$ with $\tau\ge1$, $\beta<1$ and $\beta\tau\le1$. The NS compression conditions impose an upper bound on $T$ that depends on $a/b$. On this interval,
\begin{equation}
\frac1T\sum_{t=0}^{T-1}\E\normF{\nabla F(\bar W_t)}
\le\mathcal O\bigl((KT)^{-1/3}\bigr).
\end{equation}
Taking $T=\Theta(1/(K\varepsilon^3))$ within this interval gives $2T +2BT/\tau = 4T\mathcal O(1/(K\varepsilon^3))$ SFO queries per worker, including the auxiliary synchronization queries, and $T/\tau=\mathcal O(\varepsilon^{-2})$ synchronization events.
\end{remark}

For either polynomial in Lemma~\ref*{lem:ns-direction}, the hidden constants may depend on the fixed $a,b$ and the problem and schedule constants, but not on $K,T,\varepsilon$ or $q\ge1$. Taking $a=b=1$ gives the same finite-horizon Frobenius bounds and compression conditions as Theorems~\ref{thm:fedlimuon} and~\ref{thm:main}.

\section{Numerical Experiments}\label{sec:experiments}

In this section, we evaluate our FedLiMuon and FedLiMuon$^+$ on CIFAR-10~\citep{krizhevsky2009learning} image classification with ViT~\cite{dosovitskiy2020image} and ResNet-18~\citep{he2016deep}, and on Shakespeare character-level language modeling with NanoGPT~\citep{karpathy2023nanogpt}. In the experiments, we compare with FedAvg~\citep{mcmahan2017communication}, FedProx~\citep{li2020federated}, SCAFFOLD~\citep{karimireddy2020scaffold}, FedAdam~\citep{reddi2020adaptive}, Compressed Gluon, and three FedMuon variants~\citep{zhang2025provable,liu2025fedmuon,takezawa2026fedmuon}.

Here, the compressed Gluon with error feedback~\citep{qian2026communication} communicates at each optimization step. 
We match the total number of training samples it processes to that of the baselines. 
FedLiMuon$^+$ uses synchronization correction in the reported runs. 
Both FedLiMuon variants use cosine learning-rate annealing and RSVD oversampling $s=5$. 
Appendix~\ref*{app:implementation} lists the hyperparameters for each method.

In the result tables, full rank denotes uncompressed momentum, and $(\hat r_1,\hat r_2)$ gives the global and local momentum ranks. 
With identity compression, FedLiMuon recovers FedMuon~\citep{zhang2025provable} when initialization, updates, orthogonalization, and synchronization agree. 

\subsection{Pre-training ViT}\label{sec:exp_vit}
\begin{table}[!t]
\centering
\small
\caption{Performance comparison on ViT.}
\label{tab:main_results}
\setlength{\tabcolsep}{2pt}
\renewcommand{\arraystretch}{1.08}
\begin{tabular*}{\columnwidth}{@{\extracolsep{\fill}}lccc@{}}
\toprule
Method & \shortstack{Accuracy\\(\%) $\uparrow$} & \shortstack{Communication\\(MiB) $\downarrow$} & \shortstack{Memory\\(MiB) $\downarrow$} \\
\midrule
FedAvg~\citep{mcmahan2017communication} & 38.87 & 40.91 & 750.52 \\
FedAdam~\citep{reddi2020adaptive} & 44.08 & 40.91 & 750.52 \\
FedProx~\citep{li2020federated} & 39.62 & 61.37 & 770.98 \\
SCAFFOLD~\citep{karimireddy2020scaffold} & 38.65 & 61.37 & 832.44 \\
FedMuon~\citep{zhang2025provable} & 53.49 & 81.83 & 771.02 \\
FedMuon~\citep{liu2025fedmuon} & 54.48 & 102.28 & 791.48 \\
FedMuon~\citep{takezawa2026fedmuon} & 52.03 & 81.83 & 791.48 \\
Compressed Gluon~\citep{qian2026communication} & 45.87 & 46.89 & 771.00 \\
\midrule
FedLiMuon (Full) & 54.54 & 81.59 & 770.73 \\
FedLiMuon (32,32) & 54.52 & 50.06 & 759.91 \\
FedLiMuon (16,16) & 53.94 & 45.50 & 755.35 \\
\midrule
FedLiMuon$^+$ (Full) & \textbf{59.61} & 81.59 & 791.35 \\
FedLiMuon$^+$ (32,32) & 53.71 & 50.06 & 775.93 \\
FedLiMuon$^+$ (16,16) & 53.83 & 45.50 & 773.65 \\
\bottomrule
\end{tabular*}
\end{table}

In the experiment, we evaluate our methods on ViT trained from scratch on CIFAR-10. 
This Transformer-based image classifier allows us to study momentum compression in attention and feed-forward layers. 
We use a Dirichlet data partition to introduce heterogeneous client distributions and compare full-rank and compressed configurations.

\begin{figure}[!htbp]
\centering
\includegraphics[width=\columnwidth]{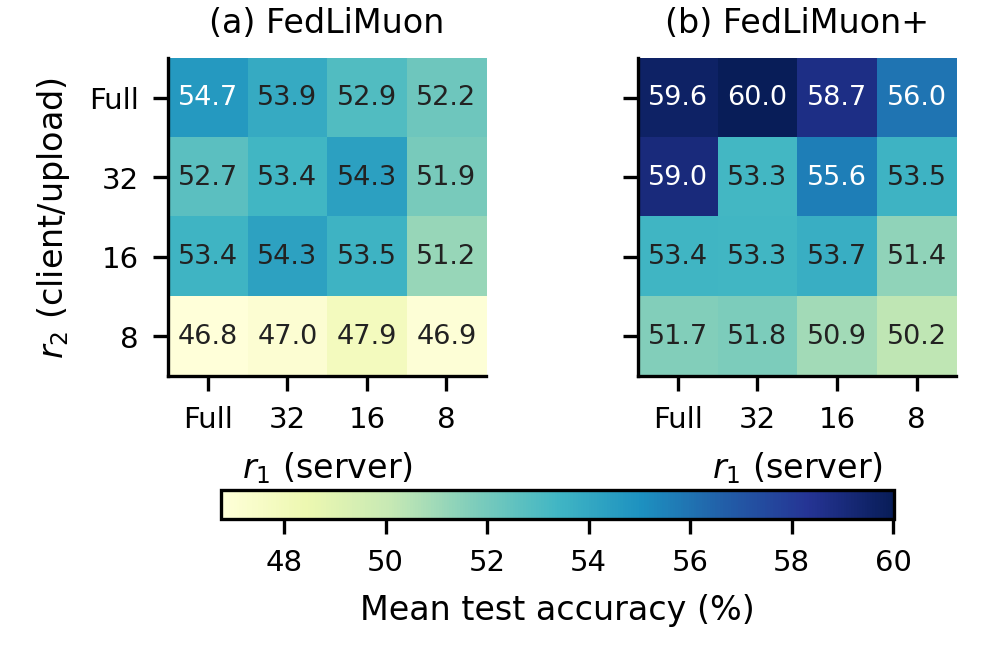}
\caption{Rank sensitivity on ViT. Mean test accuracy over the last 20 rounds.}
\label{fig:vit_rank_heatmap}
\end{figure}

As shown in Table~\ref{tab:main_results}, full-rank FedLiMuon$^+$ achieves the highest reported classification accuracy among the compared methods. 
To examine how compression affects this performance, we independently vary the global and local momentum ranks in Figure~\ref{fig:vit_rank_heatmap}. 
The local rank controls both the stored local momentum and its uplink compression, while the global rank controls compression of the aggregated momentum.

The heatmap shows that moderately reducing the global rank $r_1$ can preserve accuracy when the local momentum remains full rank. 
In contrast, reducing the local rank $r_2$ to the smallest tested value lowers accuracy across the tested global ranks. 
The effect of compressing both sides also depends on their combination, motivating separate choices for the two ranks. 
Figure~\ref{fig:vit_rank_heatmap} reports mean test accuracy over the final training rounds. Table~\ref{tab:main_results} quantifies the trade-off: FedLiMuon at ranks $(32,32)$ achieves 54.52\% accuracy versus 54.54\% at full rank, while reducing the reported communication from 81.59 to 50.06 MiB.

\subsection{Pre-training ResNet-18}\label{sec:exp_cnn}
\begin{table}[!t]
\centering
\small
\caption{Performance comparison on ResNet-18.}
\label{tab:results_resnet}
\setlength{\tabcolsep}{2pt}
\renewcommand{\arraystretch}{1.08}
\begin{tabular*}{\columnwidth}{@{\extracolsep{\fill}}lccc@{}}
\toprule
Method & \shortstack{Accuracy\\(\%) $\uparrow$} & \shortstack{Communication\\(MiB) $\downarrow$} & \shortstack{Memory\\(MiB) $\downarrow$} \\
\midrule
FedAvg~\citep{mcmahan2017communication} & 70.98 & 85.25 & 543.81 \\
FedAdam~\citep{reddi2020adaptive} & 80.03 & 85.25 & 543.81 \\
FedProx~\citep{li2020federated} & 68.13 & 85.25 & 575.88 \\
SCAFFOLD~\citep{karimireddy2020scaffold} & 67.43 & 85.25 & 670.77 \\
FedMuon~\citep{zhang2025provable} & 80.66 & 170.42 & 583.09 \\
FedMuon~\citep{liu2025fedmuon} & 80.74 & 213.05 & 629.06 \\
FedMuon~\citep{takezawa2026fedmuon} & 82.70 & 170.42 & 629.06 \\
Compressed Gluon~\citep{qian2026communication} & 60.01 & 132.14 & 585.42 \\
\midrule
FedLiMuon (Full) & 83.98 & 170.43 & 586.62 \\
FedLiMuon (32,32) & 78.52 & 94.03 & 552.07 \\
FedLiMuon (16,16) & 72.54 & 89.66 & 547.70 \\
\midrule
FedLiMuon$^+$ (Full) & \textbf{86.96} & 170.43 & 632.50 \\
FedLiMuon$^+$ (32,32) & 83.24 & 94.03 & 592.28 \\
FedLiMuon$^+$ (16,16) & 73.72 & 89.66 & 590.09 \\
\bottomrule
\end{tabular*}
\end{table}

We next evaluate our methods on CIFAR-10 using ResNet-18 with GroupNorm. 
This experiment extends the comparison to a convolutional architecture and examines communication efficiency under both IID and Dirichlet client partitions. 
We compare full-rank and compressed momentum settings.

Table~\ref{tab:results_resnet} shows that full-rank FedLiMuon$^+$ achieves the highest reported accuracy on this task. 
Its moderately compressed configuration remains competitive with the FedMuon baselines, whereas stronger compression reduces classification accuracy. 
We use FedAvg's cumulative communication as a common reference budget, so the marked points compare the methods at equal communication cost.

At this budget, moderately compressed FedLiMuon$^+$ remains close to its full-rank counterpart under both partitions. 
Stronger compression incurs a larger accuracy penalty, illustrating the trade-off between reducing the communication payload and preserving optimization performance.

\subsection{Pre-training NanoGPT}\label{sec:exp_nanogpt}
\begin{table}[!t]
\centering
\small
\caption{Performance comparison on NanoGPT.}
\label{tab:results_nanogpt}
\setlength{\tabcolsep}{2pt}
\renewcommand{\arraystretch}{1.08}
\begin{tabular*}{\columnwidth}{@{\extracolsep{\fill}}lccc@{}}
\toprule
Method & PPL $\downarrow$ & \shortstack{Communication\\(MiB) $\downarrow$} & \shortstack{Memory\\(MiB) $\downarrow$} \\
\midrule
FedAvg~\citep{mcmahan2017communication} & 11.103 & 24.64 & 216.29 \\
FedAdam~\citep{reddi2020adaptive} & 10.165 & 24.64 & 216.29 \\
FedProx~\citep{li2020federated} & 11.119 & 24.64 & 272.38 \\
SCAFFOLD~\citep{karimireddy2020scaffold} & 11.044 & 49.29 & 273.62 \\
FedMuon~\citep{zhang2025provable} & 4.8670 & 49.27 & 229.63 \\
FedMuon~\citep{liu2025fedmuon} & 4.9045 & 61.59 & 253.26 \\
FedMuon~\citep{takezawa2026fedmuon} & 4.8931 & 49.27 & 253.26 \\
Compressed Gluon~\citep{qian2026communication} & 6.5420 & 29.56 & 229.62 \\
\midrule
FedLiMuon (Full) & 4.9196 & 49.27 & 229.63 \\
FedLiMuon (32,32) & 5.0175 & 28.85 & 219.73 \\
FedLiMuon (16,16) & 5.0846 & 27.80 & 218.67 \\
\midrule
FedLiMuon$^+$ (Full) & \textbf{4.7996} & 49.27 & 240.94 \\
FedLiMuon$^+$ (32,32) & 4.9662 & 28.85 & 231.04 \\
FedLiMuon$^+$ (16,16) & 5.0014 & 27.80 & 229.99 \\
\bottomrule
\end{tabular*}
\end{table}

\begin{figure}[!htbp]
	\centering
	\includegraphics[width=\columnwidth]{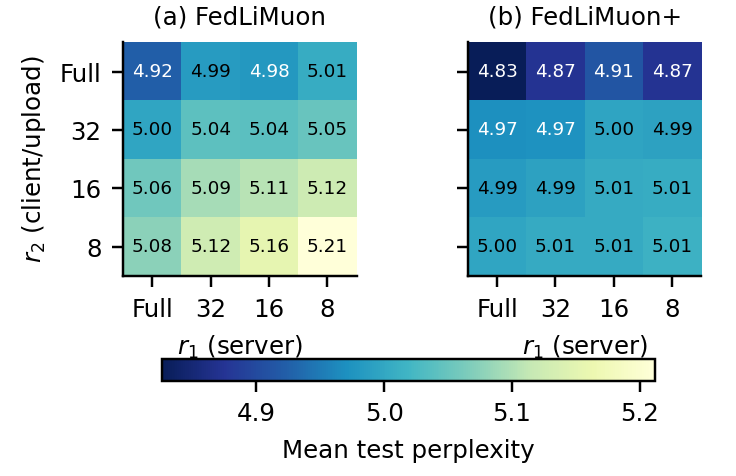}
	\caption{Rank sensitivity on NanoGPT. Mean test accuracy over the last 20 rounds.}
	\label{fig:nano_rank_heatmap}
\end{figure}

We further evaluate our methods on character-level language modeling by training NanoGPT on Shakespeare. This autoregressive Transformer predicts the next character from its preceding context, extending the evaluation from image classification to sequence modeling. We compare full-rank and low-rank configurations using test perplexity as the main performance measure.

As shown in Table~\ref{tab:results_nanogpt}, full-rank FedLiMuon$^+$ achieves the lowest test perplexity among the compared methods. For the compressed configurations, FedLiMuon$^+$ also attains lower perplexity than FedLiMuon at the corresponding ranks. Compression increases perplexity relative to the full-rank setting while reducing the reported communication cost. For example, FedLiMuon$^+$ at ranks $(32,32)$ reduces the reported communication from 49.27 to 28.85 MiB, while test perplexity increases from 4.7996 to 4.9662. This comparison quantifies the performance--communication trade-off for language modeling. 
Figure~\ref{fig:nano_rank_heatmap} also shows that moderately reducing the global rank $r_1$ can preserve accuracy when the local momentum remains full rank.

\FloatBarrier
\section{Conclusion}
In the paper, we proposed memory-efficient and communication-efficient FedLiMuon and FedLiMuon$^+$ algorithms for distributed matrix-variate optimization. Separate target ranks control low-rank compression of global and local momentum, reducing momentum state memory and enabling bidirectional compressed communication. Moreover, we proved that our FedLiMuon$^+$ achieves a lower sample complexity of $\mathcal{O}(\varepsilon^{-3})$ and a lower communication complexity of $\mathcal{O}(\varepsilon^{-2})$ for finding an $\varepsilon$-stationary solution. Extensive experiments on ViT, ResNet, and NanoGPT evaluate the benchmarked implementations and compression configurations.

{
    \small
    \bibliographystyle{ieeenat_fullname}
    \bibliography{references}

\begin{thebibliography}{56}
\providecommand{\natexlab}[1]{#1}
\providecommand{\url}[1]{\texttt{#1}}
\expandafter\ifx\csname urlstyle\endcsname\relax
  \providecommand{\doi}[1]{doi: #1}\else
  \providecommand{\doi}{doi: \begingroup \urlstyle{rm}\Url}\fi

\bibitem[Acar et~al.(2021)Acar, Zhao, Navarro, Mattina, Whatmough, and
  Saligrama]{acar2021federated}
Durmus Alp~Emre Acar, Yue Zhao, Ramon~Matas Navarro, Matthew Mattina, Paul~N
  Whatmough, and Venkatesh Saligrama.
\newblock Federated learning based on dynamic regularization.
\newblock \emph{arXiv preprint arXiv:2111.04263}, 2021.

\bibitem[Ahn et~al.(2025)Ahn, Xu, Abreu, Fan, Magakyan, Sharma, Zhan, and
  Langford]{ahn2025dion}
Kwangjun Ahn, Byron Xu, Natalie Abreu, Ying Fan, Gagik Magakyan, Pratyusha
  Sharma, Zheng Zhan, and John Langford.
\newblock {Dion}: Distributed orthonormalized updates.
\newblock \emph{arXiv preprint arXiv:2504.05295}, 2025.

\bibitem[Alistarh et~al.(2017)Alistarh, Grubic, Li, Tomioka, and
  Vojnovic]{alistarh2017qsgd}
Dan Alistarh, Demjan Grubic, Jerry Li, Ryota Tomioka, and Milan Vojnovic.
\newblock Qsgd: Communication-efficient sgd via gradient quantization and
  encoding.
\newblock \emph{Advances in neural information processing systems}, 30, 2017.

\bibitem[An et~al.(2025)An, Liu, Pan, Ren, Ma, Goldfarb, and Zhang]{an2026asgo}
Kang An, Yuxing Liu, Rui Pan, Yi Ren, Shiqian Ma, Donald Goldfarb, and Tong
  Zhang.
\newblock {ASGO}: Adaptive structured gradient optimization.
\newblock \emph{Advances in Neural Information Processing Systems}, 38, 2025.

\bibitem[Babakniya et~al.(2023)Babakniya, Elkordy, Ezzeldin, Liu, Song,
  El-Khamy, and Avestimehr]{babakniya2023slora}
Sara Babakniya, Ahmed~Roushdy Elkordy, Yahya~H Ezzeldin, Qingfeng Liu, Kee-Bong
  Song, Mostafa El-Khamy, and Salman Avestimehr.
\newblock Slora: Federated parameter efficient fine-tuning of language models.
\newblock \emph{arXiv preprint arXiv:2308.06522}, 2023.

\bibitem[Cutkosky and Orabona(2019)]{cutkosky2019momentum}
Ashok Cutkosky and Francesco Orabona.
\newblock Momentum-based variance reduction in non-convex sgd.
\newblock \emph{Advances in neural information processing systems}, 32, 2019.

\bibitem[Dosovitskiy(2020)]{dosovitskiy2020image}
Alexey Dosovitskiy.
\newblock An image is worth 16x16 words: Transformers for image recognition at
  scale.
\newblock \emph{arXiv preprint arXiv:2010.11929}, 2020.

\bibitem[Gruntkowska et~al.(2026)Gruntkowska, Gaponov, Tovmasyan, and
  Richt{\'a}rik]{gruntkowska2026error}
Kaja Gruntkowska, Alexander Gaponov, Zhirayr Tovmasyan, and Peter
  Richt{\'a}rik.
\newblock Error feedback for muon and friends.
\newblock In \emph{International Conference on Learning Representations}, pages
  94378--94449, 2026.

\bibitem[Gupta et~al.(2018)Gupta, Koren, and Singer]{gupta2018shampoo}
Vineet Gupta, Tomer Koren, and Yoram Singer.
\newblock Shampoo: Preconditioned stochastic tensor optimization.
\newblock In \emph{International Conference on Machine Learning}, pages
  1842--1850. PMLR, 2018.

\bibitem[Halko et~al.(2011)Halko, Martinsson, and Tropp]{halko2011finding}
Nathan Halko, Per-Gunnar Martinsson, and Joel~A Tropp.
\newblock Finding structure with randomness: Probabilistic algorithms for
  constructing approximate matrix decompositions.
\newblock \emph{SIAM review}, 53\penalty0 (2):\penalty0 217--288, 2011.

\bibitem[Hard et~al.(2018)Hard, Rao, Mathews, Ramaswamy, Beaufays, Augenstein,
  Eichner, Kiddon, and Ramage]{hard2018federated}
Andrew Hard, Kanishka Rao, Rajiv Mathews, Swaroop Ramaswamy, Fran{\c{c}}oise
  Beaufays, Sean Augenstein, Hubert Eichner, Chlo{\'e} Kiddon, and Daniel
  Ramage.
\newblock Federated learning for mobile keyboard prediction.
\newblock \emph{arXiv preprint arXiv:1811.03604}, 2018.

\bibitem[He et~al.(2016)He, Zhang, Ren, and Sun]{he2016deep}
Kaiming He, Xiangyu Zhang, Shaoqing Ren, and Jian Sun.
\newblock Deep residual learning for image recognition.
\newblock In \emph{Proceedings of the IEEE conference on computer vision and
  pattern recognition}, pages 770--778, 2016.

\bibitem[Huang et~al.(2026)Huang, Luo, and Chen]{huang2026limuon}
Feihu Huang, Yuning Luo, and Songcan Chen.
\newblock Limuon: Light and fast muon optimizer for large models.
\newblock pages 47263--47305, 2026.

\bibitem[Jordan et~al.(2024)Jordan, Jin, Boza, You, Cesista, Newhouse, and
  Bernstein]{jordan2024muon}
Keller Jordan, Yuchen Jin, Vlado Boza, Jiacheng You, Franz Cesista, Laker
  Newhouse, and Jeremy Bernstein.
\newblock {Muon}: An optimizer for hidden layers in neural networks.
\newblock \url{https://kellerjordan.github.io/posts/muon/}, 2024.

\bibitem[Jovanovi{\'c} et~al.(2026)Jovanovi{\'c}, Iacob, Safaryan, Modoranu,
  Sani, Shen, Qiu, Alistarh, and Lane]{jovanovic2026lordo}
Andrej Jovanovi{\'c}, Alex Iacob, Mher Safaryan, Ionut-Vlad Modoranu, Lorenzo
  Sani, William~F Shen, Xinchi Qiu, Dan Alistarh, and Nicholas~D Lane.
\newblock {LoRDO}: Distributed low-rank optimization with infrequent
  communication.
\newblock \emph{arXiv preprint arXiv:2602.04396}, 2026.

\bibitem[Karimireddy et~al.(2020)Karimireddy, Kale, Mohri, Reddi, Stich, and
  Suresh]{karimireddy2020scaffold}
Sai~Praneeth Karimireddy, Satyen Kale, Mehryar Mohri, Sashank Reddi, Sebastian
  Stich, and Ananda~Theertha Suresh.
\newblock Scaffold: Stochastic controlled averaging for federated learning.
\newblock In \emph{International conference on machine learning}, pages
  5132--5143. PMLR, 2020.

\bibitem[Karpathy(2023)]{karpathy2023nanogpt}
Andrej Karpathy.
\newblock nanogpt: The simplest, fastest repository for training/finetuning
  medium-sized gpts.
\newblock \emph{GitHub repository}, 2023.

\bibitem[Khanduri et~al.(2021)Khanduri, Sharma, Yang, Hong, Liu, Rajawat, and
  Varshney]{khanduri2021stem}
Prashant Khanduri, Pranay Sharma, Haibo Yang, Mingyi Hong, Jia Liu, Ketan
  Rajawat, and Pramod Varshney.
\newblock Stem: A stochastic two-sided momentum algorithm achieving
  near-optimal sample and communication complexities for federated learning.
\newblock \emph{Advances in Neural Information Processing Systems},
  34:\penalty0 6050--6061, 2021.

\bibitem[Kim and Oh(2026)]{kim2026ns}
Gyu~Yeol Kim and Min-hwan Oh.
\newblock Convergence of {Muon} with {Newton--Schulz}.
\newblock In \emph{International Conference on Learning Representations}, 2026.

\bibitem[Kingma and Ba(2014)]{kingma2014adam}
Diederik~P Kingma and Jimmy Ba.
\newblock Adam: A method for stochastic optimization.
\newblock \emph{arXiv preprint arXiv:1412.6980}, 2014.

\bibitem[Kone{\v{c}}n{\`y} et~al.(2016)Kone{\v{c}}n{\`y}, McMahan, Yu,
  Richt{\'a}rik, Suresh, and Bacon]{konevcny2016federated}
Jakub Kone{\v{c}}n{\`y}, H~Brendan McMahan, Felix~X Yu, Peter Richt{\'a}rik,
  Ananda~Theertha Suresh, and Dave Bacon.
\newblock Federated learning: Strategies for improving communication
  efficiency.
\newblock \emph{arXiv preprint arXiv:1610.05492}, 2016.

\bibitem[Krizhevsky(2009)]{krizhevsky2009learning}
Alex Krizhevsky.
\newblock Learning multiple layers of features from tiny images.
\newblock Technical report, University of Toronto, 2009.

\bibitem[Lee et~al.(2025)Lee, Park, Lee, Wagner, Seong, Bocklet, Lee, and
  Hwang]{lee2026fedsvd}
Seanie Lee, Sangwoo Park, Dong~Bok Lee, Dominik Wagner, Haebin Seong, Tobias
  Bocklet, Juho Lee, and Sung~Ju Hwang.
\newblock {FedSVD}: Adaptive orthogonalization for private federated learning
  with {LoRA}.
\newblock \emph{Advances in Neural Information Processing Systems}, 38, 2025.

\bibitem[Li and Hong(2025)]{li2025note}
Jiaxiang Li and Mingyi Hong.
\newblock A note on the convergence of muon.
\newblock \emph{arXiv preprint arXiv:2502.02900}, 2025.

\bibitem[Li et~al.(2021)Li, He, and Song]{li2021model}
Qinbin Li, Bingsheng He, and Dawn Song.
\newblock Model-contrastive federated learning.
\newblock In \emph{2021 IEEE/CVF Conference on Computer Vision and Pattern
  Recognition (CVPR)}, pages 10708--10717. IEEE, 2021.

\bibitem[Li et~al.(2020)Li, Sahu, Zaheer, Sanjabi, Talwalkar, and
  Smith]{li2020federated}
Tian Li, Anit~Kumar Sahu, Manzil Zaheer, Maziar Sanjabi, Ameet Talwalkar, and
  Virginia Smith.
\newblock Federated optimization in heterogeneous networks.
\newblock \emph{Proceedings of Machine learning and systems}, 2:\penalty0
  429--450, 2020.

\bibitem[Lin et~al.(2017)Lin, Han, Mao, Wang, and Dally]{lin2017deep}
Yujun Lin, Song Han, Huizi Mao, Yu Wang, and William~J Dally.
\newblock Deep gradient compression: Reducing the communication bandwidth for
  distributed training.
\newblock \emph{arXiv preprint arXiv:1712.01887}, 2017.

\bibitem[Liu et~al.(2025{\natexlab{a}})Liu, Shang, Zhou, Liu, Liu, and
  Liu]{liu2025fedmuon}
Junkang Liu, Fanhua Shang, Junchao Zhou, Hongying Liu, Yuanyuan Liu, and Jin
  Liu.
\newblock Fedmuon: Accelerating federated learning with matrix
  orthogonalization.
\newblock \emph{arXiv preprint arXiv:2510.27403}, 2025{\natexlab{a}}.

\bibitem[Liu et~al.(2025{\natexlab{b}})Liu, Su, Yao, Jiang, Lai, Du, Qin, Xu,
  Lu, Yan, et~al.]{liu2025muon}
Jingyuan Liu, Jianlin Su, Xingcheng Yao, Zhejun Jiang, Guokun Lai, Yulun Du,
  Yidao Qin, Weixin Xu, Enzhe Lu, Junjie Yan, et~al.
\newblock Muon is scalable for llm training.
\newblock \emph{arXiv preprint arXiv:2502.16982}, 2025{\natexlab{b}}.

\bibitem[Loshchilov and Hutter(2019)]{loshchilov2017decoupled}
Ilya Loshchilov and Frank Hutter.
\newblock Decoupled weight decay regularization.
\newblock In \emph{International Conference on Learning Representations}, 2019.

\bibitem[McMahan et~al.(2017)McMahan, Moore, Ramage, Hampson, and
  y~Arcas]{mcmahan2017communication}
Brendan McMahan, Eider Moore, Daniel Ramage, Seth Hampson, and Blaise~Aguera y
  Arcas.
\newblock Communication-efficient learning of deep networks from decentralized
  data.
\newblock In \emph{Artificial intelligence and statistics}, pages 1273--1282.
  Pmlr, 2017.

\bibitem[Nam et~al.(2021)Nam, Moon, and Oh]{hyeon2021fedpara}
Hyeon-Woo Nam, Ye-Bin Moon, and Tae-Hyun Oh.
\newblock Fedpara: Low-rank hadamard product for communication-efficient
  federated learning.
\newblock \emph{arXiv preprint arXiv:2108.06098}, 2021.

\bibitem[Nguyen et~al.(2017)Nguyen, Liu, Scheinberg, and
  Tak{\'a}{\v{c}}]{nguyen2017sarah}
Lam~M Nguyen, Jie Liu, Katya Scheinberg, and Martin Tak{\'a}{\v{c}}.
\newblock Sarah: A novel method for machine learning problems using stochastic
  recursive gradient.
\newblock In \emph{International conference on machine learning}, pages
  2613--2621. PMLR, 2017.

\bibitem[Pethick et~al.(2025)Pethick, Xie, Antonakopoulos, Zhu, Silveti-Falls,
  and Cevher]{pethick2025training}
Thomas Pethick, Wanyun Xie, Kimon Antonakopoulos, Zhenyu Zhu, Antonio
  Silveti-Falls, and Volkan Cevher.
\newblock Training deep learning models with norm-constrained lmos.
\newblock \emph{arXiv preprint arXiv:2502.07529}, 2025.

\bibitem[Philippenko and Dieuleveut(2020)]{philippenko2020bidirectional}
Constantin Philippenko and Aymeric Dieuleveut.
\newblock Bidirectional compression in heterogeneous settings for distributed
  or federated learning with partial participation: tight convergence
  guarantees.
\newblock \emph{arXiv preprint arXiv:2006.14591}, 2020.

\bibitem[Polyak(1964)]{polyak1964some}
Boris~T Polyak.
\newblock Some methods of speeding up the convergence of iteration methods.
\newblock \emph{Ussr computational mathematics and mathematical physics},
  4\penalty0 (5):\penalty0 1--17, 1964.

\bibitem[Qian et~al.(2026)Qian, Gaponov, Malinovsky, and
  Richt{\'a}rik]{qian2026communication}
Xun Qian, Alexander Gaponov, Grigory Malinovsky, and Peter Richt{\'a}rik.
\newblock Communication-efficient gluon in federated learning.
\newblock \emph{arXiv preprint arXiv:2604.10689}, 2026.

\bibitem[Reddi et~al.(2020)Reddi, Charles, Zaheer, Garrett, Rush,
  Kone{\v{c}}n{\`y}, Kumar, and McMahan]{reddi2020adaptive}
Sashank Reddi, Zachary Charles, Manzil Zaheer, Zachary Garrett, Keith Rush,
  Jakub Kone{\v{c}}n{\`y}, Sanjiv Kumar, and H~Brendan McMahan.
\newblock Adaptive federated optimization.
\newblock \emph{arXiv preprint arXiv:2003.00295}, 2020.

\bibitem[Refael et~al.(2025)Refael, Smorodinsky, Tirer, and
  Lindenbaum]{refael2026sumo}
Yehonathan Refael, Guy Smorodinsky, Tom Tirer, and Ofir Lindenbaum.
\newblock {SUMO}: Subspace-aware moment-orthogonalization for accelerating
  memory-efficient {LLM} training.
\newblock \emph{Advances in Neural Information Processing Systems}, 38, 2025.

\bibitem[Richt{\'a}rik et~al.(2021)Richt{\'a}rik, Sokolov, and
  Fatkhullin]{richtarik2021ef21}
Peter Richt{\'a}rik, Igor Sokolov, and Ilyas Fatkhullin.
\newblock Ef21: A new, simpler, theoretically better, and practically faster
  error feedback.
\newblock \emph{Advances in Neural Information Processing Systems},
  34:\penalty0 4384--4396, 2021.

\bibitem[Rieke et~al.(2020)Rieke, Hancox, Li, Milletari, Roth, Albarqouni,
  Bakas, Galtier, Landman, Maier-Hein, et~al.]{rieke2020future}
Nicola Rieke, Jonny Hancox, Wenqi Li, Fausto Milletari, Holger~R Roth, Shadi
  Albarqouni, Spyridon Bakas, Mathieu~N Galtier, Bennett~A Landman, Klaus
  Maier-Hein, et~al.
\newblock The future of digital health with federated learning.
\newblock \emph{NPJ digital medicine}, 3\penalty0 (1):\penalty0 119, 2020.

\bibitem[Robbins and Monro(1951)]{robbins1951stochastic}
Herbert Robbins and Sutton Monro.
\newblock A stochastic approximation method.
\newblock \emph{The annals of mathematical statistics}, pages 400--407, 1951.

\bibitem[Sfyraki and Wang(2026)]{sfyrakilions}
Maria-Eleni Sfyraki and Jun-Kun Wang.
\newblock Lions and muons: Optimization via stochastic frank-{W}olfe under
  heavy-tailed noise.
\newblock In \emph{Proceedings of the 43rd International Conference on Machine
  Learning}, pages 109388--109428. PMLR, 2026.

\bibitem[Shen et~al.(2025)Shen, Huang, Huang, Shen, and
  Zhang]{shen2025convergence}
Wei Shen, Ruichuan Huang, Minhui Huang, Cong Shen, and Jiawei Zhang.
\newblock On the convergence analysis of muon.
\newblock \emph{arXiv preprint arXiv:2505.23737}, 2025.

\bibitem[Sutskever et~al.(2013)Sutskever, Martens, Dahl, and
  Hinton]{sutskever2013importance}
Ilya Sutskever, James Martens, George Dahl, and Geoffrey Hinton.
\newblock On the importance of initialization and momentum in deep learning.
\newblock In \emph{International conference on machine learning}, pages
  1139--1147. pmlr, 2013.

\bibitem[Takezawa et~al.(2026)Takezawa, Koloskova, Jiang, and
  Stich]{takezawa2026fedmuon}
Yuki Takezawa, Anastasia Koloskova, Xiaowen Jiang, and Sebastian Stich.
\newblock Fedmuon: Federated learning with bias-corrected lmo-based
  optimization.
\newblock In \emph{International Conference on Learning Representations}, pages
  39538--39569, 2026.

\bibitem[Vogels et~al.(2019)Vogels, Karimireddy, and Jaggi]{vogels2019powersgd}
Thijs Vogels, Sai~Praneeth Karimireddy, and Martin Jaggi.
\newblock Powersgd: Practical low-rank gradient compression for distributed
  optimization.
\newblock \emph{Advances in Neural Information Processing Systems}, 32, 2019.

\bibitem[Wang et~al.(2026)Wang, Wu, Liwang, Yi, and
  Hong]{wang2026practicalmuon}
Haonan Wang, Yu Wu, Minghui Liwang, Xinlei Yi, and Yiguang Hong.
\newblock Convergence of practical {Muon}.
\newblock \emph{arXiv preprint arXiv:2609.33152}, 2026.

\bibitem[Yan and Huang(2026)]{yan2026fedcomuon}
Wang Yan and Feihu Huang.
\newblock Federated compositional muon optimizer for matrix-wise models.
\newblock \emph{arXiv preprint arXiv:2608.12710}, 2026.

\bibitem[Yan et~al.(2025)Yan, Zhang, Wang, and Cao]{yan2025problem}
Wenjing Yan, Kai Zhang, Xiaolu Wang, and Xuanyu Cao.
\newblock Problem-parameter-free federated learning.
\newblock In \emph{International Conference on Learning Representations}, 2025.

\bibitem[Ye et~al.(2024)Ye, Wang, Chai, Li, Li, Xu, Du, Wang, and
  Chen]{learningopenfedllm}
Rui Ye, Wenhao Wang, Jingyi Chai, Dihan Li, Zexi Li, Yinda Xu, Yaxin Du,
  Yanfeng Wang, and Siheng Chen.
\newblock {OpenFedLLM}: Training large language models on decentralized private
  data via federated learning.
\newblock In \emph{Proceedings of the 30th ACM SIGKDD Conference on Knowledge
  Discovery and Data Mining}, pages 6137--6147, 2024.

\bibitem[You et~al.(2018)You, Zhang, Hsieh, Demmel, and
  Keutzer]{you2018imagenet}
Yang You, Zhao Zhang, Cho-Jui Hsieh, James Demmel, and Kurt Keutzer.
\newblock Imagenet training in minutes.
\newblock In \emph{Proceedings of the 47th international conference on parallel
  processing}, pages 1--10, 2018.

\bibitem[Yu et~al.(2019{\natexlab{a}})Yu, Jin, and Yang]{yu2019linear}
Hao Yu, Rong Jin, and Sen Yang.
\newblock On the linear speedup analysis of communication efficient momentum
  sgd for distributed non-convex optimization.
\newblock In \emph{International conference on machine learning}, pages
  7184--7193. PMLR, 2019{\natexlab{a}}.

\bibitem[Yu et~al.(2019{\natexlab{b}})Yu, Yang, and Zhu]{yu2019parallel}
Hao Yu, Sen Yang, and Shenghuo Zhu.
\newblock Parallel restarted sgd with faster convergence and less
  communication: Demystifying why model averaging works for deep learning.
\newblock In \emph{Proceedings of the AAAI conference on artificial
  intelligence}, pages 5693--5700, 2019{\natexlab{b}}.

\bibitem[Zhang and Gao(2025)]{zhang2025provable}
Xinwen Zhang and Hongchang Gao.
\newblock On provable benefits of muon in federated learning.
\newblock \emph{arXiv preprint arXiv:2510.03866}, 2025.

\bibitem[Zhao et~al.(2024)Zhao, Zhang, Chen, Wang, Anandkumar, and
  Tian]{zhao2024galore}
Jiawei Zhao, Zhenyu Zhang, Beidi Chen, Zhangyang Wang, Anima Anandkumar, and
  Yuandong Tian.
\newblock {Galore}: Memory-efficient llm training by gradient low-rank
  projection.
\newblock \emph{arXiv preprint arXiv:2403.03507}, 2024.

\end{thebibliography}
}

\ifdefined\MainPaperOnly
\else
    \setcounter{figure}{0}
\setcounter{table}{0}
\setcounter{equation}{0}
\renewcommand{\thefigure}{S\arabic{figure}}
\renewcommand{\thetable}{S\arabic{table}}
\renewcommand{\theequation}{S\arabic{equation}}

\onecolumn
\raggedbottom
\begin{center}
    \Large\bfseries
    \thetitle\par
    \medskip
    \normalfont\Large Supplementary Material
\end{center}

\appendix
\section{Common Notation and Lemmas}\label{app:common}

We bound the compression error, one-step descent, local model drift, and momentum uploaded at synchronization.
For clarity, we use the superscripts $-$ and $+$ to denote
the states immediately before and after synchronization,
respectively. At non-synchronization steps, these states
coincide. For simplicity, we write
$W_t^{(k)}=W_t^{k,+}$ and $M_t^{(k)}=M_t^{k,+}$. Define
\[
\bar M_t^\pm=\frac1K\sum_{k=1}^K M_t^{k,\pm},\qquad
\bar W_t^\pm=\frac1K\sum_{k=1}^K W_t^{k,\pm},\qquad
\bar M_t=\bar M_t^+,\quad\bar W_t=\bar W_t^+=\bar W_t^-.
\]
Local updates produce $W_{t+1}^{k,-}$ and $M_{t+1}^{k,-}$. For SVD updates,
$\|W_{t+1}^{k,-}-W_t^{k,+}\|_F\le\eta\sqrt r$.
For NS updates under Assumption~\ref*{asp:ns-direction}, replace $\eta$ by $b\eta$.
Model averaging preserves $\bar W_t$, so the descent inequalities telescope across synchronization steps.

Let write $C_i$ for rank-$\hat r_i$ RSVD reconstruction for $i-1,2$, and let $\mathcal S=\{0,\tau,\ldots,(R-1)\tau\}$.
At each synchronization $t\in\mathcal S$, worker $k$ applies $C_2$ with a fresh sketch to
\[
N_t^k=\begin{cases}
M_t^{k,-},&\text{FedLiMuon},\\
M_t^{k,-}+D_t^k,&\text{FedLiMuon$^+$},
\end{cases}
\qquad \bar N_t=\frac1K\sum_k N_t^k.
\]
For FedLiMuon$^+$, each worker retains $W_t^{k,-}$ after receiving $\bar W_t^-$. It draws $B=\tau$ fresh auxiliary samples independently of the preceding history and computes
\begin{equation}\label{eq:sync-transport}
D_t^k=\frac1B\sum_{b=1}^B\bigl[\nabla f^{(k)}(\bar W_t^-,\xi_{t,b}^k)-\nabla f^{(k)}(W_t^{k,-},\xi_{t,b}^k)\bigr],
\qquad N_t^k=M_t^{k,-}+D_t^k.
\end{equation}
Each gradient pair uses the same auxiliary sample. At initialization, $D_0^k=0$ and no auxiliary samples are drawn.
The server reconstructs $H_t=K^{-1}\sum_k C_2(N_t^k)$ and forms $\widetilde M_t=C_1(H_t)$. In clients, we set
\begin{equation}\label{eq:sync-overwrite}
W_t^{k,+}=\bar W_t^-,\qquad M_t^{k,+}=\widetilde M_t.
\end{equation}
Between synchronizations the $-$ and $+$ states coincide.
Here $\widetilde W_t$ in Algorithm~\ref*{alg:fedlimuon} denotes $\bar W_t^-$, and $W_T$ denotes the final model averaged across workers, with a final aggregation if needed.

Let $\rho_t^{(k)}$ denote the local momentum compression error and $\mathcal E_{2,t}$ and $\mathcal E_{1,t}$ the uplink and downlink errors, respectively. Then
\[
\begin{aligned}
\widehat M_t^{(k)}&=C_2(M_t^{k,+}),\qquad
\rho_t^{(k)}=\rho_t^k=M_t^{k,+}-\widehat M_t^{(k)},\qquad
\bar\rho_t=\frac1K\sum_k\rho_t^k,\\
\mathcal E_{2,t}&=\bar N_t-H_t,\qquad
\mathcal E_{1,t}=H_t-C_1(H_t),\qquad
\mathcal E_t=\mathcal E_{2,t}+\mathcal E_{1,t}=\bar N_t-C_1(H_t).
\end{aligned}
\]
Repeated occurrences of a compression result use the same sketch realization.
Local momentum compression and upload compression are performed separately.
Sampling errors have zero conditional mean given the preceding history. Hence errors from different sampling steps are orthogonal in expectation.

\begin{lemma}[RSVD compression bounds]\label{lem:rsvd}
Let $\hat r_i,s_i\in\mathbb N$ satisfy $\hat r_i\ge2$, $s_i\ge2$ and $\hat r_i+s_i\le r=\min(m,n)$ for $i=1,2$. Define
\begin{equation}\label{eq:rsvd-compressor-definition}
C_i(A)=Q_i[Q_i^\top A]_{\hat r_i},\qquad
Q_i^\top Q_i=I,\qquad \operatorname{range}(A\Omega_i)\subseteq\operatorname{range}(Q_i),
\end{equation}
where $\Omega_i\in\mathbb R^{n\times(\hat r_i+s_i)}$ is a fresh standard Gaussian sketch drawn conditionally independently across workers given the sampling history as specified after Algorithm~\ref*{alg:rsvd}.
Assume that, almost surely, every local input $A\in\{M_t^{k,+},N_t^k\}$ and every actual server input $H_t$ satisfy
\begin{equation}\label{eq:rsvd-tail}
\|A-[A]_{\hat r_2}\|_F\le\theta_2\|A\|_F,\qquad
\|H_t-[H_t]_{\hat r_1}\|_F\le\theta_1\|H_t\|_F\quad(t\in\mathcal S),
\end{equation}
with fixed $\theta_1,\theta_2\in(0,1)$, uniformly over the corresponding calls. Set
\begin{equation}\label{eq:rsvd-precisions}
\gamma_2=\sqrt{1+\frac{\hat r_2}{s_2-1}}\theta_2,\qquad
\gamma_1=\gamma_2+\sqrt{1+\frac{\hat r_1}{s_1-1}}\theta_1.
\end{equation}
The first bound holds at every local update. The remaining bounds hold at synchronization times $t\in\mathcal S$.
\begin{align}
\E\|\rho_t^k\|_F
&\le\gamma_2\E\|M_t^{k,+}\|_F,\label{eq:rsvd-gamma2}\\
\E\|\mathcal E_{2,t}\|_F
&\le\frac{\gamma_2}{K}\sum_k\E\|N_t^k\|_F,\label{eq:rsvd-uplink-residual}\\
\E\|\mathcal E_{1,t}\|_F
&\le\frac{\gamma_1-\gamma_2}{K}\sum_k\E\|N_t^k\|_F,\label{eq:rsvd-downlink-residual}\\
\E\|\mathcal E_t\|_F
&\le\frac{\gamma_1}{K}\sum_k\E\|N_t^k\|_F.\label{eq:rsvd-gamma1}
\end{align}
Here $\gamma_1$ bounds the total communication residual, while $\gamma_1-\gamma_2$ is the downlink-only coefficient. The local input bound also gives $\E\|N_t^k-C_2(N_t^k)\|_F\le\gamma_2\E\|N_t^k\|_F$. For every sketch realization, $\operatorname{rank}(C_i(A))\le\hat r_i$ and $\|C_i(A)\|_F\le\|A\|_F$.
\end{lemma}
\begin{proof}
Condition on the pre-sketch history $\mathcal G$, with $A$ fixed. Write
\[
A=U\begin{bmatrix}\Sigma_1&0\\0&\Sigma_2\end{bmatrix}V^\top,
\qquad V=[V_1,V_2],\quad V_1\in\mathbb R^{n\times\hat r},
\]
with $\Sigma_1\in\mathbb R^{\hat r\times\hat r}$ and $\Sigma_2\in\mathbb R^{(m-\hat r)\times(n-\hat r)}$, and set
\begin{equation}\label{eq:rsvd-comparison-matrix}
\Omega_1=V_1^\top\Omega,\qquad
\Omega_2=V_2^\top\Omega,\qquad
X=A\Omega\Omega_1^\dagger V_1^\top.
\end{equation}
The Gaussian blocks are conditionally independent and $\Omega_1$ has full row rank almost surely, so
\begin{align*}
&\operatorname{rank}(X)\le\hat r,\qquad
\operatorname{range}(X)\subseteq\operatorname{range}(A\Omega)\subseteq\operatorname{range}(Q),\\
&U^\top(A-X)V
=\begin{bmatrix}0&0\\-\Sigma_2\Omega_2\Omega_1^\dagger&\Sigma_2\end{bmatrix}.
\end{align*}
For any $D\in\mathbb R^{(\hat r+s)\times n}$,
\begin{equation}\label{eq:rsvd-truncation-bound}
\|A-QD\|_F^2
=\|(I-QQ^\top)A\|_F^2+\|Q^\top A-D\|_F^2,
\end{equation}
so $C(A)=Q[Q^\top A]_{\hat r}$ minimizes the error over matrices of rank at most $\hat r$ in $\operatorname{range}(Q)$. The Gaussian moment identities in \citet[Propositions~10.1 and~10.2]{halko2011finding} give
\begin{align}
\E[\|A-C(A)\|_F^2\mid\mathcal G]
&\le\E[\|A-X\|_F^2\mid\mathcal G]\notag\\
&=\|\Sigma_2\|_F^2+\E[\|\Sigma_2\Omega_2\Omega_1^\dagger\|_F^2\mid\mathcal G]\notag\\
&=\|\Sigma_2\|_F^2\left(1+\E[\|\Omega_1^\dagger\|_F^2\mid\mathcal G]\right)\notag\\
&=\left(1+\frac{\hat r}{s-1}\right)\|A-[A]_{\hat r}\|_F^2,
\label{eq:rsvd-conditional-square}\\
\E[\|A-C(A)\|_F\mid\mathcal G]
&\le\bigl(\E[\|A-C(A)\|_F^2\mid\mathcal G]\bigr)^{1/2}\notag\\
&\le\sqrt{1+\frac{\hat r}{s-1}}\|A-[A]_{\hat r}\|_F,
\label{eq:rsvd-conditional-error}
\end{align}
where the last two lines use conditional Jensen's inequality.

For $A\in\{M_t^{k,+},N_t^k\}$, the local tail condition yields
\begin{align*}
\E\|A-C_2(A)\|_F
&=\E\!\left[\E[\|A-C_2(A)\|_F\mid\mathcal G]\right]\\
&\le\sqrt{1+\frac{\hat r_2}{s_2-1}}\theta_2\E\|A\|_F
=\gamma_2\E\|A\|_F.
\end{align*}
Also, $\operatorname{rank}(C_i(A))\le\hat r_i$ and
\begin{equation}\label{eq:rsvd-contraction}
\|C_i(A)\|_F=\|[Q_i^\top A]_{\hat r_i}\|_F
\le\|Q_i^\top A\|_F\le\|A\|_F.
\end{equation}

Let $\mathcal G_t^{\rm srv}$ contain the history, current upload inputs and upload sketches before the fresh server sketch, so $\frac1K\sum_k C_2(N_t^k)$ is measurable with respect to it. By the local bounds, the server tail condition and total expectation,
\begin{align}
&
\E\|\bar N_t -\frac1K\sum_k C_2(N_t^k)\|_F
\le\frac1K\sum_k\E\|N_t^k-C_2(N_t^k)\|_F
\le\frac{\gamma_2}{K}\sum_k\E\|N_t^k\|_F,\notag\\
&
\E\|\frac1K\sum_k C_2(N_t^k)\|_F
\le\frac1K\sum_k\E\|C_2(N_t^k)\|_F
\le\frac1K\sum_k\E\|N_t^k\|_F,
\label{eq:a1-aggregate}\\
&
\E[\|\frac1K\sum_k C_2(N_t^k)-C_1\!\left(\frac1K\sum_k C_2(N_t^k)\right)\|_F\mid\mathcal G_t^{\rm srv}] \le\sqrt{1+\frac{\hat r_1}{s_1-1}}\|\frac1K\sum_k C_2(N_t^k)-[\frac1K\sum_k C_2(N_t^k)]_{\hat r_1}\|_F\notag\\
&\le(\gamma_1-\gamma_2)\|\frac1K\sum_k C_2(N_t^k)\|_F,
\label{eq:rsvd-server-conditional}\displaybreak[1]\\
&
\E\|\frac1K\sum_k C_2(N_t^k)-C_1\!\left(\frac1K\sum_k C_2(N_t^k)\right)\|_F =\E\!\left[\E[\|\frac1K\sum_k C_2(N_t^k)-C_1\!\left(\frac1K\sum_k C_2(N_t^k)\right)\|_F\mid\mathcal G_t^{\rm srv}]\right]\notag\\
&\le(\gamma_1-\gamma_2)\E\|\frac1K\sum_k C_2(N_t^k)\|_F
\le\frac{\gamma_1-\gamma_2}{K}\sum_k\E\|N_t^k\|_F,\notag\\
&
\E\|\bar N_t -C_1\!\left(\frac1K\sum_k C_2(N_t^k)\right)\|_F \le\E\|\bar N_t -\frac1K\sum_k C_2(N_t^k)\|_F +\E\|\frac1K\sum_k C_2(N_t^k)-C_1\!\left(\frac1K\sum_k C_2(N_t^k)\right)\|_F
\notag\\
&\le\frac{\gamma_1}{K}\sum_k\E\|N_t^k\|_F.
\label{eq:a1-sync-chain}
\end{align}
\end{proof}

Although each upload has rank at most $\hat r_2$, their average $H_t$ can have rank as high as $\min\{K\hat r_2,r\}$. We therefore impose the spectral-tail condition on $H_t$ separately.

The next two lemmas apply to both algorithms with exact SVD updates and a constant step size $\eta$.

\begin{lemma}[Muon descent inequality]\label{lem:common-descent}
Given Assumptions~\ref*{asp:smooth}, \ref*{asp:variance} and~\ref*{asp:heterogeneity},
\begin{align}
&F(\bar{W}_{t+1})
\le
	F(\bar{W}_t)
	- \frac{\eta}{2} \|\nabla F(\bar{W}_t)\|_F + 2\eta\sqrt{r} \cdot \frac{1}{K} \sum_{k=1}^K \|\bar{M}_t - M_t^{(k)}\|_F
	+ \frac{\eta^2 r L}{2}\notag\\
&\quad
	+ 2\eta\sqrt{r} L \cdot \frac{1}{K} \sum_{k=1}^K \|\bar{W}_t - W_t^{(k)}\|_F + 2\eta\sqrt{r} \Bigl\|\frac{1}{K}\sum_{k=1}^K \nabla f^{(k)}(W_t^{(k)}) - \frac{1}{K}\sum_{k=1}^K M_t^{(k)}\Bigr\|_F - \frac{\eta}{2} \cdot \frac{1}{K}\sum_{k=1}^K \|M_t^{(k)}\|_* .
\label{eq:common-statement}
\end{align}
\end{lemma}

\begin{proof}
Inserting $\bar M_t = \frac{1}{K}\sum_{k=1}^K M_t^{(k)}$ and using $\langle M_t^{(k)}, U_t^{(k)}(V_t^{(k)})^\top \rangle = \|M_t^{(k)}\|_*$:
\begin{align}
&\Bigl\langle \nabla F(\bar{W}_t), \frac{1}{K}\sum_{k=1}^K U_t^{(k)} (V_t^{(k)})^\top \Bigr\rangle =
	\frac{1}{K}\sum_{k=1}^K \bigl\langle \nabla F(\bar{W}_t) - \bar{M}_t, \, U_t^{(k)} (V_t^{(k)})^\top \bigr\rangle + \frac{1}{K}\sum_{k=1}^K \bigl\langle \bar{M}_t - M_t^{(k)}, \, U_t^{(k)} (V_t^{(k)})^\top \bigr\rangle\notag\\
&\quad + \frac{1}{K}\sum_{k=1}^K \|M_t^{(k)}\|_* .
\label{eq:common-inner-expansion}
\end{align}

For the third term of \eqref{eq:common-inner-expansion}, the reverse triangle inequality
\[
\|M_t^{(k)}\|_* \ge \|\nabla F(\bar{W}_t)\|_F - \|\nabla F(\bar{W}_t) - \bar{M}_t\|_F - \|\bar{M}_t - M_t^{(k)}\|_F
\]
averaged over $k$ gives
\begin{equation}
\frac{1}{K}\sum_{k=1}^K \|M_t^{(k)}\|_*
\,\ge\, \|\nabla F(\bar{W}_t)\|_F
     - \|\nabla F(\bar{W}_t) - \bar{M}_t\|_F
     - \frac{1}{K}\sum_{k=1}^K \|\bar{M}_t - M_t^{(k)}\|_F .
\label{eq:common-nuclear-lb}
\end{equation}
For the first two terms, Cauchy--Schwarz together with $\|U_t^{(k)}(V_t^{(k)})^\top\|_F \le \sqrt{r}$ gives
\begin{align}
&\Bigl| \frac{1}{K}\sum_{k=1}^K \bigl\langle \nabla F(\bar{W}_t) - \bar{M}_t, \, U_t^{(k)} (V_t^{(k)})^\top \bigr\rangle \Bigr| \le
	\sqrt{r}\,\|\nabla F(\bar{W}_t) - \bar{M}_t\|_F,\notag\\
&\Bigl| \frac{1}{K}\sum_{k=1}^K \bigl\langle \bar{M}_t - M_t^{(k)}, \, U_t^{(k)} (V_t^{(k)})^\top \bigr\rangle \Bigr| \le
	\sqrt{r} \cdot \frac{1}{K}\sum_{k=1}^K \|\bar{M}_t - M_t^{(k)}\|_F .
\label{eq:common-cross-bounds}
\end{align}
By the triangle inequality and Assumption~\ref*{asp:smooth},
\begin{align}
&\|\nabla F(\bar{W}_t) - \bar{M}_t\|_F
\le
	\Bigl\|\nabla F(\bar{W}_t) - \frac{1}{K}\sum_{k=1}^K \nabla f^{(k)}(W_t^{(k)})\Bigr\|_F + \Bigl\|\frac{1}{K}\sum_{k=1}^K \nabla f^{(k)}(W_t^{(k)}) - \frac{1}{K}\sum_{k=1}^K M_t^{(k)}\Bigr\|_F\notag\\
&\le
	L \cdot \frac{1}{K}\sum_{k=1}^K \|\bar{W}_t - W_t^{(k)}\|_F + \Bigl\|\frac{1}{K}\sum_{k=1}^K \nabla f^{(k)}(W_t^{(k)}) - \frac{1}{K}\sum_{k=1}^K M_t^{(k)}\Bigr\|_F .
\label{eq:common-gap-decomp}
\end{align}
Substituting \eqref{eq:common-cross-bounds} into \eqref{eq:common-inner-expansion},
\begin{align}
&\Bigl\langle \nabla F(\bar{W}_t), \frac{1}{K}\sum_{k=1}^K U_t^{(k)} (V_t^{(k)})^\top \Bigr\rangle \ge
	- \sqrt{r}\,\|\nabla F(\bar{W}_t) - \bar{M}_t\|_F
	- \sqrt{r} \cdot \frac{1}{K}\sum_{k=1}^K \|\bar{M}_t - M_t^{(k)}\|_F + \frac1K\sum_{k=1}^K\|M_t^{(k)}\|_*\notag\\
&\ge
	\frac{1}{2}\|\nabla F(\bar{W}_t)\|_F
	+ \frac{1}{2}\frac1K\sum_{k=1}^K\|M_t^{(k)}\|_* - \Bigl(\sqrt{r} + \frac{1}{2}\Bigr)
	  \Bigl(\|\nabla F(\bar{W}_t) - \bar{M}_t\|_F
	  + \frac{1}{K}\sum_{k=1}^K \|\bar{M}_t - M_t^{(k)}\|_F\Bigr)\notag\\
&\ge
	\frac{1}{2}\|\nabla F(\bar{W}_t)\|_F
	+ \frac{1}{2} \cdot \frac{1}{K}\sum_{k=1}^K \|M_t^{(k)}\|_* - 2\sqrt{r} \cdot \frac{1}{K}\sum_{k=1}^K \|\bar{M}_t - M_t^{(k)}\|_F - 2\sqrt{r} L \cdot \frac{1}{K}\sum_{k=1}^K \|\bar{W}_t - W_t^{(k)}\|_F\notag\\
&\quad
	- 2\sqrt{r} \Bigl\|\frac{1}{K}\sum_{k=1}^K \nabla f^{(k)}(W_t^{(k)}) - \frac{1}{K}\sum_{k=1}^K M_t^{(k)}\Bigr\|_F .
\label{eq:common-inner-lb}
\end{align}
where the second inequality uses \eqref{eq:common-nuclear-lb}, and the third follows from \eqref{eq:common-gap-decomp} and $\sqrt r+1/2\le2\sqrt r$.

Multiplying the lower bound \eqref{eq:common-inner-lb} by $-\eta$ and using smoothness of $F$ along the averaged update gives
\begin{align}
&F(\bar{W}_{t+1})
\le
	F(\bar{W}_t)
	- \eta \Bigl\langle \nabla F(\bar{W}_t), \frac{1}{K}\sum_{k=1}^K U_t^{(k)} (V_t^{(k)})^\top \Bigr\rangle + \frac{\eta^2 L}{2} \Bigl\|\frac{1}{K}\sum_{k=1}^K U_t^{(k)} (V_t^{(k)})^\top\Bigr\|_F^2\notag\\
&\le
	F(\bar{W}_t)
	- \eta \Bigl\langle \nabla F(\bar{W}_t), \frac{1}{K}\sum_{k=1}^K U_t^{(k)} (V_t^{(k)})^\top \Bigr\rangle + \frac{\eta^2 r L}{2}\notag\\
&\le
	F(\bar{W}_t)
	- \frac{\eta}{2} \|\nabla F(\bar{W}_t)\|_F
	+ 2\eta\sqrt{r} \cdot \frac{1}{K}\sum_{k=1}^K \|\bar{M}_t - M_t^{(k)}\|_F + \frac{\eta^2 r L}{2}
	+ 2\eta\sqrt{r} L \cdot \frac{1}{K}\sum_{k=1}^K \|\bar{W}_t - W_t^{(k)}\|_F\notag\\
&\quad
	+ 2\eta\sqrt{r} \Bigl\|\frac{1}{K}\sum_{k=1}^K \nabla f^{(k)}(W_t^{(k)}) - \frac{1}{K}\sum_{k=1}^K M_t^{(k)}\Bigr\|_F - \frac{\eta}{2} \cdot \frac{1}{K}\sum_{k=1}^K \|M_t^{(k)}\|_* ,
\label{eq:common-assembled}
\end{align}
\end{proof}

\begin{lemma}[Bounded local model drift]\label{lem:common-drift}
Given Assumptions~\ref*{asp:smooth}, \ref*{asp:variance} and~\ref*{asp:heterogeneity},
\begin{equation}
\frac{1}{K}\sum_{k=1}^K \|\bar{W}_t - W_t^{(k)}\|_F \le 2\eta\tau\sqrt{r}.
\end{equation}
\end{lemma}

\begin{proof}
The synchronized models coincide at $\lfloor t/\tau\rfloor\tau$, so
\begin{align*}
&\frac1K\sum_k\|\bar W_t-W_t^{(k)}\|_F
\le\frac1K\sum_k\Bigl\|\bar W_{\lfloor t/\tau\rfloor\tau}-W_{\lfloor t/\tau\rfloor\tau}^{(k)} +\eta\sum_{i=\lfloor t/\tau\rfloor\tau}^{t-1}(U_i^{(k)}(V_i^{(k)})^\top-\frac1K\sum_{k\prime=1}^K U_i^{(k\prime)}(V_i^{(k\prime)})^\top)\Bigr\|_F\\
&\le\frac\eta K\sum_k\Bigl\|\sum_{i=\lfloor t/\tau\rfloor\tau}^{t-1}(U_i^{(k)}(V_i^{(k)})^\top-\frac1K\sum_{k\prime=1}^K U_i^{(k\prime)}(V_i^{(k\prime)})^\top)\Bigr\|_F\\
&\le\frac\eta K\sum_k\Bigl\|\sum_{i=\lfloor t/\tau\rfloor\tau}^{t-1}U_i^{(k)}(V_i^{(k)})^\top\Bigr\|_F +\eta\Bigl\|\sum_{i=\lfloor t/\tau\rfloor\tau}^{t-1}\frac1K\sum_{k\prime=1}^K U_i^{(k\prime)}(V_i^{(k\prime)})^\top\Bigr\|_F\\
&\le2\eta\tau\sqrt r,
\end{align*}
since $\|U_i^{(k)}(V_i^{(k)})^\top\|_F\le\sqrt r$ and $\|\frac1K\sum_{k\prime=1}^K U_i^{(k\prime)}(V_i^{(k\prime)})^\top\|_F\le\sqrt r$.
\end{proof}


\begin{lemma}[Synchronization upload norm]\label{lem:sync-norm-bridge}
For each algorithm, under its stated assumptions and the conditions of Lemma~\ref{lem:rsvd}, we have
\begin{equation}
\begin{aligned}
&\frac1T\sum_{j=0}^{R-1}\frac1K\sum_k\E\normF{N_{j\tau}^k}\le \frac1T\sum_{t=0}^{T-1}\frac1K\sum_k\E\normF{M_t^{k,+}}\notag\\
&\quad +\beta \frac1T\sum_{t=0}^{T-1}\E\normF{\nabla F(\bar W_t)}+\left(5L\eta\sqrt r+\frac{\beta(\delta+\sigma)}\tau+\frac{\sqrt{2L\Delta}+\delta+\sigma}T\right),
\label{eq:sync-norm-bridge}
\end{aligned}
\end{equation}

\end{lemma}
\begin{proof}
Let $t\in\mathcal S\setminus\{0\}$. For FedLiMuon, $N_t^k=M_t^{k,-}$, so the local recursion gives
\begin{align*}
&\frac1K\sum_k\E\normF{N_t^k}
=\frac1K\sum_k\E\bigl\|(1-\beta)C_2(M_{t-1}^{k,+})
+\beta\nabla f^{(k)}(W_t^{k,-},\xi_t^k)\bigr\|_F\\
&\le(1-\beta)\frac1K\sum_k\E\normF{M_{t-1}^{k,+}}
+\beta\E\normF{\nabla F(\bar W_t)} +\frac{\beta L}K\sum_k\E\normF{W_t^{k,-}-\bar W_t}
+\beta(\delta+\sigma)\\
&\le(1-\beta)\frac1K\sum_k\E\normF{M_{t-1}^{k,+}}
+\beta\E\normF{\nabla F(\bar W_t)}
+\beta(2L\eta\tau\sqrt r+\delta+\sigma).
\end{align*}
Here we use~\eqref{eq:rsvd-contraction}, smoothness, variance and heterogeneity.
Expanding from the preceding common model gives
$\|W_t^{k,-}-\bar W_t^-\|_F\le2\eta\tau\sqrt r$ immediately before synchronization.

For FedLiMuon$^+$, the paired update and $N_t^k=M_t^{k,-}+D_t^k$ give
\begin{align*}
&\frac1K\sum_k\E\normF{N_t^k} =\frac1K\sum_k\E\Bigl\|(1-\beta)C_2(M_{t-1}^{k,+})
+\beta\nabla f^{(k)}(W_{t-1}^{k,+},\xi_t^k)\\
&\qquad+\nabla f^{(k)}(W_t^{k,-},\xi_t^k)
-\nabla f^{(k)}(W_{t-1}^{k,+},\xi_t^k)+D_t^k\Bigr\|_F \le(1-\beta)\frac1K\sum_k\E\normF{M_{t-1}^{k,+}}
+\beta\E\normF{\nabla F(\bar W_{t-1})}\\
&\quad+\frac L K\sum_k\bigl(\E\normF{W_t^{k,-}-W_{t-1}^{k,+}}^2\bigr)^{1/2}
+\frac{\beta L}K\sum_k\E\normF{W_{t-1}^{k,+}-\bar W_{t-1}} +\frac1K\sum_k\E\normF{D_t^k}+\beta(\delta+\sigma).
\end{align*}
By mean-squared smoothness and Jensen's inequality,
\[
\begin{aligned}
\frac1K\sum_k\E\normF{D_t^k}
&\le\frac1{KB}\sum_{k=1}^K\sum_{j=1}^B
\E\normF{\nabla f^{(k)}(\bar W_t^-,\zeta_{t,j}^k)-\nabla f^{(k)}(W_t^{k,-},\zeta_{t,j}^k)}\\
&\le\frac L K\sum_k\E\normF{\bar W_t^--W_t^{k,-}}
\le2L\eta\tau\sqrt r.
\end{aligned}
\]
Consequently,
\[
\begin{aligned}
\frac1K\sum_k\E\normF{N_t^k}
&\le(1-\beta)\frac1K\sum_k\E\normF{M_{t-1}^{k,+}}
+\beta\E\normF{\nabla F(\bar W_{t-1})}\\
&\quad+L\eta\sqrt r+2L\eta\tau\sqrt r
+\beta(2L\eta\tau\sqrt r+\delta+\sigma).
\end{aligned}
\]
At initialization, smoothness and lower boundedness imply
\[
\frac1K\sum_k\E\normF{N_0^k}
\le\normF{\nabla F(W_0)}+\delta+\sigma
\le\sqrt{2L\Delta}+\delta+\sigma.
\]
The preceding momentum indices and the gradient indices in either bound are distinct members of $\{0,\ldots,T-1\}$.
Summing over communication steps and using $(R-1)/T\le1/\tau$, both algorithms satisfy
\begin{align*}
&\frac1T\sum_{j=0}^{R-1}\frac1K\sum_k\E\normF{N_{j\tau}^k} \le\frac{\sqrt{2L\Delta}+\delta+\sigma}T
+\frac{1-\beta}T\sum_{t\in\mathcal S\setminus\{0\}}\frac1K\sum_k\E\normF{M_{t-1}^{k,+}}\\
&\quad+\frac\beta T\sum_{t=0}^{T-1}\E\normF{\nabla F(\bar W_t)}
+\left(\frac1\tau+2+2\beta\right)L\eta\sqrt r
+\frac{\beta(\delta+\sigma)}\tau\\
&\le\frac1T\sum_{t=0}^{T-1}\frac1K\sum_k\E\normF{M_t^{k,+}}
+\frac\beta T\sum_{t=0}^{T-1}\E\normF{\nabla F(\bar W_t)} +5L\eta\sqrt r+\frac{\beta(\delta+\sigma)}\tau
+\frac{\sqrt{2L\Delta}+\delta+\sigma}T.
\end{align*}
The last inequality uses $0<\beta<1$ and $\tau\ge1$.
\end{proof}

Let $\widehat t$ be uniform on $\{0,\ldots,T-1\}$, independently of the iterates, and set $\widehat W=\bar W_{\widehat t}$. Then
\[
\E\|\nabla F(\widehat W)\|_F
=\frac1T\sum_{t=0}^{T-1}\E\|\nabla F(\bar W_t)\|_F.
\]
Returning $\widehat W$ requires at most one additional model aggregation.

\section{Convergence Analysis of FedLiMuon with Exact SVD}\label{app:fedlimuon}

We prove the convergence of FedLiMuon using the notation and lemmas in Appendix~\ref{app:common}.

\begin{lemma}[Client momentum disagreement]\label{lem:app-nonvr-momentum-disagreement}
Given Assumptions~\ref*{asp:smooth}, \ref*{asp:variance}, \ref*{asp:heterogeneity} and Lemma~\ref{lem:rsvd},
\begin{align*}
&\frac{1}{K}\sum_{k=1}^K \mathbb{E}\|\bar{M}_t - M_t^{(k)}\|_F
\le
	(4\eta\tau L\sqrt{r} + 2\sigma + \delta)\bigl(1 - (1-\beta)^{(t-\lfloor t/\tau\rfloor\tau)}\bigr)\\
&\quad + 2\gamma_2(1-\beta)\sum_{i=\lfloor t/\tau\rfloor\tau+1}^{t}(1-\beta)^{t-i}\cdot\frac{1}{K}\sum_{k=1}^{K} \mathbb{E}\|M_{i-1}^{(k)}\|_F,
\end{align*}
Here $\lfloor t/\tau\rfloor\tau$ is the most recent communication step.
\end{lemma}

\begin{proof}
At synchronization, the disagreement is zero by~\eqref{eq:sync-overwrite}. Between synchronizations, the state convention in Appendix~\ref{app:common} gives
\[
M_t^{(k)} = (1-\beta)\hat{M}_{t-1}^{(k)} + \beta \nabla f^{(k)}(W_t^{(k)}, \xi_t^{(k)})
          = (1-\beta)(M_{t-1}^{(k)} - \rho_{t-1}^{(k)}) + \beta \nabla f^{(k)}(W_t^{(k)},\xi_t^{(k)}),
\]
where $\rho_{t-1}^{(k)}$ is defined in Appendix~\ref{app:common}. Averaging over workers gives
\[
\bar{M}_t = (1-\beta)(\bar{M}_{t-1} - \bar{\rho}_{t-1}) + \beta \frac1K\sum_{k\prime=1}^K\nabla f^{(k\prime)}(W_t^{(k\prime)},\xi_t^{(k\prime)}),
\]
\begin{align}
&\bar{M}_t - M_t^{(k)}
=
	(1-\beta)(\bar{M}_{t-1} - M_{t-1}^{(k)}) + \beta(\frac1K\sum_{k\prime=1}^K\nabla f^{(k\prime)}(W_t^{(k\prime)},\xi_t^{(k\prime)})\notag\\
&\quad - \nabla f^{(k)}(W_t^{(k)},\xi_t^{(k)})) - (1-\beta)(\bar{\rho}_{t-1} - \rho_{t-1}^{(k)}) =
	\sum_{i=\lfloor t/\tau\rfloor\tau+1}^{t} (1-\beta)^{t-i} \, \beta(\frac1K\sum_{k\prime=1}^K\nabla f^{(k\prime)}(W_i^{(k\prime)},\xi_i^{(k\prime)})\notag\\
&\quad - \nabla f^{(k)}(W_i^{(k)},\xi_i^{(k)}))
   - \sum_{i=\lfloor t/\tau\rfloor\tau+1}^{t} (1-\beta)^{t-i} \, (1-\beta)(\bar{\rho}_{i-1} - \rho_{i-1}^{(k)}),
\label{eq:app-nonvr-momentum-unrolled}
\end{align}
where the second equality unrolls the recursion from the last synchronization step $\lfloor t/\tau\rfloor\tau$, at which $\bar{M}_{\lfloor t/\tau\rfloor\tau} = M_{\lfloor t/\tau\rfloor\tau}^{(k)}$ exactly.

Splitting each stochastic gradient into its full-gradient and sampling-error parts, the triangle inequality gives
\begin{align}
&\frac{1}{K}\sum_{k=1}^K \mathbb{E}[\|\frac1K\sum_{k\prime=1}^K\nabla f^{(k\prime)}(W_t^{(k\prime)},\xi_t^{(k\prime)}) - \nabla f^{(k)}(W_t^{(k)},\xi_t^{(k)})\|_F]\notag\\
&\overset{(\mathrm{i})}{\le}
	\frac{1}{K}\sum_{k=1}^K \mathbb{E}\left\|\frac{1}{K}\sum_{k'=1}^K \nabla f^{(k')}(W_t^{(k')},\xi_t^{(k')}) - \frac{1}{K}\sum_{k'=1}^K \nabla f^{(k')}(W_t^{(k')})\right\|_F\notag\\
&\quad
	+ \frac{1}{K}\sum_{k=1}^K \mathbb{E}\left\|\frac{1}{K}\sum_{k'=1}^K \nabla f^{(k')}(W_t^{(k')}) - \frac{1}{K}\sum_{k'=1}^K \nabla f^{(k')}(\bar{W}_t)\right\|_F\notag\\
&\quad
	+ \frac{1}{K}\sum_{k=1}^K \mathbb{E}\left\|\frac{1}{K}\sum_{k'=1}^K \nabla f^{(k')}(\bar{W}_t) - \nabla f^{(k)}(\bar{W}_t)\right\|_F + \frac{1}{K}\sum_{k=1}^K \mathbb{E}\left\|\nabla f^{(k)}(\bar{W}_t) - \nabla f^{(k)}(W_t^{(k)})\right\|_F\notag\\
&\quad
	+ \frac{1}{K}\sum_{k=1}^K \mathbb{E}\left\|\nabla f^{(k)}(W_t^{(k)}) - \nabla f^{(k)}(W_t^{(k)},\xi_t^{(k)})\right\|_F \overset{(\mathrm{ii})}{\le}
	2\sigma
	+ 2L \cdot \frac{1}{K}\sum_{k=1}^K \mathbb{E}\|\bar{W}_t - W_t^{(k)}\|_F + \delta\notag\\
&\overset{(\mathrm{iii})}{\le}
	4\eta\tau L\sqrt{r} + 2\sigma + \delta ,
\label{eq:app-nonvr-grad-diff}
\end{align}
where $(\mathrm{i})$ is the triangle inequality, $(\mathrm{ii})$ uses Assumption~\ref*{asp:variance} for the two sampling-error terms, Assumption~\ref*{asp:smooth} for the two drift terms and Assumption~\ref*{asp:heterogeneity} for the last term. Finally, $(\mathrm{iii})$ uses Lemma~\ref{lem:common-drift}.

Consequently,
\begin{align}
&\frac{1}{K}\sum_{k=1}^{K}\mathbb{E}\Big\|\sum_{i=\lfloor t/\tau\rfloor\tau+1}^{t} (1-\beta)^{t-i} \, \beta(\frac1K\sum_{k\prime=1}^K\nabla f^{(k\prime)}(W_i^{(k\prime)},\xi_i^{(k\prime)})\notag\\
&\quad - \nabla f^{(k)}(W_i^{(k)},\xi_i^{(k)}))\Big\|_F
\le
	\beta\sum_{i=\lfloor t/\tau\rfloor\tau+1}^{t} (1-\beta)^{t-i} \, \frac{1}{K}\sum_{k=1}^{K}\mathbb{E}\|\frac1K\sum_{k\prime=1}^K\nabla f^{(k\prime)}(W_i^{(k\prime)},\xi_i^{(k\prime)})\notag\\
&\quad - \nabla f^{(k)}(W_i^{(k)},\xi_i^{(k)})\|_F \le
	\beta(4\eta\tau L\sqrt{r} + 2\sigma + \delta)\sum_{j=0}^{(t-\lfloor t/\tau\rfloor\tau)-1} (1-\beta)^j\notag\\
&=
	(4\eta\tau L\sqrt{r} + 2\sigma + \delta)\bigl(1 - (1-\beta)^{(t-\lfloor t/\tau\rfloor\tau)}\bigr).
\label{eq:app-nonvr-term-I}
\end{align}

Lemma~\ref{lem:rsvd} gives
\begin{equation}\label{eq:app-nonvr-rsvd-bound}
\mathbb{E}\|\rho_t^{(k)}\|_F \le \gamma_2 \cdot \mathbb{E}\|M_t^{(k)}\|_F,
\qquad
\gamma_2 = \sqrt{1 + \frac{\hat{r}_2}{s_2-1}} \cdot \theta_2,\,\, \theta_2 \in (0,1),
\end{equation}
Synchronization errors satisfy~\eqref{eq:rsvd-gamma1}.

By~\eqref{eq:app-nonvr-rsvd-bound} and the triangle inequality,
\begin{align}
&\frac{1}{K}\sum_{k=1}^{K}\mathbb{E}\Bigl\|(1-\beta)\sum_{i=\lfloor t/\tau\rfloor\tau+1}^{t} (1-\beta)^{t-i} (\bar{\rho}_{i-1} - \rho_{i-1}^{(k)})\Bigr\|_F\notag\\
&\qquad \le (1-\beta)\sum_{i=\lfloor t/\tau\rfloor\tau+1}^{t}(1-\beta)^{t-i}\cdot\frac{1}{K}\sum_{k=1}^{K} \mathbb{E}\bigl\|\bar{\rho}_{i-1} - \rho_{i-1}^{(k)}\bigr\|_F\notag\\
&\qquad \le 2\gamma_2(1-\beta)\sum_{i=\lfloor t/\tau\rfloor\tau+1}^{t}(1-\beta)^{t-i}\cdot\frac{1}{K}\sum_{k'=1}^{K} \mathbb{E}\|M_{i-1}^{(k')}\|_F .
\label{eq:app-nonvr-term-II}
\end{align}

Combining the two estimates yields
\begin{equation}
\begin{aligned}
&\frac{1}{K}\sum_{k=1}^{K} \mathbb{E}\|\bar{M}_t - M_t^{(k)}\|_F
\le
	\frac{1}{K}\sum_{k=1}^{K}\mathbb{E}\Big\|\sum_{i=\lfloor t/\tau\rfloor\tau+1}^{t} (1-\beta)^{t-i} \, \beta(\frac1K\sum_{k\prime=1}^K\nabla f^{(k\prime)}(W_i^{(k\prime)},\xi_i^{(k\prime)})\notag\\
&\quad - \nabla f^{(k)}(W_i^{(k)},\xi_i^{(k)}))\Big\|_F\\
&\quad
	+ \frac{1}{K}\sum_{k=1}^{K}\mathbb{E}\Bigl\|(1-\beta)\sum_{i=\lfloor t/\tau\rfloor\tau+1}^{t} (1-\beta)^{t-i} (\bar{\rho}_{i-1} - \rho_{i-1}^{(k)})\Bigr\|_F\\
&\le
	(4\eta\tau L\sqrt{r} + 2\sigma + \delta)\bigl(1 - (1-\beta)^{(t-\lfloor t/\tau\rfloor\tau)}\bigr)\\
&\quad
	+ 2\gamma_2(1-\beta)\sum_{i=\lfloor t/\tau\rfloor\tau+1}^{t}(1-\beta)^{t-i}\cdot\frac{1}{K}\sum_{k=1}^{K} \mathbb{E}\|M_{i-1}^{(k)}\|_F .
\end{aligned}
\label{eq:app-nonvr-momentum-final}
\end{equation}
where the second inequality uses \eqref{eq:app-nonvr-term-I} and \eqref{eq:app-nonvr-term-II}.
\end{proof}

\begin{lemma}[Averaged momentum estimation error]\label{lem:app-nonvr-momentum-error}
Let the momenta be generated by Algorithm~\ref*{alg:fedlimuon} under the conditions of Theorem~\ref*{thm:fedlimuon}. Then
\begin{align}
&\frac1T\sum_{t=0}^{T-1}\E\normF{\frac1K\sum_k \nabla f^{(k)}(W_{t}^{k,+})-\bar M_t}
\le\frac{\sigma}{\beta T}+\frac{3L\eta\sqrt r}{\beta}+\frac{\sqrt\beta\sigma}{\sqrt K}\notag\\
&\quad +\frac{\gamma_2(1-\beta)+\gamma_1}{\beta}\frac1T\sum_{t=0}^{T-1}\frac1K\sum_k\E\normF{M_t^{k,+}}
+\gamma_1\frac1T\sum_{t=0}^{T-1}\E\normF{\nabla F(\bar W_t)}\notag\\
&\quad +\frac{\gamma_1}{\beta}\left(5L\eta\sqrt r+\frac{\beta(\delta+\sigma)}\tau+\frac{\sqrt{2L\Delta}+\delta+\sigma}T\right).
\label{eq:app-nonvr-error-repaired}
\end{align}
\end{lemma}
\begin{proof}
By the local momentum update in Algorithm~\ref*{alg:fedlimuon}, averaging over workers gives
\begin{align*}
&\frac1K\sum_k\nabla f^{(k)}(W_i^{k,-})-\bar M_i^- =\frac1K\sum_k\bigl[\nabla f^{(k)}(W_i^{k,-})-(1-\beta)C_2(M_{i-1}^{k,+})
-\beta\nabla f^{(k)}(W_i^{k,-},\xi_i^k)\bigr]\\
&=(1-\beta)\left(\frac1K\sum_k\nabla f^{(k)}(W_{i-1}^{k,+})-\bar M_{i-1}^+\right)
+(1-\beta)\bar\rho_{i-1} +\frac\beta K\sum_k\bigl[\nabla f^{(k)}(W_i^{k,-})-\nabla f^{(k)}(W_i^{k,-},\xi_i^k)\bigr]\\
&\quad+\frac{1-\beta}K\sum_k\bigl[\nabla f^{(k)}(W_i^{k,-})-\nabla f^{(k)}(W_{i-1}^{k,+})\bigr].
\end{align*}
At $i\in\mathcal S$, the model and momentum overwrites in~\eqref{eq:sync-overwrite} give
\begin{align}
&\frac1K\sum_k\nabla f^{(k)}(W_i^{k,+})-\bar M_i^+ =\bigl(\frac1K\sum_k\nabla f^{(k)}(W_i^{k,-})-\bar M_i^-\bigr)
+\bigl(\nabla F(\bar W_{i})-\frac1K\sum_k \nabla f^{(k)}(W_{i}^{k,-})\bigr)\notag\\
&\quad+\bigl(\bar M_{i}^- -\frac1K\sum_k C_2(M_{i}^{k,-})\bigr) +\bigl(\frac1K\sum_k C_2(M_{i}^{k,-})-C_1\!\left(\frac1K\sum_k C_2(M_{i}^{k,-})\right)\bigr).
\label{eq:nonvr-sync-transition}
\end{align}
At initialization, $\nabla F(W_0)-K^{-1}\sum_k\nabla f^{(k)}(W_0)=0$. Expanding the recursion, we obtain
\begin{align}
&\bigl(\frac1K\sum_k \nabla f^{(k)}(W_{t}^{k,+})-\bar M_t\bigr)={}(1-\beta)^{t}\bigl(\nabla F(W_0)-\bar M_0^-\bigr) +(1-\beta)\sum_{i=1}^t(1-\beta)^{t-i}\bar\rho_{i-1}\notag\\
&\quad +\beta\sum_{i=1}^t(1-\beta)^{t-i}\frac1K\sum_k\bigl[\nabla f^{(k)}(W_{i}^{k,-})-\nabla f^{(k)}(W_{i}^{k,-},\xi_i^{k})\bigr]
\notag\\
&\quad +(1-\beta)\sum_{i=1}^t(1-\beta)^{t-i}\frac1K\sum_k\bigl[\nabla f^{(k)}(W_{i}^{k,-})-\nabla f^{(k)}(W_{i-1}^{k,+})\bigr]\notag\\
&\quad +\sum_{j\tau\le t}(1-\beta)^{t-j\tau}\bigl(\bar M_{j\tau}^- -\frac1K\sum_k C_2(M_{j\tau}^{k,-})\bigr)
\notag\\
&\quad +\sum_{j\tau\le t}(1-\beta)^{t-j\tau}\bigl(\frac1K\sum_k C_2(M_{j\tau}^{k,-})-C_1\!\left(\frac1K\sum_k C_2(M_{j\tau}^{k,-})\right)\bigr)\notag\\
&\quad +\sum_{j\tau\le t}(1-\beta)^{t-j\tau}\bigl(\nabla F(\bar W_{j\tau})-\frac1K\sum_k \nabla f^{(k)}(W_{j\tau}^{k,-})\bigr).
\label{eq:app-nonvr-gap-expansion}
\end{align}
The two compression sums include the initial upload and downlink and use Lemma~\ref{lem:rsvd}.
By the triangle inequality,
\begin{align*}
&\E\left\|\frac1K\sum_k\nabla f^{(k)}(W_t^{k,+})-\bar M_t\right\|_F
\le T_0(t)+T_1(t)+T_2(t)+T_3(t)+T_4(t),\\
&T_0(t)=(1-\beta)^t\E\|\nabla F(W_0)-\bar M_0^-\|_F,\\
&T_1(t)=(1-\beta)\sum_{i=1}^t(1-\beta)^{t-i}\E\|\bar\rho_{i-1}\|_F,\\
&T_2(t)=\beta\E\left\|\sum_{i=1}^t(1-\beta)^{t-i}\frac1K\sum_k
\bigl[\nabla f^{(k)}(W_i^{k,-})-\nabla f^{(k)}(W_i^{k,-},\xi_i^k)\bigr]\right\|_F,\\
&T_3(t)=(1-\beta)\sum_{i=1}^t(1-\beta)^{t-i}\E\left\|
\frac1K\sum_k\bigl[\nabla f^{(k)}(W_i^{k,-})-\nabla f^{(k)}(W_{i-1}^{k,+})\bigr]\right\|_F,\\
&T_4(t)=\E\left\|\sum_{j\tau\le t}(1-\beta)^{t-j\tau}
\begin{aligned}[t]
\Bigl[&\bar M_{j\tau}^--C_1\!\left(\frac1K\sum_k C_2(M_{j\tau}^{k,-})\right)\\
&+\nabla F(\bar W_{j\tau})-\frac1K\sum_k\nabla f^{(k)}(W_{j\tau}^{k,-})\Bigr]
\end{aligned}\right\|_F.
\end{align*}
Since the initial momenta are stochastic gradients, Jensen's inequality and Assumption~\ref*{asp:variance} give $\E\|\nabla F(W_0)-\bar M_0^-\|_F\le\sigma$. Hence
\[
\frac1T\sum_{t=0}^{T-1}T_0(t)\le\frac\sigma T\sum_{t=0}^{T-1}(1-\beta)^{t}\le\frac\sigma{\beta T}.
\]
For the local compression term, by Lemma~\ref{lem:rsvd}, we have
\begin{align*}
&\frac1T\sum_{t=0}^{T-1}T_1(t)
\le\frac{(1-\beta)\gamma_2}T\sum_{t=0}^{T-1}\sum_{i=1}^t(1-\beta)^{t-i}\frac1K\sum_k\E\|M_{i-1}^{k,+}\|_F\\
&=\frac{(1-\beta)\gamma_2}T\sum_{i=1}^{T-1}\left(\sum_{t=i}^{T-1}(1-\beta)^{t-i}\right)\frac1K\sum_k\E\|M_{i-1}^{k,+}\|_F\\
&\le\frac{(1-\beta)\gamma_2}{\beta}\frac1T\sum_{t=0}^{T-1}\frac1K\sum_k\E\normF{M_t^{k,+}},
\end{align*}
where the last inequality uses $\sum_{t=i}^{T-1}(1-\beta)^{t-i}\le1/\beta$.

At each step, conditional on the sampling history, workers draw their stochastic-gradient samples independently. Hence $\E\|\frac1K\sum_k\bigl[\nabla f^{(k)}(W_{i}^{k,-})-\nabla f^{(k)}(W_{i}^{k,-},\xi_i^{k})\bigr]\|_F^2\le\sigma^2/K$. Thus,
\begin{align*}
&T_2(t)\overset{\mathrm{(i)}}\le\beta\left(\E\left\|\sum_{i=1}^t(1-\beta)^{t-i}\frac1K\sum_k\bigl[\nabla f^{(k)}(W_{i}^{k,-})-\nabla f^{(k)}(W_{i}^{k,-},\xi_i^{k})\bigr]\right\|_F^2\right)^{1/2}\\
&\overset{\mathrm{(ii)}}=\beta\left(\sum_{i=1}^t(1-\beta)^{2(t-i)}\E\|\frac1K\sum_k\bigl[\nabla f^{(k)}(W_{i}^{k,-})-\nabla f^{(k)}(W_{i}^{k,-},\xi_i^{k})\bigr]\|_F^2\right)^{1/2}\\
&\le\frac{\beta\sigma}{\sqrt K}\left(\sum_{i=1}^t(1-\beta)^{2(t-i)}\right)^{1/2}\notag\\
&\le\frac\sigma{\sqrt K}\sqrt{\frac\beta{2-\beta}}
\le\frac{\sqrt\beta\sigma}{\sqrt K},
\end{align*}
where (i) follows from Jensen's inequality and (ii) follows from conditional centering and martingale orthogonality across local steps.

By Assumption~\ref*{asp:smooth} and $\|W_i^{k,-}-W_{i-1}^{k,+}\|_F\le\eta\sqrt r$, we have
\begin{align*}
&
\E\|\frac1K\sum_k\bigl[\nabla f^{(k)}(W_{i}^{k,-})-\nabla f^{(k)}(W_{i-1}^{k,+})\bigr]\|_F\le\frac LK\sum_k\E\|W_i^{k,-}-W_{i-1}^{k,+}\|_F\le L\eta\sqrt r,
\\
&T_3(t)\le\frac{(1-\beta)L\eta\sqrt r}{\beta}.
\end{align*}
For the synchronization term, Lemma~\ref{lem:rsvd} gives $\E\|\bar M_{j\tau}^- -C_1\!\left(\frac1K\sum_k C_2(M_{j\tau}^{k,-})\right)\|_F\le\gamma_1K^{-1}\sum_k\E\|M_{j\tau}^{k,-}\|_F$. Moreover, by Assumption~\ref*{asp:smooth} and the drift bound immediately before synchronization,
\begin{align*}
&\|\nabla F(\bar W_{j\tau})-\frac1K\sum_k \nabla f^{(k)}(W_{j\tau}^{k,-})\|_F
\le\frac LK\sum_k\|\bar W_{j\tau}^--W_{j\tau}^{k,-}\|_F\notag\\
&\le2L\eta\tau\sqrt r\qquad(j\ge1).
\end{align*}
Using $\bigl(\nabla F(\bar W_{0})-\frac1K\sum_k \nabla f^{(k)}(W_{0}^{k,-})\bigr)=0$ and exchanging the two sums yields
\begin{align*}
&\frac1T\sum_{t=0}^{T-1}T_4(t)
\le\frac1T\sum_{j=0}^{R-1}\left(\sum_{t=j\tau}^{T-1}(1-\beta)^{t-j\tau}\right)\E\|\bar M_{j\tau}^- -C_1\!\left(\frac1K\sum_k C_2(M_{j\tau}^{k,-})\right)\|_F\\
&\quad+\frac1T\sum_{j=1}^{R-1}\left(\sum_{t=j\tau}^{T-1}(1-\beta)^{t-j\tau}\right)\E\|\nabla F(\bar W_{j\tau})-\frac1K\sum_k \nabla f^{(k)}(W_{j\tau}^{k,-})\|_F\\
&\le\frac{\gamma_1}{\beta}\frac1T\sum_{j=0}^{R-1}\frac1K\sum_k\E\normF{M_{j\tau}^{k,-}}+\frac{2L\eta\tau\sqrt r}{\beta T}(R-1)\\
&\le\frac{\gamma_1}{\beta}(\frac1T\sum_{t=0}^{T-1}\frac1K\sum_k\E\normF{M_t^{k,+}}+\beta \frac1T\sum_{t=0}^{T-1}\E\normF{\nabla F(\bar W_t)}\notag\\
&\quad +\left(5L\eta\sqrt r+\frac{\beta(\delta+\sigma)}\tau+\frac{\sqrt{2L\Delta}+\delta+\sigma}T\right))+\frac{2L\eta\sqrt r}{\beta},
\end{align*}
where the last inequality uses Lemma~\ref{lem:sync-norm-bridge} and $R/T=1/\tau$.
Combining these estimates and using $3-\beta\le3$, we obtain \eqref{eq:app-nonvr-error-repaired}.
\end{proof}

\begin{samepage}
\begin{theorem}[FedLiMuon convergence]\label{thm:nonvr}
Under Assumptions~\ref*{asp:smooth}--\ref*{asp:heterogeneity} and the conditions of Lemma~\ref{lem:rsvd}, let $\{W_t^{(k)}\}_{t=0}^T$ be generated by Algorithm~\ref*{alg:fedlimuon} with the synchronization operations in Section~\ref*{sec:our_algo}.
Let $\eta_t=\eta>0$, $\beta_t=\beta\in(0,1)$ and $T=R\tau$, where $R,\tau\in\mathbb N$.
If $\gamma_2\le\beta/(24\sqrt r(1-\beta))$ and $\gamma_1\le\beta/(8\sqrt r)$, then
\begin{align}
&\frac1T\sum_{t=0}^{T-1}\E\normF{\nabla F(\bar W_t)}
\le\frac1{1-4\sqrt r\gamma_1}\Biggl[\frac{2\Delta}{\eta T} +\eta rL\left(1+8\tau+16\beta\tau^2+\frac{12}{\beta}\right)\notag\\
&\quad+4\sqrt r\left(\frac\sigma{\beta T}+\sigma\sqrt{\frac\beta K}
+\beta\tau(2\sigma+\delta)\right) +\frac{4\sqrt r\gamma_1}{\beta}\left(5L\eta\sqrt r
+\frac{\beta(\delta+\sigma)}\tau+\frac{\sqrt{2L\Delta}+\delta+\sigma}T\right)\Biggr],
\label{eq:app-nonvr-bound}
\end{align}
where $\Delta=F(W_0)-F^*$, $r=\min(m,n)$ and $1-4\sqrt r\gamma_1\ge1/2$.
\end{theorem}
\end{samepage}
\begin{proof}[Proof of Theorem~\ref{thm:nonvr}]
Sum Lemma~\ref{lem:common-descent}, telescope the averaged objective, and use $F(\bar W_T)\ge F^*$. Dividing by $\eta T/2$ gives
\begin{align*}
&\frac1T\sum_{t=0}^{T-1}\E\normF{\nabla F(\bar W_t)}\le{}\frac{2\Delta}{\eta T}+\eta rL
+4\sqrt rL\underbrace{\frac1T\sum_t\frac1K\sum_k\E\|\bar W_t-W_t^{k,+}\|_F}_{\mathrm{(I)}}\\
&\quad +4\sqrt r\underbrace{\frac1T\sum_t\frac1K\sum_k\E\|\bar M_t-M_t^{k,+}\|_F}_{\mathrm{(II)}}
+4\sqrt r\underbrace{\frac1T\sum_t\E\left\|\frac1K\sum_k\nabla f^{(k)}(W_{t}^{k,+})-\bar M_{t}^{+}\right\|_F}_{\mathrm{(III)}}\notag\\
&\quad -\frac1T\sum_t\frac1K\sum_k\E\|M_t^{k,+}\|_*.
\end{align*}
By Lemmas~\ref{lem:common-drift} and~\ref{lem:app-nonvr-momentum-disagreement}, we have
\[
\mathrm{(I)}\le2\eta\tau\sqrt r,\qquad
\mathrm{(II)}\le(4\eta\tau L\sqrt r+2\sigma+\delta)\beta\tau
+\frac{2\gamma_2(1-\beta)}{\beta}\frac1T\sum_{t=0}^{T-1}\frac1K\sum_k\E\normF{M_t^{k,+}}.
\]
By Lemma~\ref{lem:app-nonvr-momentum-error} and $\|M_t^{k,+}\|_*\ge\|M_t^{k,+}\|_F$, substituting the bounds for (I)--(III) yields
\begin{align*}
&\frac1T\sum_{t=0}^{T-1}\E\normF{\nabla F(\bar W_t)}\le\frac{2\Delta}{\eta T}+\eta rL+8\eta\tau rL+16\beta\eta\tau^2rL +8\beta\tau\sqrt r\sigma+4\beta\tau\sqrt r\delta
+\frac{4\sqrt r\sigma}{\beta T}+\frac{12\eta rL}{\beta}\\
&\quad+\frac{4\sqrt\beta\sqrt r\sigma}{\sqrt K}
+\frac{4\sqrt r\gamma_1}{\beta}\left(5L\eta\sqrt r+\frac{\beta(\delta+\sigma)}\tau+\frac{\sqrt{2L\Delta}+\delta+\sigma}T\right) +4\sqrt r\gamma_1\frac1T\sum_{t=0}^{T-1}\E\normF{\nabla F(\bar W_t)}\\
&\quad+\left(\frac{12\sqrt r\gamma_2(1-\beta)}{\beta}+\frac{4\sqrt r\gamma_1}{\beta}-1\right)\frac1T\sum_{t=0}^{T-1}\frac1K\sum_k\E\normF{M_t^{k,+}}.
\end{align*}
The momentum-dependent term is
\begin{equation}\label{eq:app-nonvr-cancellation}
\left(\frac{12\sqrt r\gamma_2(1-\beta)}{\beta}
+\frac{4\sqrt r\gamma_1}{\beta}-1\right)\frac1T\sum_{t=0}^{T-1}\frac1K\sum_k\E\normF{M_t^{k,+}}.
\end{equation}
By the conditions on $\gamma_1$ and $\gamma_2$, the coefficient in~\eqref{eq:app-nonvr-cancellation} is nonpositive. Moving $4\sqrt r\gamma_1\frac1T\sum_{t=0}^{T-1}\E\normF{\nabla F(\bar W_t)}$ to the left and using $1-4\sqrt r\gamma_1\ge1/2$, we obtain~\eqref{eq:app-nonvr-bound}.

For the displayed unrounded schedules, $\tau\ge1$ and $\beta<1$ require $T\ge K^3$ and $T>K$, respectively. The compression ceilings are
\begin{equation}\label{eq:nonvr-certified-horizon}
T\le\min\left\{\frac{K(1+24\sqrt r\gamma_2)^2}{576r\gamma_2^2},\ \frac{K}{64r\gamma_1^2}\right\}.
\end{equation}
For an integer schedule, take $\tau=\lfloor T^{1/4}K^{-3/4}\rfloor\ge1$ and an admissible $T$ divisible by $\tau$. This rounding preserves all upper bounds and changes the synchronization count by at most a constant factor. The interval must contain such a horizon with $T>K$. Substituting the schedules, we have
\begin{align*}
&\frac1{\eta T}+\beta\tau+\frac\eta\beta+\sqrt{\frac\beta K}
=\mathcal O((KT)^{-1/4}),\\
&\eta+\eta\tau+\beta\eta\tau^2+\frac1{\beta T}
=\mathcal O\bigl(K^{1/4}T^{-3/4}+(KT)^{-1/2}+(KT)^{-3/4}\bigr)\\
&=\mathcal O((KT)^{-1/4}),
\end{align*}
where the last equality uses $T\ge K^3$. Further,
\[
\frac{\gamma_1}{\beta}\left(5L\eta\sqrt r+\frac{\beta(\delta+\sigma)}\tau+\frac{\sqrt{2L\Delta}+\delta+\sigma}T\right)
=\mathcal O\left(\eta+\frac\beta\tau+\frac1T\right)
=\mathcal O((KT)^{-1/4}),
\]
because $\gamma_1/\beta$ is bounded by a problem-dependent constant, $\eta$ is controlled by $T\ge K^3$, and $\beta/\tau\lesssim K^{5/4}T^{-3/4}$ is also controlled by $T\ge K^3$. Substituting these estimates into~\eqref{eq:app-nonvr-bound} and using $1-4\sqrt r\gamma_1\ge1/2$, we obtain
\[
\frac1T\sum_{t=0}^{T-1}\E\|\nabla F(\bar W_t)\|_F\le\mathcal O((KT)^{-1/4}).
\]
Here and in the rates below, the implied constants are independent of $K$, $T$, and $\varepsilon$. Setting $T=\Theta(1/(K\varepsilon^4))$ \emph{within this feasible horizon} gives $T+1$ SFO queries per worker and $T/\tau=\mathcal O(\varepsilon^{-3})$ synchronizations. The admissible accuracies are determined by~\eqref{eq:nonvr-certified-horizon}.
\end{proof}

\section{Convergence Analysis of \texorpdfstring{FedLiMuon$^+$}{FedLiMuon+} with Exact SVD}\label{app:convergence}

We prove the convergence of FedLiMuon$^+$ using Appendix~\ref{app:common}, in particular Lemmas~\ref{lem:common-descent} and~\ref{lem:common-drift}.

\begin{lemma}[Client momentum disagreement]\label{lem:app-vr-storm}
Given Assumptions~\ref*{asp:smooth}, \ref*{asp:variance}, \ref*{asp:heterogeneity}, \ref*{asp:lms},
the terminal-stage RSVD bound $\E\|\rho_t^{(k)}\|_F \le \gamma_2 \cdot \E\|M_t^{(k)}\|_F$,
and any constant parameters $\beta\in(0,1)$ and $\eta>0$,
for all $t \ge 0$:
\begin{equation}\label{eq:app-vr-momentum-bound}
\begin{aligned}
&\frac{1}{K}\sum_{k=1}^{K} \E\|\bar{M}_t - M_t^{(k)}\|_F
\le
	2\sqrt2\,L\eta\tau\sqrt{r}
   + \bigl[1-(1-\beta)^{t-\lfloor t/\tau\rfloor\tau}\bigr]\bigl(4\eta\tau L\sqrt{r} + \delta\bigr) + \sigma\beta\sqrt{(t-\lfloor t/\tau\rfloor\tau)}\\
&\quad + 2\gamma_2 \sum_{i=\lfloor t/\tau\rfloor\tau+1}^{t} (1-\beta)^{t-i}\cdot\frac{1}{K}\sum_{k'=1}^{K}\E\|M_{i-1}^{(k')}\|_F,
\notag
\end{aligned}
\end{equation}
The accumulated contrast weight since the most recent synchronization satisfies
\begin{equation}\label{eq:app-vr-contrast-weight}
\sum_{i=\lfloor t/\tau\rfloor\tau+1}^{t}(1-\beta)^{t-i}\beta \,=\, 1-(1-\beta)^{(t-\lfloor t/\tau\rfloor\tau)} \,\le\, \beta (t-\lfloor t/\tau\rfloor\tau) \,\le\, \beta\tau
\end{equation}

The per-worker disagreement bound has no $K^{-1/2}$ noise reduction.
\end{lemma}

\begin{proof}
Apply the following recursion only to the interior steps $\lfloor t/\tau\rfloor\tau<t<\lfloor t/\tau\rfloor\tau+\tau$, at $t=\lfloor t/\tau\rfloor\tau$ the overwritten momenta agree and the sums are empty.
\begin{equation}\label{eq:app-vr-storm-recursion}
M_t^{(k)} = \nabla f^{(k)}(W_t^{(k)},\xi_t^{(k)})
+ (1-\beta)\Bigl(\hat{M}_{t-1}^{(k)} - \nabla f^{(k)}(W_{t-1}^{(k)},\xi_t^{(k)})\Bigr)
\end{equation}
from the last synchronization step $\lfloor t/\tau\rfloor\tau$, where the broadcast overwrite gives $\bar{M}_{\lfloor t/\tau\rfloor\tau} - M_{\lfloor t/\tau\rfloor\tau}^{(k)} = 0$,
and using $\beta = 1 - (1-\beta)$ so that each remaining difference is a worker--mean contrast, we obtain
\begin{equation}\label{eq:app-vr-momentum-recursion}
\begin{aligned}
&\bar{M}_t - M_t^{(k)}
={} \sum_{i=\lfloor t/\tau\rfloor\tau+1}^{t} (1-\beta)^{t-i}
   \Bigl[\frac{1}{K}\sum_{k'=1}^{K}\bigl(\nabla f^{(k')}(W_i^{(k')},\xi_i^{(k')})
   - \nabla f^{(k')}(W_{i-1}^{(k')},\xi_i^{(k')})\bigr)\\
&\qquad - \bigl(\nabla f^{(k)}(W_i^{(k)},\xi_i^{(k)})
   - \nabla f^{(k)}(W_{i-1}^{(k)},\xi_i^{(k)})\bigr)\Bigr]
   \qquad\text{(a) drift}\\
&\quad + \sum_{i=\lfloor t/\tau\rfloor\tau+1}^{t} (1-\beta)^{t-i}\beta
   \Bigl[\frac{1}{K}\sum_{k'=1}^{K}\nabla f^{(k')}(W_{i-1}^{(k')})
   - \nabla f^{(k)}(W_{i-1}^{(k)})\Bigr]
   \qquad\text{(b) contrast}\\
&\quad + \sum_{i=\lfloor t/\tau\rfloor\tau+1}^{t} (1-\beta)^{t-i}\beta
   \Bigl[\frac{1}{K}\sum_{k'=1}^{K}\bigl(\nabla f^{(k')}(W_{i-1}^{(k')},\xi_i^{(k')})
   - \nabla f^{(k')}(W_{i-1}^{(k')})\bigr)\\
&\qquad - \bigl(\nabla f^{(k)}(W_{i-1}^{(k)},\xi_i^{(k)})
   - \nabla f^{(k)}(W_{i-1}^{(k)})\bigr)\Bigr]
   \qquad\text{(c) noise}\\
&\quad - \sum_{i=\lfloor t/\tau\rfloor\tau+1}^{t} (1-\beta)^{t-i}(1-\beta)
   \bigl(\bar{\rho}_{i-1} - \rho_{i-1}^{(k)}\bigr)
   \qquad\text{(d) RSVD} .
\end{aligned}
\end{equation}
By~\eqref{eq:app-vr-contrast-weight}, the contrast weights satisfy
\[
\sum_{i=\lfloor t/\tau\rfloor\tau+1}^{t} (1-\beta)^{t-i}\beta \,=\, 1-(1-\beta)^{(t-\lfloor t/\tau\rfloor\tau)} \,\le\, \beta (t-\lfloor t/\tau\rfloor\tau) \,\le\, \beta\tau ,
\]
The reset~\eqref{eq:sync-overwrite} restricts these sums to the current round. For terms (a)--(d), we have the following bounds.

\noindent For term (a),
For an interior local step $i=\lfloor t/\tau\rfloor\tau+1,\ldots,t$, let $X_i^k=\nabla f^{(k)}(W_i^{k,-},\xi_i^k)-\nabla f^{(k)}(W_{i-1}^{k,+},\xi_i^k)$. Mean-squared smoothness and the one-step endpoint bound give $\E\|X_i^k\|_F\le L\eta\sqrt r$. Consequently,
\begin{equation}\label{eq:app-vr-coupled-drift}
\frac1K\sum_k\E\left\|\frac1K\sum_{k'}X_i^{k'}-X_i^k\right\|_F
\le2L\eta\sqrt r\le2\sqrt2L\eta\sqrt r.
\end{equation}
Accumulating at most $(t-\lfloor t/\tau\rfloor\tau)\le\tau$ weighted increments yields the stated $2\sqrt2L\eta\tau\sqrt r$. At a communication index $(t-\lfloor t/\tau\rfloor\tau)=0$, the momentum disagreement is zero by~\eqref{eq:sync-overwrite}.

\noindent For term (b),
\begin{align*}
&\frac{1}{K}\sum_{k=1}^{K}\E\Bigl\| \frac{1}{K}\sum_{k'=1}^{K}\nabla f^{(k')}(W_{i-1}^{(k')}) - \nabla f^{(k)}(W_{i-1}^{(k)})\Bigr\|_F \le
	\frac{1}{K}\sum_{k=1}^{K}\E\Bigl\|\frac{1}{K}\sum_{k'=1}^{K}\bigl(\nabla f^{(k')}(W_{i-1}^{(k')}) - \nabla f^{(k')}(\bar{W}_{i-1})\bigr)\Bigr\|_F\\
&\quad + \frac{1}{K}\sum_{k=1}^{K}\E\bigl\|\nabla F(\bar{W}_{i-1}) - \nabla f^{(k)}(\bar{W}_{i-1})\bigr\|_F + \frac{1}{K}\sum_{k=1}^{K}\E\bigl\|\nabla f^{(k)}(\bar{W}_{i-1}) - \nabla f^{(k)}(W_{i-1}^{(k)})\bigr\|_F\\
&\le
	L\frac{1}{K}\sum_{k'=1}^{K}\E\|\bar{W}_{i-1} - W_{i-1}^{(k')}\|_F + \delta
 + L\frac{1}{K}\sum_{k=1}^{K}\E\|\bar{W}_{i-1} - W_{i-1}^{(k)}\|_F\\
&\le 4\eta\tau L\sqrt{r} + \delta,
\end{align*}
where the second step inserts $\pm\nabla F(\bar{W}_{i-1})$, uses Assumption~\ref*{asp:smooth} for the two drift terms and
Assumption~\ref*{asp:heterogeneity} with Jensen for the middle term, the third uses Lemma~\ref{lem:common-drift} with the constant step size $\eta$, and
the weight $\sum_{i=\lfloor t/\tau\rfloor\tau+1}^{t} (1-\beta)^{t-i}\beta = \bigl[1-(1-\beta)^{t-\lfloor t/\tau\rfloor\tau}\bigr]$ turns this into $\bigl[1-(1-\beta)^{t-\lfloor t/\tau\rfloor\tau}\bigr]\bigl(4\eta\tau L\sqrt{r} + \delta\bigr)$ for term (b).

\noindent For term (c),
\begin{align*}
&\E\Bigl\|\frac{1}{K}\sum_{k'=1}^{K}\bigl(\nabla f^{(k')}(W_{i-1}^{(k')},\xi_i^{(k')}) - \nabla f^{(k')}(W_{i-1}^{(k')})\bigr) - \bigl(\nabla f^{(k)}(W_{i-1}^{(k)},\xi_i^{(k)}) - \nabla f^{(k)}(W_{i-1}^{(k)})\bigr)\Bigr\|_F^2\\
&\qquad\le\, \frac{K-1}{K}\,\sigma^2 \,\le\, \sigma^2,
\end{align*}
which holds because $W_{i-1}^{(k')}$ is determined before $\xi_i^{(k')}$ is drawn, so the bracket is a martingale difference and Assumption~\ref*{asp:variance} applies. Weighing over the round gives
\begin{equation}\label{eq:app-vr-batch-variance}
\begin{aligned}
&\frac{1}{K}\sum_{k=1}^{K} \E\Bigl\|\sum_{i=\lfloor t/\tau\rfloor\tau+1}^{t} (1-\beta)^{t-i}\beta
   \Bigl[\frac{1}{K}\sum_{k'=1}^{K}\bigl(\nabla f^{(k')}(W_{i-1}^{(k')},\xi_i^{(k')}) - \nabla f^{(k')}(W_{i-1}^{(k')})\bigr)\\
&\qquad\qquad - \bigl(\nabla f^{(k)}(W_{i-1}^{(k)},\xi_i^{(k)}) - \nabla f^{(k)}(W_{i-1}^{(k)})\bigr)\Bigr]\Bigr\|_F \overset{(\mathrm{i})}{\le}
	\sqrt{\sigma^2\sum_{i=\lfloor t/\tau\rfloor\tau+1}^{t}(1-\beta)^{2(t-i)}\beta^2}
\,\notag\\
&\overset{(\mathrm{ii})}{\le}\,
	\sqrt{\sigma^2\beta^2\,(t-\lfloor t/\tau\rfloor\tau)}
\,\notag\\
&=\,
	\sigma\beta\sqrt{(t-\lfloor t/\tau\rfloor\tau)} ,
\end{aligned}
\end{equation}
where $(\mathrm{i})$ follows from Cauchy--Schwarz, conditional independence across workers and orthogonality of martingale differences across steps, and $(\mathrm{ii})$ keeps the sum over the round (at most $(t-\lfloor t/\tau\rfloor\tau) \le \tau$ summands with $(1-\beta)^{2(t-i)} \le 1$).

\noindent For term (d),
\begin{align*}
&\frac{1}{K}\sum_{k=1}^{K} \E\Bigl\|\sum_{i=\lfloor t/\tau\rfloor\tau+1}^{t} (1-\beta)^{t-i}(1-\beta)\bigl(\bar{\rho}_{i-1} - \rho_{i-1}^{(k)}\bigr)\Bigr\|_F \le
	\sum_{i=\lfloor t/\tau\rfloor\tau+1}^{t} (1-\beta)^{t-i}\cdot\frac{1}{K}\sum_{k=1}^{K}\E\bigl\|\bar{\rho}_{i-1} - \rho_{i-1}^{(k)}\bigr\|_F\\
&\quad\le
	2\gamma_2 \sum_{i=\lfloor t/\tau\rfloor\tau+1}^{t} (1-\beta)^{t-i}\cdot\frac{1}{K}\sum_{k'=1}^{K}\E\|M_{i-1}^{(k')}\|_F ,
\end{align*}
where the first step uses the triangle inequality and $(1-\beta) \le 1$, and the second
$\frac{1}{K}\sum_k\|\bar{\rho}_{i-1} - \rho_{i-1}^{(k)}\|_F \le \frac{2}{K}\sum_{k'}\|\rho_{i-1}^{(k')}\|_F$ together with
the terminal-stage RSVD bound of Lemma~\ref{lem:rsvd}.

Time-averaging \eqref{eq:app-vr-momentum-bound},
\begin{align}
&\frac{1}{T}\sum_{t=0}^{T-1} \frac{1}{K}\sum_{k=1}^{K} \E\|\bar{M}_t - M_t^{(k)}\|_F \le
	\frac{1}{T}\sum_{t=0}^{T-1}\Bigl[\,
	\underbrace{2\sqrt2\,L\eta\tau\sqrt{r}}_{\text{(a) drift}} + \underbrace{\bigl[1-(1-\beta)^{t-\lfloor t/\tau\rfloor\tau}\bigr]\bigl(4\eta\tau L\sqrt{r} + \delta\bigr)}_{\text{(b) contrast}}\notag\\
&\quad + \underbrace{\sigma\beta\sqrt{(t-\lfloor t/\tau\rfloor\tau)}}_{\text{(c) noise}} + \underbrace{2\gamma_2\sum_{i=\lfloor t/\tau\rfloor\tau+1}^{t} (1-\beta)^{t-i}\cdot\frac{1}{K}\sum_{k'=1}^{K}\E\|M_{i-1}^{(k')}\|_F}_{\text{(d) RSVD}}
	\,\Bigr]\notag\\
&\le
	2\sqrt2\,L\eta\tau\sqrt{r}
 + 4\eta\tau L\sqrt{r}\,\left(\frac1T\sum_{t=0}^{T-1}[1-(1-\beta)^{t-\lfloor t/\tau\rfloor\tau}]\right) + \delta\,\left(\frac1T\sum_{t=0}^{T-1}[1-(1-\beta)^{t-\lfloor t/\tau\rfloor\tau}]\right)\notag\\
&\quad + \sigma\beta\cdot\frac{1}{T}\sum_{t=0}^{T-1}\sqrt{(t-\lfloor t/\tau\rfloor\tau)}
 + 2\gamma_2\,\frac{1}{T}\sum_{t=0}^{T-1}\sum_{i=\lfloor t/\tau\rfloor\tau+1}^{t} (1-\beta)^{t-i}\cdot\frac{1}{K}\sum_{k'=1}^{K}\E\|M_{i-1}^{(k')}\|_F\notag\\
&\le
	2\sqrt2\,L\eta\tau\sqrt{r} + 4\eta\tau L\sqrt{r}\,\left(\frac1T\sum_{t=0}^{T-1}[1-(1-\beta)^{t-\lfloor t/\tau\rfloor\tau}]\right) + \delta\,\left(\frac1T\sum_{t=0}^{T-1}[1-(1-\beta)^{t-\lfloor t/\tau\rfloor\tau}]\right)\notag\\
&\quad + \sigma\beta\sqrt{\tau}
 + 2\gamma_2 \tau \cdot\frac{1}{T}\sum_{t=0}^{T-1} \frac{1}{K}\sum_{k=1}^{K} \E\|M_t^{(k)}\|_F ,
\label{eq:app-vr-momentum-final}
\end{align}
where averaging~\eqref{eq:app-vr-contrast-weight} gives
$\frac1T\sum_{t=0}^{T-1}[1-(1-\beta)^{t-\lfloor t/\tau\rfloor\tau}]\le\beta\tau$,
$(1/T)\sum_{t=0}^{T-1}\sqrt{(t-\lfloor t/\tau\rfloor\tau)}\le\sqrt\tau$ follows directly from $0\le (t-\lfloor t/\tau\rfloor\tau)\le\tau-1$,
for the compression term, each column belongs to a single synchronization interval and has at most $\tau$ weights, each at most one.

\end{proof}

\begin{lemma}[Averaged momentum estimation error]\label{lem:app-vr-momentum-error}
Let the momenta be generated by Algorithm~\ref*{alg:fedlimuonplus} under the conditions of Theorem~\ref*{thm:main}. Then
\begin{align}
&\frac1T\sum_{t=0}^{T-1}\E\normF{\frac1K\sum_k\nabla f^{(k)}(W_{t}^{k,+})-\bar M_{t}^{+}}
\le\frac\sigma{\beta T\sqrt K}
+\frac\sigma{\sqrt K}\sqrt{\frac\beta{2-\beta}} +\frac{3L\eta}{\sqrt K}\sqrt{\frac r{\beta(2-\beta)}}\notag\\
&\quad+\frac{\gamma_2(1-\beta)+\gamma_1}{\beta}\frac1T\sum_{t=0}^{T-1}\frac1K\sum_k\E\normF{M_t^{k,+}}\notag\\
&\quad +\gamma_1\frac1T\sum_{t=0}^{T-1}\E\normF{\nabla F(\bar W_t)}+\frac{\gamma_1}{\beta}\left(5L\eta\sqrt r+\frac{\beta(\delta+\sigma)}\tau+\frac{\sqrt{2L\Delta}+\delta+\sigma}T\right).
\label{eq:app-vr-momentum-assembled}
\end{align}
The states follow the post-synchronization convention in Appendix~\ref{app:common}.
\end{lemma}
\begin{proof}
By the paired local update, averaging over workers gives
\begin{align*}
&\frac1K\sum_k\nabla f^{(k)}(W_i^{k,-})-\bar M_i^- =(1-\beta)\left(\frac1K\sum_k\nabla f^{(k)}(W_{i-1}^{k,+})-\bar M_{i-1}^+\right)
+(1-\beta)\bar\rho_{i-1}\\
&\quad+\frac\beta K\sum_k\bigl[\nabla f^{(k)}(W_i^{k,-})-\nabla f^{(k)}(W_i^{k,-},\xi_i^k)\bigr] -\frac{1-\beta}K\sum_k\Bigl[\nabla f^{(k)}(W_i^{k,-},\xi_i^k)
-\nabla f^{(k)}(W_{i-1}^{k,+},\xi_i^k)\\
&\hspace{43mm}-\nabla f^{(k)}(W_i^{k,-})+\nabla f^{(k)}(W_{i-1}^{k,+})\Bigr].
\end{align*}
For the variance estimates, denote the gradient noise and centered paired increment by
\[
\begin{aligned}
\delta_i^k&=\nabla f^{(k)}(W_i^{k,-})-\nabla f^{(k)}(W_i^{k,-},\xi_i^k),\\
Z_i^k&=\nabla f^{(k)}(W_i^{k,-},\xi_i^k)-\nabla f^{(k)}(W_{i-1}^{k,+},\xi_i^k)\\
&\quad-\nabla f^{(k)}(W_i^{k,-})+\nabla f^{(k)}(W_{i-1}^{k,+}).
\end{aligned}
\]
The endpoints precede sampling, as specified in Appendix~\ref{app:common}.
At a communication step $i\in\mathcal S\setminus\{0\}$, let
\[
\chi_i=\frac1K\sum_{k=1}^{K}D_i^k-\nabla F(\bar W_i^-)
+\frac1K\sum_{k=1}^{K}\nabla f^{(k)}(W_i^{k,-}).
\]
By the unbiasedness of the paired gradients, $\E[\chi_i\mid\mathcal F_i^-]=0$, where $\mathcal F_i^-$ is the history immediately before drawing the auxiliary batch. By $\bar N_i=\bar M_i^-+K^{-1}\sum_kD_i^k$ and~\eqref{eq:sync-overwrite}, we have
\begin{equation}\label{eq:vr-sync-transition}
\begin{aligned}
&\frac1K\sum_k\nabla f^{(k)}(W_i^{k,+})-\bar M_i^+ =\frac1K\sum_k\nabla f^{(k)}(W_i^{k,-})-\bar M_i^-
+\nabla F(\bar W_i^-)-\frac1K\sum_k\nabla f^{(k)}(W_i^{k,-})\\
&\quad-\frac1K\sum_kD_i^k+\mathcal E_{2,i}+\mathcal E_{1,i} =\frac1K\sum_k\nabla f^{(k)}(W_i^{k,-})-\bar M_i^-
-\chi_i+\mathcal E_{2,i}+\mathcal E_{1,i}.
\end{aligned}
\end{equation}
Set $\chi_0=0$. Expanding the recursion, including the initial compression residuals, gives
\begin{align}
&\frac1K\sum_k\nabla f^{(k)}(W_{t}^{k,+})-\bar M_{t}^{+}\\
&={}(1-\beta)^{t}\bigl(\nabla F(W_0)-\bar M_0^-\bigr)+\sum_{i=1}^t(1-\beta)^{t-i+1}\bar\rho_{i-1}
\notag\\
&\quad+\sum_{i=1}^t\beta (1-\beta)^{t-i}\frac1K\sum_k[\nabla f^{(k)}(W_i^{k,-})-\nabla f^{(k)}(W_i^{k,-},\xi_i^k)]\notag\\
&\quad -\sum_{i=1}^t(1-\beta)^{t-i+1}\frac1K\sum_k\Bigl[
\nabla f^{(k)}(W_i^{k,-},\xi_i^k)-\nabla f^{(k)}(W_{i-1}^{k,+},\xi_i^k)\notag\\
&\hspace{42mm}-\nabla f^{(k)}(W_i^{k,-})+\nabla f^{(k)}(W_{i-1}^{k,+})\Bigr] +\sum_{j\tau\le t}(1-\beta)^{t-j\tau}\mathcal E_{2,j\tau}
+\sum_{j\tau\le t}(1-\beta)^{t-j\tau}\mathcal E_{1,j\tau}\notag\\
&\quad -\sum_{j\tau\le t}(1-\beta)^{t-j\tau}\chi_{j\tau}.
\label{eq:vr-gap-expansion-repaired}
\end{align}
Using $\mathcal E_{j\tau}=\mathcal E_{2,j\tau}+\mathcal E_{1,j\tau}$ and the triangle inequality,
\begin{align*}
&\E\left\|\frac1K\sum_k\nabla f^{(k)}(W_{t}^{k,+})-\bar M_{t}^{+}\right\|_F
\le\sum_{j=0}^4 T_j(t),\\
&T_0(t)=(1-\beta)^{t}\E\|\bigl(\nabla F(W_0)-\bar M_0^-\bigr)\|_F,\\
&T_1(t)=(1-\beta)\sum_{i=1}^t(1-\beta)^{t-i}\E\|\bar\rho_{i-1}\|_F,\\
&T_2(t)=\beta\E\left\|\sum_{i=1}^t(1-\beta)^{t-i}\frac1K\sum_k
\bigl[\nabla f^{(k)}(W_i^{k,-})-\nabla f^{(k)}(W_i^{k,-},\xi_i^k)\bigr]\right\|_F,\\
&T_3(t)=(1-\beta)\E\left\|\sum_{i=1}^t(1-\beta)^{t-i}\frac1K\sum_k
\begin{aligned}[t]
\Bigl[&\nabla f^{(k)}(W_i^{k,-},\xi_i^k)-\nabla f^{(k)}(W_{i-1}^{k,+},\xi_i^k)\\
&-\nabla f^{(k)}(W_i^{k,-})+\nabla f^{(k)}(W_{i-1}^{k,+})\Bigr]
\end{aligned}\right\|_F,\\
&T_4(t)=\E\left\|\sum_{j\tau\le t}(1-\beta)^{t-j\tau}(\mathcal E_{j\tau}-\chi_{j\tau})\right\|_F,
\end{align*}
By Jensen's inequality, Assumption~\ref*{asp:variance} and independence across workers,
\[
\E\|\bigl(\nabla F(W_0)-\bar M_0^-\bigr)\|_F
\le\left(\frac1{K^2}\sum_k\E\|\delta_0^k\|_F^2\right)^{1/2}
\le\frac\sigma{\sqrt K},
\qquad\frac1T\sum_{t=0}^{T-1}T_0(t)\le\frac\sigma{\beta T\sqrt K},
\]
where $\delta_0^k=\nabla f^{(k)}(W_0)-\nabla f^{(k)}(W_0,\xi_0^k)$. For the compression term, Lemma~\ref{lem:rsvd} gives
\begin{align*}
&\frac1T\sum_{t=0}^{T-1}T_1(t)
\le\frac{(1-\beta)\gamma_2}T\sum_{i=1}^{T-1}\left(\sum_{t=i}^{T-1}(1-\beta)^{t-i}\right)\frac1K\sum_k\E\|M_{i-1}^{k,+}\|_F\notag\\
&\le\frac{(1-\beta)\gamma_2}{\beta}\frac1T\sum_{t=0}^{T-1}\frac1K\sum_k\E\normF{M_t^{k,+}}.
\end{align*}
For the two stochastic terms, conditional independence across workers gives
\begin{align*}
&\E\|\bar\delta_i\|_F^2
=\frac1{K^2}\sum_k\E\|\delta_i^k\|_F^2\le\frac{\sigma^2}K,\\
&\E\|\bar Z_i\|_F^2
=\frac1{K^2}\sum_k\E\|Z_i^k\|_F^2
\le\frac{L^2}{K^2}\sum_k\E\|W_i^{k,-}-W_{i-1}^{k,+}\|_F^2\notag\\
&\le\frac{L^2\eta^2r}K,
\end{align*}
where the second inequality uses $\E\|X-\E[X\mid\mathcal F]\|_F^2\le\E\|X\|_F^2$ and Assumption~\ref*{asp:lms}. Jensen's inequality and martingale orthogonality give
\begin{align*}
&T_2(t)\le\beta\left(\sum_{i=1}^t(1-\beta)^{2(t-i)}\E\|\bar\delta_i\|_F^2\right)^{1/2}\notag\\
&\le\frac\sigma{\sqrt K}\sqrt{\frac\beta{2-\beta}},\\
&T_3(t)\le (1-\beta)\left(\sum_{i=1}^t(1-\beta)^{2(t-i)}\E\|\bar Z_i\|_F^2\right)^{1/2}\notag\\
&\le\frac{L\eta}{\sqrt K}\sqrt{\frac r{\beta(2-\beta)}}.
\end{align*}
For the synchronization term, by the triangle inequality and Lemma~\ref{lem:rsvd},
\begin{align*}
&\frac1T\sum_{t=0}^{T-1}T_4(t)
\le\frac1T\sum_{j=0}^{R-1}\left(\sum_{t=j\tau}^{T-1}(1-\beta)^{t-j\tau}\right)\E\|\mathcal E_{j\tau}\|_F +\frac1T\sum_{t=0}^{T-1}\E\|\sum_{j=1}^{\lfloor t/\tau\rfloor}(1-\beta)^{t-j\tau}\chi_{j\tau}\|_F\\
&\le\frac{\gamma_1}{\beta}\frac1T\sum_{j=0}^{R-1}\frac1K\sum_k\E\normF{N_{j\tau}^k}+\frac1T\sum_{t=0}^{T-1}\E\|\sum_{j=1}^{\lfloor t/\tau\rfloor}(1-\beta)^{t-j\tau}\chi_{j\tau}\|_F.
\end{align*}
For the auxiliary batch, the fluctuation is
\[
\chi_i=\frac1{KB}\sum_{k=1}^K\sum_{j=1}^B
\begin{aligned}[t]
\Bigl[&\nabla f^{(k)}(\bar W_i^-,\zeta_{i,j}^k)-\nabla f^{(k)}(W_i^{k,-},\zeta_{i,j}^k)\\
&-\nabla f^{(k)}(\bar W_i^-)+\nabla f^{(k)}(W_i^{k,-})\Bigr].
\end{aligned}
\]
Conditional on $\mathcal F_i^-$, the $KB$ summands are independent and centered.
Using $\operatorname{Var}(X\mid\mathcal F_i^-)\le\E[\|X\|_F^2\mid\mathcal F_i^-]$ and Assumption~\ref*{asp:lms}, we obtain
\begin{align}
&\E[\|\chi_i\|_F^2\mid\mathcal F_i^-]
\le\frac{L^2}{K^2B}\sum_k\|\bar W_i^--W_i^{k,-}\|_F^2\notag\\
&\le\frac{4L^2\eta^2\tau^2r}{KB}\qquad(i\in\mathcal S\setminus\{0\}).
\label{eq:sync-transport-variance}
\end{align}
Since the auxiliary fluctuations are martingale differences, we obtain
\begin{align}
&\frac1T\sum_{t=0}^{T-1}\E\|\sum_{j=1}^{\lfloor t/\tau\rfloor}(1-\beta)^{t-j\tau}\chi_{j\tau}\|_F \overset{\mathrm{(i)}}\le\left(\frac1T\sum_{t=0}^{T-1}\E\|\sum_{j=1}^{\lfloor t/\tau\rfloor}(1-\beta)^{t-j\tau}\chi_{j\tau}\|_F^2\right)^{1/2}\notag\\
&\overset{\mathrm{(ii)}}=\left[\frac1T\sum_{j=1}^{R-1}\sum_{t=j\tau}^{T-1}
(1-\beta)^{2(t-j\tau)}\E\|\chi_{j\tau}\|_F^2\right]^{1/2}\notag\\
&\le\left[\frac{4L^2\eta^2\tau^2r}{KB}\frac{R}{T\beta(2-\beta)}\right]^{1/2}\notag\\
&=\frac{2L\eta}{\sqrt K}\sqrt{\frac r{\beta(2-\beta)}},
\label{eq:sync-transport-column-sum}
\end{align}
where (i) follows from Jensen's inequality, (ii) follows from martingale orthogonality and exchanging the finite sums, and the last equality uses $B=\tau$ and $R/T=1/\tau$.
By Lemma~\ref{lem:sync-norm-bridge},
\[
\begin{aligned}
&\frac1T\sum_{t=0}^{T-1}T_4(t)\le\frac{\gamma_1}{\beta}(\frac1T\sum_{t=0}^{T-1}\frac1K\sum_k\E\normF{M_t^{k,+}}\notag\\
&\quad +\beta \frac1T\sum_{t=0}^{T-1}\E\normF{\nabla F(\bar W_t)}+\left(5L\eta\sqrt r+\frac{\beta(\delta+\sigma)}\tau+\frac{\sqrt{2L\Delta}+\delta+\sigma}T\right))\notag\\
&\quad +\frac{2L\eta}{\sqrt K}\sqrt{\frac r{\beta(2-\beta)}}.
\end{aligned}
\]
Combining these estimates, we obtain \eqref{eq:app-vr-momentum-assembled}.
\end{proof}

\newpage
\begin{samepage}
\begin{theorem}[FedLiMuon$^+$ convergence]\label{thm:vr}
Under Assumptions~\ref*{asp:smooth}--\ref*{asp:heterogeneity}, \ref*{asp:lms} and the conditions of Lemma~\ref{lem:rsvd}, let $\{W_t^{(k)}\}_{t=0}^T$ be generated by Algorithm~\ref*{alg:fedlimuonplus} with the synchronization operations in Section~\ref*{sec:our_algo}.
Let $\eta_t=\eta>0$, $\beta_t=\beta\in(0,1)$ and $T=R\tau$, where $R,\tau\in\mathbb N$, $\beta\tau\le1$ and $B=\tau$ in~\eqref{eq:sync-transport}.
If $\gamma_2\le\beta/(48\sqrt r)$ and $\gamma_1\le\beta/(16\sqrt r)$, then
\begin{align}
&\frac1T\sum_{t=0}^{T-1}\E\normF{\nabla F(\bar W_t)}
\le\frac1{1-4\sqrt r\gamma_1}\Biggl[\frac{2\Delta}{\eta T} +\eta rL\left(1+8(1+\sqrt2)\tau+16\beta\tau^2\right)\notag\\
&\quad+4\sqrt r\left(\frac\sigma{\beta T\sqrt K}
+\frac\sigma{\sqrt K}\sqrt{\frac\beta{2-\beta}}
+\frac{3L\eta}{\sqrt K}\sqrt{\frac r{\beta(2-\beta)}}\right) +4\sqrt r\sigma\beta\sqrt\tau
+\frac{4\sqrt r\delta}T\sum_{t=0}^{T-1}\left[1-(1-\beta)^{t-\lfloor t/\tau\rfloor\tau}\right]\notag\\
&\quad+\frac{4\sqrt r\gamma_1}{\beta}\left(5L\eta\sqrt r
+\frac{\beta(\delta+\sigma)}\tau+\frac{\sqrt{2L\Delta}+\delta+\sigma}T\right)\Biggr],
\label{eq:app-vr-bound}
\end{align}
where $\Delta=F(W_0)-F^*$, $r=\min(m,n)$ and $1-4\sqrt r\gamma_1\ge3/4$.
\end{theorem}
\end{samepage}
\begin{proof}[Proof of Theorem~\ref{thm:vr}]
By Lemma~\ref{lem:common-descent}, summing over $t=0,\ldots,T-1$ and using $F(\bar W_T)\ge F^*$, we have
\begin{align*}
&\frac1T\sum_{t=0}^{T-1}\E\normF{\nabla F(\bar W_t)}\le{}\frac{2\Delta}{\eta T}+rL\eta
+4\sqrt rL\underbrace{\frac1T\sum_t\frac1K\sum_k\E\|\bar W_t-W_t^{k,+}\|_F}_{\mathrm{(I)}}\\
&\quad +4\sqrt r\underbrace{\frac1T\sum_t\frac1K\sum_k\E\|\bar M_t-M_t^{k,+}\|_F}_{\mathrm{(II)}}
+4\sqrt r\underbrace{\frac1T\sum_t\E\left\|\frac1K\sum_k\nabla f^{(k)}(W_{t}^{k,+})-\bar M_{t}^{+}\right\|_F}_{\mathrm{(III)}}\notag\\
&\quad -\frac1T\sum_t\frac1K\sum_k\E\|M_t^{k,+}\|_*.
\end{align*}
The drift bound gives (I)$\le2\eta\tau\sqrt r$, and Lemma~\ref{lem:app-vr-storm} gives
\[
\begin{aligned}
&\mathrm{(II)}\le2\sqrt2L\eta\tau\sqrt r
+\left(\frac1T\sum_{t=0}^{T-1}[1-(1-\beta)^{t-\lfloor t/\tau\rfloor\tau}]\right)(4\eta\tau L\sqrt r+\delta)\notag\\
&\quad +\sigma\beta\sqrt\tau+2\gamma_2\tau \frac1T\sum_{t=0}^{T-1}\frac1K\sum_k\E\normF{M_t^{k,+}}.
\end{aligned}
\]
By Lemma~\ref{lem:app-vr-momentum-error} and $\|M_t^{k,+}\|_*\ge\|M_t^{k,+}\|_F$, substituting the bounds for (I)--(III) gives
\begin{align*}
&\frac1T\sum_{t=0}^{T-1}\E\normF{\nabla F(\bar W_t)}\le\frac{2\Delta}{\eta T}+rL\eta+8(1+\sqrt2)\eta\tau rL +16\beta\eta\tau^2rL\\
&\quad+4\sqrt r\delta\left(\frac1T\sum_{t=0}^{T-1}[1-(1-\beta)^{t-\lfloor t/\tau\rfloor\tau}]\right)+4\sqrt r\sigma\beta\sqrt\tau +\frac{4\sqrt r\gamma_1}{\beta}\left(5L\eta\sqrt r+\frac{\beta(\delta+\sigma)}\tau+\frac{\sqrt{2L\Delta}+\delta+\sigma}T\right)\notag\\
&\quad +4\sqrt r\gamma_1\frac1T\sum_{t=0}^{T-1}\E\normF{\nabla F(\bar W_t)} +4\sqrt r\left(\frac\sigma{\beta T\sqrt K}
+\frac\sigma{\sqrt K}\sqrt{\frac\beta{2-\beta}}
+\frac{3L\eta}{\sqrt K}\sqrt{\frac r{\beta(2-\beta)}}\right)\\
&\quad+\left(8\sqrt r\gamma_2\tau+\frac{4\sqrt r(\gamma_2(1-\beta)+\gamma_1)}\beta-1\right)\frac1T\sum_{t=0}^{T-1}\frac1K\sum_k\E\normF{M_t^{k,+}}.
\end{align*}
The momentum-dependent term is
\[
\left(8\sqrt r\gamma_2\tau
+\frac{4\sqrt r(\gamma_2(1-\beta)+\gamma_1)}\beta-1\right)\frac1T\sum_{t=0}^{T-1}\frac1K\sum_k\E\normF{M_t^{k,+}}.
\]
Using $\beta\tau\le1$ and $1-\beta\le1$, the positive coefficient is at most $(12\sqrt r\gamma_2+4\sqrt r\gamma_1)/\beta\le1/2$. Hence the momentum terms are nonpositive. Moving $4\sqrt r\gamma_1\frac1T\sum_{t=0}^{T-1}\E\normF{\nabla F(\bar W_t)}$ to the left, using $1-4\sqrt r\gamma_1\ge3/4$ and substituting $\left(\frac1T\sum_{t=0}^{T-1}[1-(1-\beta)^{t-\lfloor t/\tau\rfloor\tau}]\right)\le\beta\tau$ into the drift term, we obtain~\eqref{eq:app-vr-bound}.

For an integer schedule use $\tau=\lfloor c_\tau T^{1/3}K^{-2/3}\rfloor$ and an admissible horizon divisible by $\tau$. Sufficient constraints, before rounding, are
\begin{equation}\label{eq:vr-certified-horizon}
\begin{gathered}
T\ge c_\tau^{-3}K^2,\qquad T>c_\beta^{3/2}K^{1/2},\qquad
T\ge(c_\beta c_\tau)^3/K,\\
T\le\min\left\{\left(\frac{c_\beta K^{1/3}}{48\sqrt r\gamma_2}\right)^{3/2},\
\left(\frac{c_\beta K^{1/3}}{16\sqrt r\gamma_1}\right)^{3/2}\right\}.
\end{gathered}
\end{equation}
The first three constraints ensure $\tau\ge1$, $\beta<1$ and $\beta\tau\le1$. Select a nonempty interval satisfying all of them, the rounding changes $\tau$ by at most a constant factor. Substituting $\eta=c_\eta K^{1/3}T^{-2/3}$, $\beta=c_\beta K^{1/3}T^{-2/3}$ and $\tau\asymp T^{1/3}K^{-2/3}$, we have
\begin{align*}
&\frac1{\eta T}+\eta\tau+\beta\tau+\sqrt{\frac\beta K}+\frac\eta{\sqrt{K\beta}} =\mathcal O((KT)^{-1/3}),\\
&\eta+\beta\eta\tau^2+\beta\sqrt\tau+\frac1{\beta T\sqrt K}
=\mathcal O\bigl(K^{1/3}T^{-2/3}+K^{-2/3}T^{-2/3} +T^{-1/2}+K^{-5/6}T^{-1/3}\bigr)\\
&=\mathcal O((KT)^{-1/3}),
\end{align*}
where the last equality uses $T\ge c_\tau^{-3}K^2$. Moreover
\[
\begin{aligned}
&\frac{\gamma_1}{\beta}\left(5L\eta\sqrt r+\frac{\beta(\delta+\sigma)}\tau+\frac{\sqrt{2L\Delta}+\delta+\sigma}T\right)\notag\\
&=\mathcal O\left(\eta+\frac\beta\tau+\frac1T\right)
=\mathcal O\left(K^{1/3}T^{-2/3}+KT^{-1}+T^{-1}\right)\notag\\
&=\mathcal O((KT)^{-1/3})
\end{aligned}
\]
on the stated interval. Substituting these estimates into~\eqref{eq:app-vr-bound} and using $1-4\sqrt r\gamma_1\ge3/4$, we obtain
\[
\frac1T\sum_{t=0}^{T-1}\E\|\nabla F(\bar W_t)\|_F\le\mathcal O((KT)^{-1/3}).
\]

Choose $T=\Theta(1/(K\varepsilon^3))$ in the range specified by~\eqref{eq:vr-certified-horizon}, with the corresponding integer $\tau$. Each worker makes at most $4T+1$ stochastic-gradient queries and participates in $\mathcal O(\varepsilon^{-2})$ synchronizations. The resulting communication costs per worker are $\mathcal O((m+n)\hat r\varepsilon^{-2})$ for momentum and $\mathcal O(mn\varepsilon^{-2})$ for model parameters. For fixed $\gamma=\max\{\gamma_1,\gamma_2\}>0$, the upper bound on $T$ in~\eqref{eq:vr-certified-horizon} requires $\varepsilon\ge c\sqrt{\gamma/K}$, where $c>0$ depends only on the problem and schedule constants.
\end{proof}

\section{Common Definitions and Lemmas for Newton--Schulz Updates}\label{app:ns-common}
Under Assumption~\ref*{asp:ns-direction}, in particular,
\begin{equation}
\label{eq:app-ns-direction-properties}
\normF{O_t^k}\le b\sqrt r,\quad \normF{W_{t+1}^{k,-}-W_t^{k,+}}\le b\eta\sqrt r.
\end{equation}

We establish the NS direction bounds and the common estimates used in Appendices~\ref{app:ns-base} and~\ref{app:ns-plus}.

\begingroup
\allowdisplaybreaks[1]

For $M\ne0$, initialize $X_0=M/\normF M$ and compute
\begin{equation}\label{eq:ns-iteration}
X_{j+1}=c_0X_j+c_1X_jX_j^\top X_j+c_2(X_jX_j^\top)^2X_j,
\qquad j=0,\ldots,q-1.
\end{equation}
Set $\operatorname{NS}_q(M)=X_q$ and $\operatorname{NS}_q(0)=0$.
The coefficients are $(c_0,c_1,c_2)=(15/8,-5/4,3/8)$ for Taylor NS~\citep{kim2026ns} and $(3.4445,-4.7750,2.0315)$ for the Muon polynomial.

\begin{lemma}[NS direction bounds]\label{lem:ns-direction}
Let $q\ge1$ and let $O_q(M)$ be generated by~\eqref{eq:ns-iteration}. For every $M\in\R^{m\times n}$,
\begin{equation}\label{eq:ns-direction-constants}
\inner{M}{O_q(M)}\ge a\normF M,\qquad
\normop{O_q(M)}\le b,\qquad
(a,b)=
\begin{cases}
(1,1),&\text{Taylor NS},\\
(2/3,5/4),&\text{Muon polynomial}.
\end{cases}
\end{equation}
\end{lemma}

\begin{proof}
Let $M\ne0$ and write its compact SVD as $M=U\Sigma V^\top$. Since the NS iteration preserves the singular vector spaces,
\[
O_q(M)=U\operatorname{diag}(x_{1,q},\ldots,x_{s,q})V^\top,
\qquad x_{i,0}=\frac{\sigma_i(M)}{\normF M}\in(0,1],
\]
where $s=\operatorname{rank}(M)$ and $x_{i,j+1}=c_0x_{i,j}+c_1x_{i,j}^3+c_2x_{i,j}^5$.
The scalar bounds verified below imply, by induction, $ax_{i,0}\le x_{i,q}\le b$ for either polynomial and every $q\ge1$.
Using the singular-value representation, as in the direction-alignment analysis of~\citet{wang2026practicalmuon}, we obtain
\begin{align*}
\inner{M}{O_q(M)}
&=\sum_{i=1}^{s}\sigma_i(M)x_{i,q}
\ge\frac{a}{\normF M}\sum_{i=1}^{s}\sigma_i(M)^2
=a\normF M,\\
\normop{O_q(M)}&=\max_{1\le i\le s}x_{i,q}\le b.
\end{align*}
Zero singular values remain zero, and $M=0$ follows from $O_q(0)=0$.

It remains to verify the scalar bounds for the two polynomials.
For Taylor NS~\citep{takezawa2026fedmuon},
\[
x\le\phi(x)=\frac{15x-10x^3+3x^5}{8}\le1
\qquad(0\le x\le1).
\]
Thus $x_{i,0}\le x_{i,q}\le1$ by induction.
For the Muon polynomial, put
\[
\psi(x)=\frac{6889x-9550x^3+4063x^5}{2000}.
\]
On $0\le x\le2/3$,
\[
\psi(x)-x
=\frac{x}{2000}(4889-9550x^2+4063x^4)
\ge\frac{x}{2000}\left(4889-9550\frac49\right)\ge0.
\]
Evaluating $\psi$ at the endpoints and the zeros of $\psi'$ gives
\[
\psi([0,5/4])\subseteq[0,5/4],\qquad
\psi([2/3,5/4])\subseteq[2/3,5/4].
\]
Since $x_{i,0}\in(0,1]$, induction yields
\[
\frac23x_{i,0}\le\min\{x_{i,0},2/3\}\le x_{i,q}\le\frac54.
\]
\end{proof}

We use the notation and compression bounds in Appendix~\ref{app:common} and the direction bounds in Assumption~\ref*{asp:ns-direction}.
Let $h=b\eta$. Along the NS trajectory,
\begin{equation}\label{eq:ns-remainders}
\frac1T\sum_{t=0}^{T-1}[1-(1-\beta)^{t-\lfloor t/\tau\rfloor\tau}]\le\beta\tau.
\end{equation}

\begin{lemma}[NS descent and model drift]\label{lem:ns-descent}
Under Assumptions~\ref*{asp:smooth} and~\ref*{asp:ns-direction}, we have
\begin{align}
&a\frac1T\sum_{t=0}^{T-1}\E\normF{\nabla F(\bar W_t)} \le\frac{2\Delta}{\eta T}+\eta b^2rL +4b\sqrt r L\frac1{KT}\sum_{t=0}^{T-1}\sum_{k=1}^K\E\normF{W_t^{k,+}-\bar W_t}\notag\\
&\quad+4b\sqrt r\frac1{KT}\sum_{t=0}^{T-1}\sum_{k=1}^K\E\normF{M_t^{k,+}-\bar M_t} +4b\sqrt r\frac1T\sum_{t=0}^{T-1}\E\normF{\frac1K\sum_k\nabla f^{(k)}(W_{t}^{k,+})-\bar M_{t}^{+}}\notag\\
&\quad-a\frac1{KT}\sum_{t=0}^{T-1}\sum_{k=1}^K\E\normF{M_t^{k,+}}.\notag\\
&\frac1{KT}\sum_{t=0}^{T-1}\sum_{k=1}^K\E\normF{W_t^{k,+}-\bar W_t}\le2b\eta\tau\sqrt r.
\label{eq:ns-master}
\end{align}
\end{lemma}

\begin{proof}
Put $g_t=\nabla F(\bar W_t)$,
$z_t=\normF{g_t-\bar M_t}+K^{-1}\sum_k\normF{M_t^{k,+}-\bar M_t}$ and
$S_t=K^{-1}\sum_k\normF{M_t^{k,+}}$.
By Assumption~\ref*{asp:ns-direction} and Cauchy--Schwarz,
\begin{align*}
\inner{M_t^{k,+}}{O_t^k}&\ge a\normF{M_t^{k,+}},
\qquad\normF{O_t^k}\le\sqrt r\normop{O_t^k}\le b\sqrt r,\\
\inner{g_t}{\bar O_t}
&=\frac1K\sum_k\left[\inner{M_t^{k,+}}{O_t^k}+\inner{g_t-M_t^{k,+}}{O_t^k}\right]\\
&\ge aS_t-\frac{b\sqrt r}{K}\sum_k\normF{g_t-M_t^{k,+}}
\ge aS_t-b\sqrt r z_t,\\
S_t&\ge\normF{g_t}-\frac1K\sum_k\normF{g_t-M_t^{k,+}}
\ge\normF{g_t}-z_t,\\
\inner{g_t}{\bar O_t}
&\ge\frac a2\normF{g_t}+\frac a2S_t
-\left(b\sqrt r+\frac a2\right)z_t\\
&\ge\frac a2\normF{g_t}+\frac a2S_t-2b\sqrt r z_t,
\end{align*}
where $a\le b$ and $r\ge1$ give the last inequality.
By~\eqref{eq:common-gap-decomp} and model averaging,
\begin{align*}
\normF{g_t-\bar M_t}
&\le\normF{\frac1K\sum_k\nabla f^{(k)}(W_t^{k,+})-\bar M_t^+}
+\frac LK\sum_k\normF{W_t^{k,+}-\bar W_t},\\
\bar W_{t+1}&=\bar W_t-\eta\bar O_t,
\qquad\normF{\bar O_t}\le\frac1K\sum_k\normF{O_t^k}\le b\sqrt r.
\end{align*}
Smoothness gives
\begin{align}
&F(\bar W_{t+1})
\le F(\bar W_t)-\eta\inner{\nabla F(\bar W_t)}{\bar O_t}
+\frac{L\eta^2}2\normF{\bar O_t}^2\notag\\
&\le F(\bar W_t)-\frac{a\eta}2\normF{\nabla F(\bar W_t)}
-\frac{a\eta}{2K}\sum_k\normF{M_t^{k,+}} +\frac{2b\eta\sqrt r L}K\sum_k\normF{W_t^{k,+}-\bar W_t} +\frac{2b\eta\sqrt r}K\sum_k\normF{M_t^{k,+}-\bar M_t}\notag\\
&\quad+2b\eta\sqrt r\normF{\frac1K\sum_k\nabla f^{(k)}(W_t^{k,+})-\bar M_t}
+\frac{L\eta^2b^2r}2.
\label{eq:ns-one-step-descent}
\end{align}
Summing over $t$ and using
\[
\sum_{t=0}^{T-1}\E[F(\bar W_t)-F(\bar W_{t+1})]
=F(W_0)-\E F(\bar W_T)\le\Delta,
\]
we obtain
\begin{align*}
&a\frac1T\sum_{t=0}^{T-1}\E\normF{\nabla F(\bar W_t)} \le\frac{2\Delta}{\eta T}+\eta b^2rL +4b\sqrt r L\frac1{KT}\sum_{t=0}^{T-1}\sum_{k=1}^K\E\normF{W_t^{k,+}-\bar W_t}\\
&\quad+4b\sqrt r\frac1{KT}\sum_{t=0}^{T-1}\sum_{k=1}^K\E\normF{M_t^{k,+}-\bar M_t} +4b\sqrt r\frac1T\sum_{t=0}^{T-1}\E\normF{\frac1K\sum_k\nabla f^{(k)}(W_{t}^{k,+})-\bar M_{t}^{+}}\\
&\quad-\frac{a}{KT}\sum_{t=0}^{T-1}\sum_{k=1}^K\E\normF{M_t^{k,+}}.
\end{align*}
Let $s=\lfloor t/\tau\rfloor\tau$. Since $W_s^{k,+}=\bar W_s$,
\begin{align*}
W_t^{k,+}-\bar W_t&=-\eta\sum_{i=s}^{t-1}(O_i^k-\bar O_i),\\
\normF{W_t^{k,+}-\bar W_t}
&\le\eta\sum_{i=s}^{t-1}\bigl(\normF{O_i^k}+\normF{\bar O_i}\bigr)\\
&\le2b\eta(t-s)\sqrt r\le2h\tau\sqrt r,\\
\normF{W_{t+1}^{k,-}-W_t^{k,+}}
&=\eta\normF{O_t^k}\le h\sqrt r.
\end{align*}
At synchronization the post-update sum is empty. Before synchronization, the preceding round contains at most $\tau$ updates, giving the same bound for $\normF{W_t^{k,-}-\bar W_t^-}$, with zero drift at $t=0$.
\end{proof}

Hence
\begin{equation}\label{eq:ns-adapted-step-bounds}
\normF{W_{t+1}^{k,-}-W_t^{k,+}}\le h\sqrt r,\qquad
\normF{W_t^{k,-}-\bar W_t^-}\le2h\tau\sqrt r.
\end{equation}

The model states in each gradient pair are determined before sampling. Auxiliary batches are drawn after the local update and before communication sketches.

\begin{lemma}[Accumulated compression error]\label{lem:ns-compression}
Under the assumptions of the respective algorithm and~\eqref{eq:ns-adapted-step-bounds}, let $h=b\eta$. Then
\begin{align}
&\frac1T\sum_{i\in\mathcal S}\frac1K\sum_k\E\normF{N_i^k} \le\frac1{KT}\sum_{t=0}^{T-1}\sum_{k=1}^K\E\normF{M_t^{k,+}}+\beta\frac1T\sum_{t=0}^{T-1}\E\normF{\nabla F(\bar W_t)}\notag\\
&\quad+5Lh\sqrt r+\frac{\beta(\delta+\sigma)}\tau+\frac{\sqrt{2L\Delta}+\delta+\sigma}T.
\label{eq:ns-upload-bridge}
\end{align}
and
\begin{align}
&\frac1T\sum_{t=0}^{T-1}\E\left\|
(1-\beta)\sum_{i=1}^t(1-\beta)^{t-i}\bar\rho_{i-1}
+\sum_{\substack{i\in\mathcal S\notag\\
i\le t}}(1-\beta)^{t-i}\mathcal E_i\right\|_F\notag\\
&\le\frac{(1-\beta)\gamma_2+\gamma_1}{\beta}\frac1{KT}\sum_{t=0}^{T-1}\sum_{k=1}^K\E\normF{M_t^{k,+}} +\gamma_1\frac1T\sum_{t=0}^{T-1}\E\normF{\nabla F(\bar W_t)}\notag\\
&\quad+\frac{\gamma_1}{\beta}\left(5Lh\sqrt r+\frac{\beta(\delta+\sigma)}\tau+\frac{\sqrt{2L\Delta}+\delta+\sigma}T\right).
\label{eq:ns-compression-sum}
\end{align}
\end{lemma}

\begin{proof}
For nonnegative $a_i$, exchanging the finite sums gives
\begin{align}
\frac1T\sum_{t=0}^{T-1}\sum_{i=1}^t(1-\beta)^{t-i}a_i
&\le\frac1{\beta T}\sum_{i=1}^{T-1}a_i,\notag\\
\sum_{j=0}^{\infty}(1-\beta)^{2j}
&=\frac1{1-(1-\beta)^2}=\frac1{\beta(2-\beta)}.
\label{eq:ns-geometric-sums}
\end{align}
The first inequality also holds for a sum restricted to communication indices, including $i=0$. By Lemma~\ref{lem:rsvd},
\begin{equation}\label{eq:ns-residual-bounds}
\E\normF{\bar\rho_i}\le\frac{\gamma_2}K\sum_k\E\normF{M_i^{k,+}},\qquad
\E\normF{\mathcal E_i}\le\frac{\gamma_1}K\sum_k\E\normF{N_i^k}.
\end{equation}
No centering is assumed for the compression residuals.

For $i\in\mathcal S\setminus\{0\}$, FedLiMuon satisfies
\[
\frac1K\sum_k\E\normF{N_i^k}
\le(1-\beta) \frac1K\sum_k\E\normF{M_{i-1}^{k,+}}+\beta\E\normF{\nabla F(\bar W_i)}
+\beta(2Lh\tau\sqrt r+\delta+\sigma).
\]
Here we use $\normF{C_2(M)}\le\normF M$ and
\begin{align*}
\frac1K\sum_k\E\normF{\nabla f^{(k)}(W_i^{k,-},\xi_i^k)}
&\le\E\normF{\nabla F(\bar W_i)}+\frac LK\sum_k\E\normF{W_i^{k,-}-\bar W_i}
+\delta+\sigma\\
&\le\E\normF{\nabla F(\bar W_i)}+2Lh\tau\sqrt r+\delta+\sigma.
\end{align*}
For FedLiMuon$^+$,
\[\begin{gathered}
N_i^k=(1-\beta) C_2(M_{i-1}^{k,+})+X_i^k
+\beta \nabla f^{(k)}(W_{i-1}^{k,+},\xi_i^k)+D_i^k,
\\
X_i^k=\nabla f^{(k)}(W_i^{k,-},\xi_i^k)-\nabla f^{(k)}(W_{i-1}^{k,+},\xi_i^k).
\end{gathered}\]
By mean-squared smoothness and Jensen's inequality,
\begin{align*}
\E\normF{X_i^k}&\le L\bigl(\E\normF{W_i^{k,-}-W_{i-1}^{k,+}}^2\bigr)^{1/2}\le Lh\sqrt r,\\
\frac1K\sum_k\E\normF{D_i^k}
&\le\frac LK\sum_k\E\normF{\bar W_i^--W_i^{k,-}}\le2Lh\tau\sqrt r.
\end{align*}
Thus,
\begin{align*}
\frac1K\sum_k\E\normF{N_i^k}
&\le(1-\beta) \frac1K\sum_k\E\normF{M_{i-1}^{k,+}}+\beta\E\normF{\nabla F(\bar W_{i-1})} +Lh\sqrt r+2Lh\tau\sqrt r
+\beta(2Lh\tau\sqrt r+\delta+\sigma).
\end{align*}
Since $R/T=1/\tau$, $\beta<1$ and $\tau\ge1$,
\begin{align*}
&\frac1T\sum_{i\in\mathcal S\setminus\{0\}}
\bigl(Lh\sqrt r+2Lh\tau\sqrt r+2\beta Lh\tau\sqrt r\bigr) =\frac{R-1}{T}Lh\sqrt r(1+2\tau+2\beta\tau)\\
&\le Lh\sqrt r\left(\frac1\tau+2+2\beta\right)
\le5Lh\sqrt r=5Lb\eta\sqrt r.
\end{align*}
At initialization,
\[
\frac1K\sum_k\E\normF{N_0^k}
\le\normF{\nabla F(W_0)}+\delta+\sigma
\le\sqrt{2L\Delta}+\delta+\sigma.
\]
Indeed, smoothness gives
\[
F^*\le F\left(W_0-L^{-1}\nabla F(W_0)\right)
\le F(W_0)-\frac1{2L}\normF{\nabla F(W_0)}^2,
\qquad\normF{\nabla F(W_0)}\le\sqrt{2L\Delta}.
\]
Summing over the distinct indices $i-1$ gives, for both algorithms,
\begin{align*}
&\frac1T\sum_{i\in\mathcal S}\frac1K\sum_k\E\normF{N_i^k} \le\frac1{KT}\sum_{t=0}^{T-1}\sum_{k=1}^K\E\normF{M_t^{k,+}}+\beta\frac1T\sum_{t=0}^{T-1}\E\normF{\nabla F(\bar W_t)}\\
&\quad+5Lh\sqrt r+\frac{\beta(\delta+\sigma)}\tau+\frac{\sqrt{2L\Delta}+\delta+\sigma}T.
\end{align*}
By~\eqref{eq:ns-geometric-sums}, \eqref{eq:ns-residual-bounds} and~\eqref{eq:ns-upload-bridge},
\begin{align*}
&\frac1T\sum_{t=0}^{T-1}\E\left\|
(1-\beta)\sum_{i=1}^t(1-\beta)^{t-i}\bar\rho_{i-1}
+\sum_{\substack{i\in\mathcal S\\
i\le t}}(1-\beta)^{t-i}\mathcal E_i\right\|_F\\
&\le\frac{(1-\beta)\gamma_2+\gamma_1}{\beta}\frac1{KT}\sum_{t=0}^{T-1}\sum_{k=1}^K\E\normF{M_t^{k,+}} +\gamma_1\frac1T\sum_{t=0}^{T-1}\E\normF{\nabla F(\bar W_t)}\\
&\quad+\frac{\gamma_1}{\beta}\left(5Lh\sqrt r+\frac{\beta(\delta+\sigma)}\tau+\frac{\sqrt{2L\Delta}+\delta+\sigma}T\right).
\end{align*}
\end{proof}

\begin{lemma}[Initialization and gradient noise]\label{lem:ns-sampling}
Under Assumption~\ref*{asp:variance} and conditionally independent gradient samples across workers, let
$\delta_i^k=\nabla f^{(k)}(W_i^{k,-})-\nabla f^{(k)}(W_i^{k,-},\xi_i^k)$ and $\bar\delta_i=K^{-1}\sum_k\delta_i^k$.
Write $e_0^{\rm raw}=K^{-1}\sum_k[\nabla f^{(k)}(W_0)-\nabla f^{(k)}(W_0,\xi_0^k)]$.
Then
\begin{align}
\frac1T\sum_{t=0}^{T-1}(1-\beta)^t\E\normF{e_0^{\rm raw}}
&\le\frac\sigma{\beta T\sqrt K},\notag\\
\beta\E\left\|\sum_{i=1}^t(1-\beta)^{t-i}\bar\delta_i\right\|_F
&\le\beta\left(\sum_{i=1}^t(1-\beta)^{2(t-i)}\E\normF{\bar\delta_i}^2\right)^{1/2}
\le\frac\sigma{\sqrt K}\sqrt{\frac\beta{2-\beta}}.
\label{eq:ns-initial-noise-bounds}
\end{align}
\end{lemma}

\begin{proof}
Let $\mathcal F_i$ be the history before drawing the local samples at step $i$. Conditional independence across workers gives
\begin{align*}
\E[\bar\delta_i\mid\mathcal F_i]&=0,\\
\E[\normF{\bar\delta_i}^2\mid\mathcal F_i]
&=\frac1{K^2}\sum_k\E[\normF{\delta_i^k}^2\mid\mathcal F_i]
\le\frac{\sigma^2}{K},\\
\E\normF{e_0^{\rm raw}}^2&\le\frac{\sigma^2}{K},\\
\E\inner{\bar\delta_i}{\bar\delta_j}
&=\E\inner{\bar\delta_i}{\E[\bar\delta_j\mid\mathcal F_j]}=0\qquad(i<j).
\end{align*}
By Jensen's inequality and~\eqref{eq:ns-geometric-sums},
\begin{align*}
\frac1T\sum_{t=0}^{T-1}(1-\beta)^t\E\normF{e_0^{\rm raw}}
&\le\frac{\sigma}{T\sqrt K}\sum_{t=0}^{T-1}(1-\beta)^t
\le\frac{\sigma}{\beta T\sqrt K},\\
\E\left\|\sum_{i=1}^t(1-\beta)^{t-i}\bar\delta_i\right\|_F^2
&=\sum_{i=1}^t(1-\beta)^{2(t-i)}\E\normF{\bar\delta_i}^2\\
&\le\frac{\sigma^2}{K}\sum_{i=1}^t(1-\beta)^{2(t-i)}
\le\frac{\sigma^2}{K\beta(2-\beta)},\\
\beta\E\left\|\sum_{i=1}^t(1-\beta)^{t-i}\bar\delta_i\right\|_F
&\le\frac{\sigma}{\sqrt K}\sqrt{\frac\beta{2-\beta}}.
\end{align*}
\end{proof}

Since $\normnuc{\nabla F(W)}\le\sqrt r\normF{\nabla F(W)}$, the Frobenius bounds in Theorems~\ref{thm:app-ns-base} and~\ref{thm:app-ns-plus} also give nuclear-norm bounds with an additional factor $\sqrt r$.

\section{Convergence Analysis of FedLiMuon with Newton--Schulz}\label{app:ns-base}

We establish Theorem~\ref{thm:app-ns-base} through the following auxiliary lemmas, using Appendices~\ref{app:common} and~\ref{app:ns-common}.

\begin{lemma}[Client momentum disagreement]\label{lem:ns-base-disagreement}
Under Assumptions~\ref*{asp:smooth}--\ref*{asp:heterogeneity}, \ref*{asp:ns-direction} and the conditions of Lemma~\ref{lem:rsvd}, let the momenta be generated by FedLiMuon with NS updates. Let $\eta>0$ and $\beta\in(0,1)$. Then
\begin{align}
&\frac1{KT}\sum_{t=0}^{T-1}\sum_{k=1}^K\E\normF{M_t^{k,+}-\bar M_t} \le[4b\eta\tau L\sqrt r+2\sigma+\delta]\beta\tau +\frac{2(1-\beta)\gamma_2}{\beta}\frac1{KT}\sum_{t=0}^{T-1}\sum_{k=1}^K\E\normF{M_t^{k,+}}.
\label{eq:ns-D-base}
\end{align}
\end{lemma}

\begin{proof}
Let $s=\lfloor t/\tau\rfloor\tau$. At $t=s$, $M_s^{(k)}=\bar M_s$ and the sums below are empty. For $s<t<s+\tau$, the states without plus or minus superscripts are the local pre-synchronization outputs, and
\[
M_t^{(k)} = (1-\beta)\hat{M}_{t-1}^{(k)} + \beta \nabla f^{(k)}(W_t^{(k)}, \xi_t^{(k)})
          = (1-\beta)(M_{t-1}^{(k)} - \rho_{t-1}^{(k)}) + \beta \nabla f^{(k)}(W_t^{(k)},\xi_t^{(k)}),
\]
where $\rho_{t-1}^{(k)}$ is defined in Appendix~\ref{app:common}. Averaging over workers gives
\[
\bar{M}_t = (1-\beta)(\bar{M}_{t-1} - \bar{\rho}_{t-1}) + \beta \frac1K\sum_{k\prime=1}^K\nabla f^{(k\prime)}(W_t^{(k\prime)},\xi_t^{(k\prime)}),
\]
\begin{align}
&\bar{M}_t - M_t^{(k)}
=
	(1-\beta)(\bar{M}_{t-1} - M_{t-1}^{(k)}) + \beta(\frac1K\sum_{k\prime=1}^K\nabla f^{(k\prime)}(W_t^{(k\prime)},\xi_t^{(k\prime)})\notag\\
&\quad - \nabla f^{(k)}(W_t^{(k)},\xi_t^{(k)})) - (1-\beta)(\bar{\rho}_{t-1} - \rho_{t-1}^{(k)}) =
	\sum_{i=\lfloor t/\tau\rfloor\tau+1}^{t} (1-\beta)^{t-i} \, \beta(\frac1K\sum_{k\prime=1}^K\nabla f^{(k\prime)}(W_i^{(k\prime)},\xi_i^{(k\prime)})\notag\\
&\quad - \nabla f^{(k)}(W_i^{(k)},\xi_i^{(k)}))
   - \sum_{i=\lfloor t/\tau\rfloor\tau+1}^{t} (1-\beta)^{t-i} \, (1-\beta)(\bar{\rho}_{i-1} - \rho_{i-1}^{(k)}),
\label{ns-style-base-eq:app-nonvr-momentum-unrolled}
\end{align}
where the second equality uses $\bar M_s=M_s^{(k)}$.

By the triangle inequality,
\begin{align}
&\frac{1}{K}\sum_{k=1}^K \mathbb{E}[\|\frac1K\sum_{k\prime=1}^K\nabla f^{(k\prime)}(W_t^{(k\prime)},\xi_t^{(k\prime)}) - \nabla f^{(k)}(W_t^{(k)},\xi_t^{(k)})\|_F]\notag\\
&\overset{(\mathrm{i})}{\le}
	\frac{1}{K}\sum_{k=1}^K \mathbb{E}\left\|\frac{1}{K}\sum_{k'=1}^K \nabla f^{(k')}(W_t^{(k')},\xi_t^{(k')}) - \frac{1}{K}\sum_{k'=1}^K \nabla f^{(k')}(W_t^{(k')})\right\|_F\notag\\
&\quad
	+ \frac{1}{K}\sum_{k=1}^K \mathbb{E}\left\|\frac{1}{K}\sum_{k'=1}^K \nabla f^{(k')}(W_t^{(k')}) - \frac{1}{K}\sum_{k'=1}^K \nabla f^{(k')}(\bar{W}_t)\right\|_F\notag\\
&\quad
	+ \frac{1}{K}\sum_{k=1}^K \mathbb{E}\left\|\frac{1}{K}\sum_{k'=1}^K \nabla f^{(k')}(\bar{W}_t) - \nabla f^{(k)}(\bar{W}_t)\right\|_F + \frac{1}{K}\sum_{k=1}^K \mathbb{E}\left\|\nabla f^{(k)}(\bar{W}_t) - \nabla f^{(k)}(W_t^{(k)})\right\|_F\notag\\
&\quad
	+ \frac{1}{K}\sum_{k=1}^K \mathbb{E}\left\|\nabla f^{(k)}(W_t^{(k)}) - \nabla f^{(k)}(W_t^{(k)},\xi_t^{(k)})\right\|_F \overset{(\mathrm{ii})}{\le}
	2\sigma
	+ 2L \cdot \frac{1}{K}\sum_{k=1}^K \mathbb{E}\|\bar{W}_t - W_t^{(k)}\|_F + \delta\notag\\
&\overset{(\mathrm{iii})}{\le}
	4b\eta\tau L\sqrt{r} + 2\sigma + \delta ,
\label{ns-style-base-eq:app-nonvr-grad-diff}
\end{align}
Here (i) uses the triangle inequality, (ii) uses Assumptions~\ref*{asp:smooth}--\ref*{asp:heterogeneity}, and (iii) uses Lemma~\ref{lem:ns-descent}.

By~\eqref{ns-style-base-eq:app-nonvr-grad-diff},
\begin{align}
&\frac{1}{K}\sum_{k=1}^{K}\mathbb{E}\Big\|\sum_{i=\lfloor t/\tau\rfloor\tau+1}^{t} (1-\beta)^{t-i} \, \beta(\frac1K\sum_{k\prime=1}^K\nabla f^{(k\prime)}(W_i^{(k\prime)},\xi_i^{(k\prime)})\notag\\
&\quad - \nabla f^{(k)}(W_i^{(k)},\xi_i^{(k)}))\Big\|_F
\le
	\beta\sum_{i=\lfloor t/\tau\rfloor\tau+1}^{t} (1-\beta)^{t-i} \, \frac{1}{K}\sum_{k=1}^{K}\mathbb{E}\|\frac1K\sum_{k\prime=1}^K\nabla f^{(k\prime)}(W_i^{(k\prime)},\xi_i^{(k\prime)})\notag\\
&\quad - \nabla f^{(k)}(W_i^{(k)},\xi_i^{(k)})\|_F \le
	\beta(4b\eta\tau L\sqrt{r} + 2\sigma + \delta)\sum_{j=0}^{(t-\lfloor t/\tau\rfloor\tau)-1} (1-\beta)^j\notag\\
&=
	(4b\eta\tau L\sqrt{r} + 2\sigma + \delta)\bigl(1 - (1-\beta)^{(t-\lfloor t/\tau\rfloor\tau)}\bigr).
\label{ns-style-base-eq:app-nonvr-term-I}
\end{align}

By Lemma~\ref{lem:rsvd},
\begin{equation}\label{ns-style-base-eq:app-nonvr-rsvd-bound}
\mathbb{E}\|\rho_t^{(k)}\|_F \le \gamma_2 \cdot \mathbb{E}\|M_t^{(k)}\|_F,
\qquad
\gamma_2 = \sqrt{1 + \frac{\hat{r}_2}{s_2-1}} \cdot \theta_2,\,\, \theta_2 \in (0,1),
\end{equation}
Expectations include the momentum and fresh sketch randomness, with $\gamma_2$ as in~\eqref{eq:rsvd-precisions}. For $N_t^k$, use~\eqref{eq:rsvd-gamma1}.

Thus,
\begin{align}
&\frac{1}{K}\sum_{k=1}^{K}\mathbb{E}\Bigl\|(1-\beta)\sum_{i=\lfloor t/\tau\rfloor\tau+1}^{t} (1-\beta)^{t-i} (\bar{\rho}_{i-1} - \rho_{i-1}^{(k)})\Bigr\|_F\notag\\
&\qquad \le (1-\beta)\sum_{i=\lfloor t/\tau\rfloor\tau+1}^{t}(1-\beta)^{t-i}\cdot\frac{1}{K}\sum_{k=1}^{K} \mathbb{E}\bigl\|\bar{\rho}_{i-1} - \rho_{i-1}^{(k)}\bigr\|_F\notag\\
&\qquad \le 2\gamma_2(1-\beta)\sum_{i=\lfloor t/\tau\rfloor\tau+1}^{t}(1-\beta)^{t-i}\cdot\frac{1}{K}\sum_{k'=1}^{K} \mathbb{E}\|M_{i-1}^{(k')}\|_F .
\label{ns-style-base-eq:app-nonvr-term-II}
\end{align}

Combining~\eqref{ns-style-base-eq:app-nonvr-term-I} and~\eqref{ns-style-base-eq:app-nonvr-term-II},
\begin{align}
&\frac{1}{K}\sum_{k=1}^{K} \mathbb{E}\|\bar{M}_t - M_t^{(k)}\|_F
\le
	\frac{1}{K}\sum_{k=1}^{K}\mathbb{E}\Big\|\sum_{i=\lfloor t/\tau\rfloor\tau+1}^{t} (1-\beta)^{t-i} \, \beta(\frac1K\sum_{k\prime=1}^K\nabla f^{(k\prime)}(W_i^{(k\prime)},\xi_i^{(k\prime)})\notag\\
&\quad - \nabla f^{(k)}(W_i^{(k)},\xi_i^{(k)}))\Big\|_F + \frac{1}{K}\sum_{k=1}^{K}\mathbb{E}\Bigl\|(1-\beta)\sum_{i=\lfloor t/\tau\rfloor\tau+1}^{t} (1-\beta)^{t-i} (\bar{\rho}_{i-1} - \rho_{i-1}^{(k)})\Bigr\|_F\notag\\
&\le
	(4b\eta\tau L\sqrt{r} + 2\sigma + \delta)\bigl(1 - (1-\beta)^{(t-\lfloor t/\tau\rfloor\tau)}\bigr) + 2\gamma_2(1-\beta)\sum_{i=\lfloor t/\tau\rfloor\tau+1}^{t}(1-\beta)^{t-i}\cdot\frac{1}{K}\sum_{k=1}^{K} \mathbb{E}\|M_{i-1}^{(k)}\|_F .
\label{ns-style-base-eq:app-nonvr-momentum-final}
\end{align}
Averaging over $t$ gives
\begin{align*}
&\frac1{KT}\sum_{t=0}^{T-1}\sum_{k=1}^K\E\normF{\bar M_t-M_t^{k,+}} \le[4Lb\eta\tau\sqrt r+2\sigma+\delta]\beta\tau
+\frac{2(1-\beta)\gamma_2}{\beta KT}\sum_{t=0}^{T-1}\sum_{k=1}^K\E\normF{M_t^{k,+}}.
\end{align*}
Here
\[
1-(1-\beta)^{t-\lfloor t/\tau\rfloor\tau}\le\beta\tau,
\qquad\sum_{t=i}^{T-1}(1-\beta)^{t-i}\le\frac1\beta.
\]
\end{proof}

\begin{lemma}[Averaged momentum estimation error]\label{lem:ns-base-error}
Under the conditions of Lemma~\ref{lem:ns-base-disagreement}, we have
\begin{align}
&\frac1T\sum_{t=0}^{T-1}\E\normF{\frac1K\sum_k\nabla f^{(k)}(W_{t}^{k,+})-\bar M_{t}^{+}} \le\frac\sigma{\beta T}+\frac{3Lb\eta\sqrt r}{\beta}+\sigma\sqrt{\frac\beta K} +\frac{(1-\beta)\gamma_2+\gamma_1}{\beta}\frac1{KT}\sum_{t=0}^{T-1}\sum_{k=1}^K\E\normF{M_t^{k,+}}\notag\\
&\quad+\gamma_1\frac1T\sum_{t=0}^{T-1}\E\normF{\nabla F(\bar W_t)} +\frac{\gamma_1}{\beta}\left(5Lb\eta\sqrt r+\frac{\beta(\delta+\sigma)}\tau+\frac{\sqrt{2L\Delta}+\delta+\sigma}T\right).
\label{eq:ns-V-base}
\end{align}

\end{lemma}

\begin{proof}
By Algorithm~\ref*{alg:fedlimuon},
\begin{align*}
&\frac1K\sum_k\nabla f^{(k)}(W_i^{k,-})-\bar M_i^- =\frac1K\sum_k\bigl[\nabla f^{(k)}(W_i^{k,-})-(1-\beta)C_2(M_{i-1}^{k,+})
-\beta\nabla f^{(k)}(W_i^{k,-},\xi_i^k)\bigr]\\
&=(1-\beta)\left(\frac1K\sum_k\nabla f^{(k)}(W_{i-1}^{k,+})-\bar M_{i-1}^+\right)
+(1-\beta)\bar\rho_{i-1} +\frac\beta K\sum_k\bigl[\nabla f^{(k)}(W_i^{k,-})-\nabla f^{(k)}(W_i^{k,-},\xi_i^k)\bigr]\\
&\quad+\frac{1-\beta}K\sum_k\bigl[\nabla f^{(k)}(W_i^{k,-})-\nabla f^{(k)}(W_{i-1}^{k,+})\bigr].
\end{align*}
For $i\in\mathcal S$, \eqref{eq:sync-overwrite} gives
\begin{align}
&\frac1K\sum_k\nabla f^{(k)}(W_i^{k,+})-\bar M_i^+ =\bigl(\frac1K\sum_k\nabla f^{(k)}(W_i^{k,-})-\bar M_i^-\bigr)
+\bigl(\nabla F(\bar W_{i})-\frac1K\sum_k \nabla f^{(k)}(W_{i}^{k,-})\bigr)\notag\\
&\quad+\bigl(\bar M_{i}^- -\frac1K\sum_k C_2(M_{i}^{k,-})\bigr) +\bigl(\frac1K\sum_k C_2(M_{i}^{k,-})-C_1\!\left(\frac1K\sum_k C_2(M_{i}^{k,-})\right)\bigr).
\label{ns-style-base-eq:nonvr-sync-transition}
\end{align}
At initialization, $\nabla F(W_0)-K^{-1}\sum_k\nabla f^{(k)}(W_0)=0$. Expanding the recursion, we obtain
\begin{align}
&\bigl(\frac1K\sum_k \nabla f^{(k)}(W_{t}^{k,+})-\bar M_t\bigr)={}(1-\beta)^{t}\bigl(\nabla F(W_0)-\bar M_0^-\bigr) +(1-\beta)\sum_{i=1}^t(1-\beta)^{t-i}\bar\rho_{i-1}\notag\\
&\quad +\beta\sum_{i=1}^t(1-\beta)^{t-i}\frac1K\sum_k\bigl[\nabla f^{(k)}(W_{i}^{k,-})-\nabla f^{(k)}(W_{i}^{k,-},\xi_i^{k})\bigr]
\notag\\
&\quad +(1-\beta)\sum_{i=1}^t(1-\beta)^{t-i}\frac1K\sum_k\bigl[\nabla f^{(k)}(W_{i}^{k,-})-\nabla f^{(k)}(W_{i-1}^{k,+})\bigr]\notag\\
&\quad +\sum_{j\tau\le t}(1-\beta)^{t-j\tau}\bigl(\bar M_{j\tau}^- -\frac1K\sum_k C_2(M_{j\tau}^{k,-})\bigr)
\notag\\
&\quad +\sum_{j\tau\le t}(1-\beta)^{t-j\tau}\bigl(\frac1K\sum_k C_2(M_{j\tau}^{k,-})-C_1\!\left(\frac1K\sum_k C_2(M_{j\tau}^{k,-})\right)\bigr)\notag\\
&\quad +\sum_{j\tau\le t}(1-\beta)^{t-j\tau}\bigl(\nabla F(\bar W_{j\tau})-\frac1K\sum_k \nabla f^{(k)}(W_{j\tau}^{k,-})\bigr).
\label{ns-style-base-eq:app-nonvr-gap-expansion}
\end{align}
Including the initial upload and downlink, the triangle inequality gives
\begin{align*}
&\E\left\|\frac1K\sum_k\nabla f^{(k)}(W_t^{k,+})-\bar M_t\right\|_F
\le T_0(t)+T_1(t)+T_2(t)+T_3(t)+T_4(t),\\
&T_0(t)=(1-\beta)^t\E\|\nabla F(W_0)-\bar M_0^-\|_F,\\
&T_1(t)=(1-\beta)\sum_{i=1}^t(1-\beta)^{t-i}\E\|\bar\rho_{i-1}\|_F,\\
&T_2(t)=\beta\E\left\|\sum_{i=1}^t(1-\beta)^{t-i}\frac1K\sum_k
\bigl[\nabla f^{(k)}(W_i^{k,-})-\nabla f^{(k)}(W_i^{k,-},\xi_i^k)\bigr]\right\|_F,\\
&T_3(t)=(1-\beta)\sum_{i=1}^t(1-\beta)^{t-i}\E\left\|
\frac1K\sum_k\bigl[\nabla f^{(k)}(W_i^{k,-})-\nabla f^{(k)}(W_{i-1}^{k,+})\bigr]\right\|_F,\\
&T_4(t)=\E\left\|\sum_{j\tau\le t}(1-\beta)^{t-j\tau}
\begin{aligned}[t]
\Bigl[&\bar M_{j\tau}^--C_1\!\left(\frac1K\sum_k C_2(M_{j\tau}^{k,-})\right)\\
&+\nabla F(\bar W_{j\tau})-\frac1K\sum_k\nabla f^{(k)}(W_{j\tau}^{k,-})\Bigr]
\end{aligned}\right\|_F.
\end{align*}
By Jensen's inequality and Assumption~\ref*{asp:variance},
\[
\E\normF{\nabla F(W_0)-\bar M_0^-}
\le\frac1K\sum_k\bigl(\E\normF{\nabla f^{(k)}(W_0)-M_0^k}^2\bigr)^{1/2}\le\sigma.
\]
Hence
\[
\frac1T\sum_{t=0}^{T-1}T_0(t)\le\frac\sigma T\sum_{t=0}^{T-1}(1-\beta)^{t}\le\frac\sigma{\beta T}.
\]
By Lemma~\ref{lem:rsvd},
\begin{align*}
&\frac1T\sum_{t=0}^{T-1}T_1(t)
\le\frac{(1-\beta)\gamma_2}T\sum_{t=0}^{T-1}\sum_{i=1}^t(1-\beta)^{t-i}\frac1K\sum_k\E\|M_{i-1}^{k,+}\|_F\\
&=\frac{(1-\beta)\gamma_2}T\sum_{i=1}^{T-1}\left(\sum_{t=i}^{T-1}(1-\beta)^{t-i}\right)\frac1K\sum_k\E\|M_{i-1}^{k,+}\|_F\\
&\le\frac{(1-\beta)\gamma_2}{\beta}\frac1T\sum_{t=0}^{T-1}\frac1K\sum_k\E\normF{M_t^{k,+}},
\end{align*}
where the last inequality uses $\sum_{t=i}^{T-1}(1-\beta)^{t-i}\le1/\beta$.

Conditional independence across workers gives
\[
\E\left\|\frac1K\sum_k\bigl[\nabla f^{(k)}(W_i^{k,-})-\nabla f^{(k)}(W_i^{k,-},\xi_i^k)\bigr]\right\|_F^2
\le\frac{\sigma^2}{K}.
\]
Thus,
\begin{align*}
&T_2(t)\overset{\mathrm{(i)}}\le\beta\left(\E\left\|\sum_{i=1}^t(1-\beta)^{t-i}\frac1K\sum_k\bigl[\nabla f^{(k)}(W_{i}^{k,-})-\nabla f^{(k)}(W_{i}^{k,-},\xi_i^{k})\bigr]\right\|_F^2\right)^{1/2}\\
&\overset{\mathrm{(ii)}}=\beta\left(\sum_{i=1}^t(1-\beta)^{2(t-i)}\E\|\frac1K\sum_k\bigl[\nabla f^{(k)}(W_{i}^{k,-})-\nabla f^{(k)}(W_{i}^{k,-},\xi_i^{k})\bigr]\|_F^2\right)^{1/2}\\
&\le\frac{\beta\sigma}{\sqrt K}\left(\sum_{i=1}^t(1-\beta)^{2(t-i)}\right)^{1/2}\notag\\
&\le\frac\sigma{\sqrt K}\sqrt{\frac\beta{2-\beta}}
\le\frac{\sqrt\beta\sigma}{\sqrt K},
\end{align*}
where (i) follows from Jensen's inequality and (ii) follows from conditional centering and martingale orthogonality across local steps.

By Assumption~\ref*{asp:smooth} and $\|W_i^{k,-}-W_{i-1}^{k,+}\|_F\le b\eta\sqrt r$, we have
\begin{align*}
&
\E\|\frac1K\sum_k\bigl[\nabla f^{(k)}(W_{i}^{k,-})-\nabla f^{(k)}(W_{i-1}^{k,+})\bigr]\|_F\le\frac LK\sum_k\E\|W_i^{k,-}-W_{i-1}^{k,+}\|_F\le Lb\eta\sqrt r,
\\
&T_3(t)\le\frac{(1-\beta)Lb\eta\sqrt r}{\beta}.
\end{align*}
By Lemmas~\ref{lem:rsvd} and~\ref{lem:ns-descent},
\[
\E\left\|\bar M_{j\tau}^--C_1\!\left(\frac1K\sum_k C_2(M_{j\tau}^{k,-})\right)\right\|_F
\le\frac{\gamma_1}{K}\sum_k\E\normF{M_{j\tau}^{k,-}},
\]
and
\begin{align*}
&\|\nabla F(\bar W_{j\tau})-\frac1K\sum_k \nabla f^{(k)}(W_{j\tau}^{k,-})\|_F
\le\frac LK\sum_k\|\bar W_{j\tau}^--W_{j\tau}^{k,-}\|_F\notag\\
&\le2Lb\eta\tau\sqrt r\qquad(j\ge1).
\end{align*}
Using $\bigl(\nabla F(\bar W_{0})-\frac1K\sum_k \nabla f^{(k)}(W_{0}^{k,-})\bigr)=0$ and exchanging the two sums yields
\begin{align*}
&\frac1T\sum_{t=0}^{T-1}T_4(t)
\le\frac1T\sum_{j=0}^{R-1}\left(\sum_{t=j\tau}^{T-1}(1-\beta)^{t-j\tau}\right)\E\|\bar M_{j\tau}^- -C_1\!\left(\frac1K\sum_k C_2(M_{j\tau}^{k,-})\right)\|_F\\
&\quad+\frac1T\sum_{j=1}^{R-1}\left(\sum_{t=j\tau}^{T-1}(1-\beta)^{t-j\tau}\right)\E\|\nabla F(\bar W_{j\tau})-\frac1K\sum_k \nabla f^{(k)}(W_{j\tau}^{k,-})\|_F\\
&\le\frac{\gamma_1}{\beta}\frac1T\sum_{j=0}^{R-1}\frac1K\sum_k\E\normF{M_{j\tau}^{k,-}}+\frac{2Lb\eta\tau\sqrt r}{\beta T}(R-1)\\
&\le\frac{\gamma_1}{\beta}(\frac1T\sum_{t=0}^{T-1}\frac1K\sum_k\E\normF{M_t^{k,+}}+\beta \frac1T\sum_{t=0}^{T-1}\E\normF{\nabla F(\bar W_t)}\notag\\
&\quad +\left(5Lb\eta\sqrt r+\frac{\beta(\delta+\sigma)}\tau+\frac{\sqrt{2L\Delta}+\delta+\sigma}T\right))+\frac{2Lb\eta\sqrt r}{\beta},
\end{align*}
where the last inequality uses Lemma~\ref{lem:ns-compression} and $R/T=1/\tau$.
Combining these estimates and using $3-\beta\le3$, we obtain the bound in Lemma~\ref{lem:ns-base-error}.
\end{proof}

\begin{theorem}[Convergence of FedLiMuon with NS]\label{thm:app-ns-base}
Under Assumptions~\ref*{asp:smooth}--\ref*{asp:heterogeneity}, \ref*{asp:ns-direction} and the conditions of Lemma~\ref{lem:rsvd}, let $\{W_t^{(k)}\}_{t=0}^T$ be generated by Algorithm~\ref*{alg:fedlimuon} with the NS update~\textup{(\ref*{eq:ns-model-update})} and the synchronization operations in Section~\ref*{sec:our_algo}.
Let $\eta_t=\eta>0$, $\beta_t=\beta\in(0,1)$ and $T=R\tau$, where $R,\tau\in\mathbb N$. If
\begin{equation}\label{eq:app-ns-base-conditions}
\gamma_2\le\frac{a\beta}{24b\sqrt r(1-\beta)},
\qquad \gamma_1\le\frac{a\beta}{8b\sqrt r},
\end{equation}
then
\begin{align}
&\frac1T\sum_{t=0}^{T-1}\E\normF{\nabla F(\bar W_t)}
\le\frac1{a-4b\sqrt r\gamma_1}
\Biggl[\frac{2\Delta}{\eta T} +\eta b^2rL
\left(1+8\tau+16\beta\tau^2+\frac{12}{\beta}\right)\notag\\
&\quad+4b\sqrt r\left(\frac\sigma{\beta T}
+\sigma\sqrt{\frac\beta K}+\beta\tau(2\sigma+\delta)\right) +\frac{4b\sqrt r\gamma_1}{\beta}
\left(5Lb\eta\sqrt r+\frac{\beta(\delta+\sigma)}\tau
+\frac{\sqrt{2L\Delta}+\delta+\sigma}T\right)\Biggr],
\label{eq:app-ns-base-bound}
\end{align}
where $\Delta=F(W_0)-F^*$, $r=\min(m,n)$ and $a-4b\sqrt r\gamma_1\ge a/2$.
\end{theorem}

\begin{proof}[Proof of Theorem~\ref{thm:app-ns-base}]
By Lemmas~\ref{lem:ns-descent}, \ref{lem:ns-base-disagreement} and~\ref{lem:ns-base-error},
\begin{align*}
&a\frac1T\sum_{t=0}^{T-1}\E\normF{\nabla F(\bar W_t)} \le\frac{2\Delta}{\eta T}+\eta b^2rL+8\eta b^2\tau rL +4b\sqrt r\Biggl\{
[4b\eta\tau L\sqrt r+2\sigma+\delta]\beta\tau\\
&\qquad+\frac{2(1-\beta)\gamma_2}{\beta}\frac1{KT}\sum_{t=0}^{T-1}\sum_{k=1}^K\E\normF{M_t^{k,+}}\Biggr\} +4b\sqrt r\Biggl\{\frac\sigma{\beta T}+\frac{3Lb\eta\sqrt r}{\beta}+\sigma\sqrt{\frac\beta K}\\
&\qquad+\frac{(1-\beta)\gamma_2+\gamma_1}{\beta}\frac1{KT}\sum_{t=0}^{T-1}\sum_{k=1}^K\E\normF{M_t^{k,+}} +\gamma_1\frac1T\sum_{t=0}^{T-1}\E\normF{\nabla F(\bar W_t)}\\
&\qquad+\frac{\gamma_1}{\beta}\left(5Lb\eta\sqrt r+\frac{\beta(\delta+\sigma)}\tau+\frac{\sqrt{2L\Delta}+\delta+\sigma}T\right)\Biggr\} -a\frac1{KT}\sum_{t=0}^{T-1}\sum_{k=1}^K\E\normF{M_t^{k,+}}.
\end{align*}
Collecting terms gives
\begin{align}
&(a-4b\sqrt r\gamma_1)\frac1T\sum_{t=0}^{T-1}\E\normF{\nabla F(\bar W_t)} \le\frac{2\Delta}{\eta T}+\eta b^2rL
+8\eta b^2\tau rL+16\beta\eta b^2\tau^2rL\notag\\
&\quad+8\beta\tau b\sqrt r\sigma+4\beta\tau b\sqrt r\delta
+\frac{4b\sqrt r\sigma}{\beta T}
+\frac{12\eta b^2rL}{\beta} +4b\sqrt r\sigma\sqrt{\frac\beta K}\notag\\
&\quad+\frac{4b\sqrt r\gamma_1}{\beta}
\left[5L\eta b\sqrt r+\frac{\beta(\delta+\sigma)}\tau
+\frac{\sqrt{2L\Delta}+\delta+\sigma}T\right] +\left(\frac{12b\sqrt r(1-\beta)\gamma_2}{\beta}
+\frac{4b\sqrt r\gamma_1}{\beta}-a\right)\notag\\
&\qquad\times\frac1{KT}\sum_{t=0}^{T-1}\sum_{k=1}^K\E\normF{M_t^{k,+}}.
\label{eq:ns-base-absorption}
\end{align}

By~\eqref{eq:app-ns-base-conditions},
\[
\frac{12b\sqrt r(1-\beta)\gamma_2}{\beta}\le\frac{a}2,
\qquad \frac{4b\sqrt r\gamma_1}{\beta}\le\frac{a}2.
\]
Hence
\begin{align*}
&\frac{12b\sqrt r(1-\beta)\gamma_2}{\beta}
+\frac{4b\sqrt r\gamma_1}{\beta}-a \le\frac{a}{2}+\frac{a}{2}-a=0,
\end{align*}
and
\[
a-4b\sqrt r\gamma_1
\ge a(1-\beta/2)\ge a/2>0.
\]
Dividing~\eqref{eq:ns-base-absorption} by the positive coefficient yields~\eqref{eq:app-ns-base-bound}.
\end{proof}

For $\eta=K^{1/4}T^{-3/4}$, $\beta=K^{1/2}T^{-1/2}$ and $\tau=\lfloor T^{1/4}K^{-3/4}\rfloor$, take an integer horizon divisible by $\tau$. Sufficient conditions are
\begin{equation}\label{eq:ns-base-horizon}
\begin{gathered}
T\ge K^3,\qquad T>K,\\
T\le\min\left\{
\frac{K(a+24b\sqrt r\gamma_2)^2}{576b^2r\gamma_2^2},
\frac{Ka^2}{64b^2r\gamma_1^2}\right\}.
\end{gathered}
\end{equation}
The lower bounds ensure $\tau\ge1$ and $\beta<1$, while the upper bounds follow by substituting the chosen $\beta$ into the compression conditions in~\eqref{eq:app-ns-base-conditions}. A zero compression coefficient removes its corresponding upper bound. Select a nonempty interval containing an admissible integer horizon divisible by $\tau$.

For $T\ge K^3$,
\[
\frac12T^{1/4}K^{-3/4}\le\lfloor T^{1/4}K^{-3/4}\rfloor=\tau\le T^{1/4}K^{-3/4}.
\]
Substituting the schedules gives
\begin{align}
\frac1{\eta T}+\beta\tau+\frac\eta\beta+\sqrt{\frac\beta K}
&=\mathcal O((KT)^{-1/4}),\notag\\
\eta+\eta\tau+\beta\eta\tau^2+\frac1{\beta T}
&=\mathcal O\bigl(K^{1/4}T^{-3/4}+(KT)^{-1/2}+(KT)^{-3/4}\bigr)\notag\\
&=\mathcal O((KT)^{-1/4}),
\label{eq:ns-base-schedule-terms}
\end{align}
where the last equality uses $T\ge K^3$.
By~\eqref{eq:app-ns-base-conditions},
\[
\frac{4b\sqrt r\gamma_1}{\beta}\le\frac a2,
\qquad a,b\text{ are fixed}.
\]
Thus,
\begin{align*}
&\frac{4b\sqrt r\gamma_1}{\beta}
\left(5Lb\eta\sqrt r+\frac{\beta(\delta+\sigma)}\tau
+\frac{\sqrt{2L\Delta}+\delta+\sigma}T\right) =\mathcal O\left(\eta+\frac\beta\tau+\frac1T\right)
=\mathcal O((KT)^{-1/4}),
\end{align*}
where $\beta/\tau\le2K^{5/4}T^{-3/4}$ is controlled by $T\ge K^3$.
Substituting these estimates into~\eqref{eq:app-ns-base-bound} and using
$a-4b\sqrt r\gamma_1\ge a/2$, we obtain
\[
\frac1T\sum_{t=0}^{T-1}\E\normF{\nabla F(\bar W_t)}
\le\mathcal O((KT)^{-1/4}).
\]
The hidden constants may depend on the fixed $a,b,L,r,\Delta,\delta,\sigma$, but not on $K,T,\varepsilon$.

For either polynomial in Lemma~\ref{lem:ns-direction}, taking $T=\Theta(1/(K\varepsilon^4))$ within~\eqref{eq:ns-base-horizon} gives the randomized-output guarantee in Appendix~\ref{app:common}.
For an admissible integer $T=R\tau$, the per-worker SFO count and synchronization count satisfy
\[
T+1=\mathcal O\!\left(\frac1{K\varepsilon^4}\right),
\qquad R=\frac T\tau=\mathcal O(\varepsilon^{-3}).
\]

\section{Convergence Analysis of \texorpdfstring{FedLiMuon$^+$}{FedLiMuon+} with Newton--Schulz}\label{app:ns-plus}

We establish Theorem~\ref{thm:app-ns-plus} through the following auxiliary lemmas, under the sampling and synchronization conventions in Appendices~\ref{app:common} and~\ref{app:ns-common}.

\begin{lemma}[Client momentum disagreement]\label{lem:ns-plus-disagreement}
Under Assumptions~\ref*{asp:smooth}--\ref*{asp:heterogeneity}, \ref*{asp:lms}, \ref*{asp:ns-direction} and the conditions of Lemma~\ref{lem:rsvd}, let the momenta be generated by FedLiMuon$^+$ with NS updates. Let $\eta>0$ and $\beta\in(0,1)$. Then
\begin{align}
&\frac1{KT}\sum_{t=0}^{T-1}\sum_{k=1}^K\E\normF{M_t^{k,+}-\bar M_t}\notag\\
&\le2\sqrt2Lb\eta\tau\sqrt r+\sigma\beta\sqrt\tau +[4b\eta\tau L\sqrt r+\delta]\frac1T\sum_{t=0}^{T-1}[1-(1-\beta)^{t-\lfloor t/\tau\rfloor\tau}] +2\gamma_2\tau\frac1{KT}\sum_{t=0}^{T-1}\sum_{k=1}^K\E\normF{M_t^{k,+}}.
\label{eq:ns-D-plus}
\end{align}
\end{lemma}

\begin{proof}
Let $s=\lfloor t/\tau\rfloor\tau$. At $t=s$, $M_s^{(k)}=\bar M_s$ and the sums below are empty. For $s<t<s+\tau$,
\begin{equation}\label{ns-style-plus-eq:app-vr-storm-recursion}
M_t^{(k)} = \nabla f^{(k)}(W_t^{(k)},\xi_t^{(k)})
+ (1-\beta)\Bigl(\hat{M}_{t-1}^{(k)} - \nabla f^{(k)}(W_{t-1}^{(k)},\xi_t^{(k)})\Bigr)
\end{equation}
Using $\bar M_s=M_s^{(k)}$ and $\beta=1-(1-\beta)$, we obtain
\begin{align}
&\bar{M}_t - M_t^{(k)}
={} \sum_{i=\lfloor t/\tau\rfloor\tau+1}^{t} (1-\beta)^{t-i}
   \Bigl[\frac{1}{K}\sum_{k'=1}^{K}\bigl(\nabla f^{(k')}(W_i^{(k')},\xi_i^{(k')})
   - \nabla f^{(k')}(W_{i-1}^{(k')},\xi_i^{(k')})\bigr)\notag\\
&\qquad - \bigl(\nabla f^{(k)}(W_i^{(k)},\xi_i^{(k)})
   - \nabla f^{(k)}(W_{i-1}^{(k)},\xi_i^{(k)})\bigr)\Bigr]
   \qquad\text{(a) drift}\notag\\
&\quad + \sum_{i=\lfloor t/\tau\rfloor\tau+1}^{t} (1-\beta)^{t-i}\beta
   \Bigl[\frac{1}{K}\sum_{k'=1}^{K}\nabla f^{(k')}(W_{i-1}^{(k')})
   - \nabla f^{(k)}(W_{i-1}^{(k)})\Bigr]
   \qquad\text{(b) contrast}\notag\\
&\quad + \sum_{i=\lfloor t/\tau\rfloor\tau+1}^{t} (1-\beta)^{t-i}\beta
   \Bigl[\frac{1}{K}\sum_{k'=1}^{K}\bigl(\nabla f^{(k')}(W_{i-1}^{(k')},\xi_i^{(k')})
   - \nabla f^{(k')}(W_{i-1}^{(k')})\bigr)\notag\\
&\qquad - \bigl(\nabla f^{(k)}(W_{i-1}^{(k)},\xi_i^{(k)})
   - \nabla f^{(k)}(W_{i-1}^{(k)})\bigr)\Bigr]
   \qquad\text{(c) noise}\notag\\
&\quad - \sum_{i=\lfloor t/\tau\rfloor\tau+1}^{t} (1-\beta)^{t-i}(1-\beta)
   \bigl(\bar{\rho}_{i-1} - \rho_{i-1}^{(k)}\bigr)
   \qquad\text{(d) RSVD} .
\label{ns-style-plus-eq:app-vr-momentum-recursion}
\end{align}
The contrast weights satisfy
\[
\sum_{i=\lfloor t/\tau\rfloor\tau+1}^{t} (1-\beta)^{t-i}\beta \,=\, 1-(1-\beta)^{(t-\lfloor t/\tau\rfloor\tau)} \,\le\, \beta (t-\lfloor t/\tau\rfloor\tau) \,\le\, \beta\tau ,
\]

\noindent For term (a),
For $s<i\le t$, let
\[
X_i^k=\nabla f^{(k)}(W_i^{k,-},\xi_i^k)-\nabla f^{(k)}(W_{i-1}^{k,+},\xi_i^k).
\]
By Assumption~\ref*{asp:lms},
\[
\E\normF{X_i^k}\le L\bigl(\E\normF{W_i^{k,-}-W_{i-1}^{k,+}}^2\bigr)^{1/2}
\le Lb\eta\sqrt r.
\]
Thus,
\begin{equation}\label{ns-style-plus-eq:app-vr-coupled-drift}
\frac1K\sum_k\E\left\|\frac1K\sum_{k'}X_i^{k'}-X_i^k\right\|_F
\le2Lb\eta\sqrt r\le2\sqrt2Lb\eta\sqrt r.
\end{equation}
Therefore,
\begin{align*}
&\frac1K\sum_k\E\left\|\sum_{i=s+1}^t(1-\beta)^{t-i}
\left(\frac1K\sum_{k'}X_i^{k'}-X_i^k\right)\right\|_F\\
&\le2\sqrt2Lb\eta\sqrt r\sum_{i=s+1}^t(1-\beta)^{t-i}\\
&\le2\sqrt2Lb\eta(t-s)\sqrt r
\le2\sqrt2Lb\eta\tau\sqrt r.
\end{align*}

\noindent For term (b),
\begin{align*}
&\frac{1}{K}\sum_{k=1}^{K}\E\Bigl\| \frac{1}{K}\sum_{k'=1}^{K}\nabla f^{(k')}(W_{i-1}^{(k')}) - \nabla f^{(k)}(W_{i-1}^{(k)})\Bigr\|_F \le
	\frac{1}{K}\sum_{k=1}^{K}\E\Bigl\|\frac{1}{K}\sum_{k'=1}^{K}\bigl(\nabla f^{(k')}(W_{i-1}^{(k')}) - \nabla f^{(k')}(\bar{W}_{i-1})\bigr)\Bigr\|_F\\
&\quad + \frac{1}{K}\sum_{k=1}^{K}\E\bigl\|\nabla F(\bar{W}_{i-1}) - \nabla f^{(k)}(\bar{W}_{i-1})\bigr\|_F + \frac{1}{K}\sum_{k=1}^{K}\E\bigl\|\nabla f^{(k)}(\bar{W}_{i-1}) - \nabla f^{(k)}(W_{i-1}^{(k)})\bigr\|_F\\
&\le
	L\frac{1}{K}\sum_{k'=1}^{K}\E\|\bar{W}_{i-1} - W_{i-1}^{(k')}\|_F + \delta
 + L\frac{1}{K}\sum_{k=1}^{K}\E\|\bar{W}_{i-1} - W_{i-1}^{(k)}\|_F\\
&\le 4b\eta\tau L\sqrt{r} + \delta,
\end{align*}
By Assumptions~\ref*{asp:smooth}, \ref*{asp:heterogeneity} and Lemma~\ref{lem:ns-descent}, the weighted term is bounded by
\begin{align*}
&\frac1K\sum_k\E\left\|\sum_{i=s+1}^t\beta(1-\beta)^{t-i}
\left(\frac1K\sum_{k'}\nabla f^{(k')}(W_{i-1}^{(k')})-\nabla f^{(k)}(W_{i-1}^{(k)})\right)\right\|_F \le\sum_{i=s+1}^t\beta(1-\beta)^{t-i}
\bigl(4b\eta\tau L\sqrt r+\delta\bigr)\\
&=\bigl[1-(1-\beta)^{t-s}\bigr]\bigl(4b\eta\tau L\sqrt r+\delta\bigr).
\end{align*}

\noindent For term (c),
\begin{align*}
&\E\Bigl\|\frac{1}{K}\sum_{k'=1}^{K}\bigl(\nabla f^{(k')}(W_{i-1}^{(k')},\xi_i^{(k')}) - \nabla f^{(k')}(W_{i-1}^{(k')})\bigr) - \bigl(\nabla f^{(k)}(W_{i-1}^{(k)},\xi_i^{(k)}) - \nabla f^{(k)}(W_{i-1}^{(k)})\bigr)\Bigr\|_F^2\\
&\qquad\le\, \frac{K-1}{K}\,\sigma^2 \,\le\, \sigma^2,
\end{align*}
The model states are determined before sampling, so the centered terms are martingale differences. Summing over the round gives
\begin{align}
&\frac{1}{K}\sum_{k=1}^{K} \E\Bigl\|\sum_{i=\lfloor t/\tau\rfloor\tau+1}^{t} (1-\beta)^{t-i}\beta
   \Bigl[\frac{1}{K}\sum_{k'=1}^{K}\bigl(\nabla f^{(k')}(W_{i-1}^{(k')},\xi_i^{(k')}) - \nabla f^{(k')}(W_{i-1}^{(k')})\bigr)\notag\\
&\qquad\qquad - \bigl(\nabla f^{(k)}(W_{i-1}^{(k)},\xi_i^{(k)}) - \nabla f^{(k)}(W_{i-1}^{(k)})\bigr)\Bigr]\Bigr\|_F \overset{(\mathrm{i})}{\le}
	\sqrt{\sigma^2\sum_{i=\lfloor t/\tau\rfloor\tau+1}^{t}(1-\beta)^{2(t-i)}\beta^2}
\,\notag\\
&\overset{(\mathrm{ii})}{\le}\,
	\sqrt{\sigma^2\beta^2\,(t-\lfloor t/\tau\rfloor\tau)}
\,\notag\\
&=\,
	\sigma\beta\sqrt{(t-\lfloor t/\tau\rfloor\tau)} ,
\label{ns-style-plus-eq:app-vr-batch-variance}
\end{align}
Here (i) uses Cauchy--Schwarz, conditional independence across workers and martingale orthogonality, and (ii) uses $(1-\beta)^{2(t-i)}\le1$.

\noindent For term (d),
\begin{align*}
&\frac{1}{K}\sum_{k=1}^{K} \E\Bigl\|\sum_{i=\lfloor t/\tau\rfloor\tau+1}^{t} (1-\beta)^{t-i}(1-\beta)\bigl(\bar{\rho}_{i-1} - \rho_{i-1}^{(k)}\bigr)\Bigr\|_F \le
	\sum_{i=\lfloor t/\tau\rfloor\tau+1}^{t} (1-\beta)^{t-i}\cdot\frac{1}{K}\sum_{k=1}^{K}\E\bigl\|\bar{\rho}_{i-1} - \rho_{i-1}^{(k)}\bigr\|_F\\
&\quad\le
	2\gamma_2 \sum_{i=\lfloor t/\tau\rfloor\tau+1}^{t} (1-\beta)^{t-i}\cdot\frac{1}{K}\sum_{k'=1}^{K}\E\|M_{i-1}^{(k')}\|_F ,
\end{align*}
Here $1-\beta\le1$ and Lemma~\ref{lem:rsvd} gives
\[
\frac1K\sum_k\E\normF{\bar\rho_{i-1}-\rho_{i-1}^{(k)}}
\le\frac2K\sum_k\E\normF{\rho_{i-1}^{(k)}}
\le\frac{2\gamma_2}{K}\sum_k\E\normF{M_{i-1}^{(k)}}.
\]

Combining the four estimates and averaging over $t$, we obtain
\begin{align}
&\frac{1}{T}\sum_{t=0}^{T-1} \frac{1}{K}\sum_{k=1}^{K} \E\|\bar{M}_t - M_t^{(k)}\|_F \le
	\frac{1}{T}\sum_{t=0}^{T-1}\Bigl[\,
	\underbrace{2\sqrt2\,Lb\eta\tau\sqrt{r}}_{\text{(a) drift}} + \underbrace{\bigl[1-(1-\beta)^{t-\lfloor t/\tau\rfloor\tau}\bigr]\bigl(4b\eta\tau L\sqrt{r} + \delta\bigr)}_{\text{(b) contrast}}\notag\\
&\quad + \underbrace{\sigma\beta\sqrt{(t-\lfloor t/\tau\rfloor\tau)}}_{\text{(c) noise}} + \underbrace{2\gamma_2\sum_{i=\lfloor t/\tau\rfloor\tau+1}^{t} (1-\beta)^{t-i}\cdot\frac{1}{K}\sum_{k'=1}^{K}\E\|M_{i-1}^{(k')}\|_F}_{\text{(d) RSVD}}
	\,\Bigr]\notag\\
&\le
	2\sqrt2\,Lb\eta\tau\sqrt{r}
 + 4b\eta\tau L\sqrt{r}\,\left(\frac1T\sum_{t=0}^{T-1}[1-(1-\beta)^{t-\lfloor t/\tau\rfloor\tau}]\right) + \delta\,\left(\frac1T\sum_{t=0}^{T-1}[1-(1-\beta)^{t-\lfloor t/\tau\rfloor\tau}]\right)\notag\\
&\quad + \sigma\beta\cdot\frac{1}{T}\sum_{t=0}^{T-1}\sqrt{(t-\lfloor t/\tau\rfloor\tau)}
 + 2\gamma_2\,\frac{1}{T}\sum_{t=0}^{T-1}\sum_{i=\lfloor t/\tau\rfloor\tau+1}^{t} (1-\beta)^{t-i}\cdot\frac{1}{K}\sum_{k'=1}^{K}\E\|M_{i-1}^{(k')}\|_F\notag\\
&\le
	2\sqrt2\,Lb\eta\tau\sqrt{r} + 4b\eta\tau L\sqrt{r}\,\left(\frac1T\sum_{t=0}^{T-1}[1-(1-\beta)^{t-\lfloor t/\tau\rfloor\tau}]\right) + \delta\,\left(\frac1T\sum_{t=0}^{T-1}[1-(1-\beta)^{t-\lfloor t/\tau\rfloor\tau}]\right)\notag\\
&\quad + \sigma\beta\sqrt{\tau}
 + 2\gamma_2 \tau \cdot\frac{1}{T}\sum_{t=0}^{T-1} \frac{1}{K}\sum_{k=1}^{K} \E\|M_t^{(k)}\|_F ,
\label{ns-style-plus-eq:app-vr-momentum-final}
\end{align}
Since $0\le t-\lfloor t/\tau\rfloor\tau\le\tau-1$ for every $t$, we have
\begin{align*}
\frac1T\sum_{t=0}^{T-1}\bigl[1-(1-\beta)^{t-\lfloor t/\tau\rfloor\tau}\bigr]&\le\beta\tau,\\
\frac1T\sum_{t=0}^{T-1}\sqrt{t-\lfloor t/\tau\rfloor\tau}&\le\sqrt\tau,\\
\sum_{t=i}^{\min\{T-1,(\lfloor i/\tau\rfloor+1)\tau-1\}}(1-\beta)^{t-i}&\le\tau.
\end{align*}
\end{proof}

\begin{lemma}[Averaged momentum estimation error]\label{lem:ns-plus-error}
Under the conditions of Lemma~\ref{lem:ns-plus-disagreement}, let $B=\tau$. Then
\begin{align}
&\frac1T\sum_{t=0}^{T-1}\E\normF{\frac1K\sum_k\nabla f^{(k)}(W_{t}^{k,+})-\bar M_{t}^{+}} \le\frac\sigma{\beta T\sqrt K}+\frac\sigma{\sqrt K}\sqrt{\frac\beta{2-\beta}}+\frac{3Lb\eta}{\sqrt K}\sqrt{\frac r{\beta(2-\beta)}}\notag\\
&\quad+\frac{(1-\beta)\gamma_2+\gamma_1}{\beta}\frac1{KT}\sum_{t=0}^{T-1}\sum_{k=1}^K\E\normF{M_t^{k,+}} +\gamma_1\frac1T\sum_{t=0}^{T-1}\E\normF{\nabla F(\bar W_t)}\notag\\
&\quad+\frac{\gamma_1}{\beta}\left(5Lb\eta\sqrt r+\frac{\beta(\delta+\sigma)}\tau+\frac{\sqrt{2L\Delta}+\delta+\sigma}T\right).
\label{eq:ns-V-plus}
\end{align}

\end{lemma}

\begin{proof}
By the paired local update, averaging over workers gives
\begin{align*}
&\frac1K\sum_k\nabla f^{(k)}(W_i^{k,-})-\bar M_i^- =(1-\beta)\left(\frac1K\sum_k\nabla f^{(k)}(W_{i-1}^{k,+})-\bar M_{i-1}^+\right)
+(1-\beta)\bar\rho_{i-1}\\
&\quad+\frac\beta K\sum_k\bigl[\nabla f^{(k)}(W_i^{k,-})-\nabla f^{(k)}(W_i^{k,-},\xi_i^k)\bigr] -\frac{1-\beta}K\sum_k\Bigl[\nabla f^{(k)}(W_i^{k,-},\xi_i^k)
-\nabla f^{(k)}(W_{i-1}^{k,+},\xi_i^k)\\
&\hspace{43mm}-\nabla f^{(k)}(W_i^{k,-})+\nabla f^{(k)}(W_{i-1}^{k,+})\Bigr].
\end{align*}
Let
\begin{align*}
\delta_i^k&=\nabla f^{(k)}(W_i^{k,-})-\nabla f^{(k)}(W_i^{k,-},\xi_i^k),\\
Z_i^k&=\nabla f^{(k)}(W_i^{k,-},\xi_i^k)-\nabla f^{(k)}(W_{i-1}^{k,+},\xi_i^k) -\nabla f^{(k)}(W_i^{k,-})+\nabla f^{(k)}(W_{i-1}^{k,+}).
\end{align*}
The endpoints precede sampling, as specified in Appendix~\ref{app:common}.
At a communication step $i\in\mathcal S\setminus\{0\}$, let
\[
\chi_i=\frac1K\sum_{k=1}^{K}D_i^k-\nabla F(\bar W_i^-)
+\frac1K\sum_{k=1}^{K}\nabla f^{(k)}(W_i^{k,-}).
\]
By the unbiasedness of the paired gradients, $\E[\chi_i\mid\mathcal F_i^-]=0$, where $\mathcal F_i^-$ is the history immediately before drawing the auxiliary batch. By $\bar N_i=\bar M_i^-+K^{-1}\sum_kD_i^k$ and~\eqref{eq:sync-overwrite}, we have
\begin{align}
&\frac1K\sum_k\nabla f^{(k)}(W_i^{k,+})-\bar M_i^+ =\frac1K\sum_k\nabla f^{(k)}(W_i^{k,-})-\bar M_i^-
+\nabla F(\bar W_i^-)-\frac1K\sum_k\nabla f^{(k)}(W_i^{k,-})\notag\\
&\quad-\frac1K\sum_kD_i^k+\mathcal E_{2,i}+\mathcal E_{1,i} =\frac1K\sum_k\nabla f^{(k)}(W_i^{k,-})-\bar M_i^-
-\chi_i+\mathcal E_{2,i}+\mathcal E_{1,i}.
\label{ns-style-plus-eq:vr-sync-transition}
\end{align}
Set $\chi_0=0$. Expanding the recursion, including the initial compression residuals, gives
\begin{align}
&\frac1K\sum_k\nabla f^{(k)}(W_{t}^{k,+})-\bar M_{t}^{+}\\
&={}(1-\beta)^{t}\bigl(\nabla F(W_0)-\bar M_0^-\bigr)+\sum_{i=1}^t(1-\beta)^{t-i+1}\bar\rho_{i-1}
\notag\\
&\quad+\sum_{i=1}^t\beta (1-\beta)^{t-i}\frac1K\sum_k[\nabla f^{(k)}(W_i^{k,-})-\nabla f^{(k)}(W_i^{k,-},\xi_i^k)]\notag\\
&\quad -\sum_{i=1}^t(1-\beta)^{t-i+1}\frac1K\sum_k\Bigl[
\nabla f^{(k)}(W_i^{k,-},\xi_i^k)-\nabla f^{(k)}(W_{i-1}^{k,+},\xi_i^k)\notag\\
&\hspace{42mm}-\nabla f^{(k)}(W_i^{k,-})+\nabla f^{(k)}(W_{i-1}^{k,+})\Bigr] +\sum_{j\tau\le t}(1-\beta)^{t-j\tau}\mathcal E_{2,j\tau}
+\sum_{j\tau\le t}(1-\beta)^{t-j\tau}\mathcal E_{1,j\tau}\notag\\
&\quad -\sum_{j\tau\le t}(1-\beta)^{t-j\tau}\chi_{j\tau}.
\label{ns-style-plus-eq:vr-gap-expansion-repaired}
\end{align}
With $\mathcal E_i=\mathcal E_{2,i}+\mathcal E_{1,i}$, the triangle inequality gives
\begin{align*}
&\E\left\|\frac1K\sum_k\nabla f^{(k)}(W_{t}^{k,+})-\bar M_{t}^{+}\right\|_F
\le\sum_{j=0}^4 T_j(t),\\
&T_0(t)=(1-\beta)^{t}\E\|\bigl(\nabla F(W_0)-\bar M_0^-\bigr)\|_F,\\
&T_1(t)=(1-\beta)\sum_{i=1}^t(1-\beta)^{t-i}\E\|\bar\rho_{i-1}\|_F,\\
&T_2(t)=\beta\E\left\|\sum_{i=1}^t(1-\beta)^{t-i}\frac1K\sum_k
\bigl[\nabla f^{(k)}(W_i^{k,-})-\nabla f^{(k)}(W_i^{k,-},\xi_i^k)\bigr]\right\|_F,\\
&T_3(t)=(1-\beta)\E\left\|\sum_{i=1}^t(1-\beta)^{t-i}\frac1K\sum_k
\begin{aligned}[t]
\Bigl[&\nabla f^{(k)}(W_i^{k,-},\xi_i^k)-\nabla f^{(k)}(W_{i-1}^{k,+},\xi_i^k)\\
&-\nabla f^{(k)}(W_i^{k,-})+\nabla f^{(k)}(W_{i-1}^{k,+})\Bigr]
\end{aligned}\right\|_F,\\
&T_4(t)=\E\left\|\sum_{j\tau\le t}(1-\beta)^{t-j\tau}(\mathcal E_{j\tau}-\chi_{j\tau})\right\|_F,
\end{align*}
By Jensen's inequality, Assumption~\ref*{asp:variance} and independence across workers,
\[
\E\|\bigl(\nabla F(W_0)-\bar M_0^-\bigr)\|_F
\le\left(\frac1{K^2}\sum_k\E\|\delta_0^k\|_F^2\right)^{1/2}
\le\frac\sigma{\sqrt K},
\qquad\frac1T\sum_{t=0}^{T-1}T_0(t)\le\frac\sigma{\beta T\sqrt K},
\]
where $\delta_0^k=\nabla f^{(k)}(W_0)-\nabla f^{(k)}(W_0,\xi_0^k)$. For the compression term, Lemma~\ref{lem:rsvd} gives
\begin{align*}
&\frac1T\sum_{t=0}^{T-1}T_1(t)
\le\frac{(1-\beta)\gamma_2}T\sum_{i=1}^{T-1}\left(\sum_{t=i}^{T-1}(1-\beta)^{t-i}\right)\frac1K\sum_k\E\|M_{i-1}^{k,+}\|_F\notag\\
&\le\frac{(1-\beta)\gamma_2}{\beta}\frac1T\sum_{t=0}^{T-1}\frac1K\sum_k\E\normF{M_t^{k,+}}.
\end{align*}
For the two stochastic terms, conditional independence across workers gives
\begin{align*}
&\E\|\bar\delta_i\|_F^2
=\frac1{K^2}\sum_k\E\|\delta_i^k\|_F^2\le\frac{\sigma^2}K,\\
&\E\|\bar Z_i\|_F^2
=\frac1{K^2}\sum_k\E\|Z_i^k\|_F^2
\le\frac{L^2}{K^2}\sum_k\E\|W_i^{k,-}-W_{i-1}^{k,+}\|_F^2\notag\\
&\le\frac{L^2\eta^2b^2r}K,
\end{align*}
where the second inequality uses $\E\|X-\E[X\mid\mathcal F]\|_F^2\le\E\|X\|_F^2$ and Assumption~\ref*{asp:lms}. Jensen's inequality and martingale orthogonality give
\begin{align*}
&T_2(t)\le\beta\left(\sum_{i=1}^t(1-\beta)^{2(t-i)}\E\|\bar\delta_i\|_F^2\right)^{1/2}\notag\\
&\le\frac\sigma{\sqrt K}\sqrt{\frac\beta{2-\beta}},\\
&T_3(t)\le (1-\beta)\left(\sum_{i=1}^t(1-\beta)^{2(t-i)}\E\|\bar Z_i\|_F^2\right)^{1/2}\notag\\
&\le\frac{Lb\eta}{\sqrt K}\sqrt{\frac r{\beta(2-\beta)}}.
\end{align*}
For the synchronization term, by the triangle inequality and Lemma~\ref{lem:rsvd},
\begin{align*}
&\frac1T\sum_{t=0}^{T-1}T_4(t)
\le\frac1T\sum_{j=0}^{R-1}\left(\sum_{t=j\tau}^{T-1}(1-\beta)^{t-j\tau}\right)\E\|\mathcal E_{j\tau}\|_F +\frac1T\sum_{t=0}^{T-1}\E\|\sum_{j=1}^{\lfloor t/\tau\rfloor}(1-\beta)^{t-j\tau}\chi_{j\tau}\|_F\\
&\le\frac{\gamma_1}{\beta}\frac1T\sum_{j=0}^{R-1}\frac1K\sum_k\E\normF{N_{j\tau}^k}+\frac1T\sum_{t=0}^{T-1}\E\|\sum_{j=1}^{\lfloor t/\tau\rfloor}(1-\beta)^{t-j\tau}\chi_{j\tau}\|_F.
\end{align*}
For the auxiliary batch, the fluctuation is
\[
\chi_i=\frac1{KB}\sum_{k=1}^K\sum_{j=1}^B
\begin{aligned}[t]
\Bigl[&\nabla f^{(k)}(\bar W_i^-,\zeta_{i,j}^k)-\nabla f^{(k)}(W_i^{k,-},\zeta_{i,j}^k)\\
&-\nabla f^{(k)}(\bar W_i^-)+\nabla f^{(k)}(W_i^{k,-})\Bigr].
\end{aligned}
\]
Conditional on $\mathcal F_i^-$, the $KB$ summands are independent and centered. By Assumption~\ref*{asp:lms},
\begin{align}
&\E[\|\chi_i\|_F^2\mid\mathcal F_i^-]\notag\\
&=\frac1{K^2B^2}\sum_{k=1}^K\sum_{j=1}^B
\E\left[\left\|\begin{aligned}
&\nabla f^{(k)}(\bar W_i^-,\zeta_{i,j}^k)-\nabla f^{(k)}(W_i^{k,-},\zeta_{i,j}^k)\\
&-\nabla f^{(k)}(\bar W_i^-)+\nabla f^{(k)}(W_i^{k,-})
\end{aligned}\right\|_F^2\,\middle|\,\mathcal F_i^-\right]\notag\\
&\le\frac1{K^2B^2}\sum_{k=1}^K\sum_{j=1}^B
\E\left[\left\|\nabla f^{(k)}(\bar W_i^-,\zeta_{i,j}^k)-\nabla f^{(k)}(W_i^{k,-},\zeta_{i,j}^k)\right\|_F^2\,\middle|\,\mathcal F_i^-\right]\notag\\
&\le\frac{L^2}{K^2B}\sum_k\|\bar W_i^--W_i^{k,-}\|_F^2\notag\\
&\le\frac{4L^2\eta^2b^2\tau^2r}{KB}\qquad(i\in\mathcal S\setminus\{0\}).
\label{ns-style-plus-eq:sync-transport-variance}
\end{align}
For $i<j$, conditional centering gives
\[
\E\inner{\chi_i}{\chi_j}
=\E\inner{\chi_i}{\E[\chi_j\mid\mathcal F_j^-]}=0.
\]
Thus,
\begin{align}
&\frac1T\sum_{t=0}^{T-1}\E\|\sum_{j=1}^{\lfloor t/\tau\rfloor}(1-\beta)^{t-j\tau}\chi_{j\tau}\|_F \overset{\mathrm{(i)}}\le\left(\frac1T\sum_{t=0}^{T-1}\E\|\sum_{j=1}^{\lfloor t/\tau\rfloor}(1-\beta)^{t-j\tau}\chi_{j\tau}\|_F^2\right)^{1/2}\notag\\
&\overset{\mathrm{(ii)}}=\left[\frac1T\sum_{j=1}^{R-1}\sum_{t=j\tau}^{T-1}
(1-\beta)^{2(t-j\tau)}\E\|\chi_{j\tau}\|_F^2\right]^{1/2}\notag\\
&\le\left[\frac{4L^2\eta^2b^2\tau^2r}{KB}\frac{R}{T\beta(2-\beta)}\right]^{1/2}\notag\\
&=\frac{2Lb\eta}{\sqrt K}\sqrt{\frac r{\beta(2-\beta)}},
\label{ns-style-plus-eq:sync-transport-column-sum}
\end{align}
where (i) follows from Jensen's inequality, (ii) follows from martingale orthogonality and exchanging the finite sums, and the last equality uses $B=\tau$ and $R/T=1/\tau$.
By Lemma~\ref{lem:ns-compression},
\begin{align*}
&\frac1T\sum_{t=0}^{T-1}T_4(t)\le\frac{\gamma_1}{\beta}(\frac1T\sum_{t=0}^{T-1}\frac1K\sum_k\E\normF{M_t^{k,+}}\notag\\
&\quad +\beta \frac1T\sum_{t=0}^{T-1}\E\normF{\nabla F(\bar W_t)}+\left(5Lb\eta\sqrt r+\frac{\beta(\delta+\sigma)}\tau+\frac{\sqrt{2L\Delta}+\delta+\sigma}T\right)) +\frac{2Lb\eta}{\sqrt K}\sqrt{\frac r{\beta(2-\beta)}}.
\end{align*}
Combining these estimates, we obtain the bound in Lemma~\ref{lem:ns-plus-error}.
\end{proof}

\begin{theorem}[Convergence of FedLiMuon$^+$ with NS]\label{thm:app-ns-plus}
Under Assumptions~\ref*{asp:smooth}--\ref*{asp:heterogeneity}, \ref*{asp:lms}, \ref*{asp:ns-direction} and the conditions of Lemma~\ref{lem:rsvd}, let $\{W_t^{(k)}\}_{t=0}^T$ be generated by Algorithm~\ref*{alg:fedlimuonplus} with the NS update~\textup{(\ref*{eq:ns-model-update})} and the synchronization operations in Section~\ref*{sec:our_algo}.
Let $\eta_t=\eta>0$, $\beta_t=\beta\in(0,1)$ and $T=R\tau$, where $R,\tau\in\mathbb N$, $\beta\tau\le1$ and $B=\tau$ in~\eqref{eq:sync-transport}. If
\begin{equation}\label{eq:app-ns-plus-conditions}
\gamma_2\le\frac{a\beta}{48b\sqrt r},
\qquad \gamma_1\le\frac{a\beta}{16b\sqrt r},
\end{equation}
then
\begin{align}
&\frac1T\sum_{t=0}^{T-1}\E\normF{\nabla F(\bar W_t)}
\le\frac1{a-4b\sqrt r\gamma_1}
\Biggl[\frac{2\Delta}{\eta T} +\eta b^2rL
\left(1+8(1+\sqrt2)\tau+16\beta\tau^2\right)\notag\\
&\quad+4b\sqrt r\left(\frac\sigma{\beta T\sqrt K}
+\frac\sigma{\sqrt K}\sqrt{\frac\beta{2-\beta}}
+\frac{3Lb\eta}{\sqrt K}\sqrt{\frac r{\beta(2-\beta)}}\right) +4b\sqrt r\sigma\beta\sqrt\tau +\frac{4b\sqrt r\delta}T
\sum_{t=0}^{T-1}\left[1-(1-\beta)^{t-\lfloor t/\tau\rfloor\tau}\right]\notag\\
&\quad+\frac{4b\sqrt r\gamma_1}{\beta}
\left(5Lb\eta\sqrt r+\frac{\beta(\delta+\sigma)}\tau
+\frac{\sqrt{2L\Delta}+\delta+\sigma}T\right)\Biggr],
\label{eq:app-ns-plus-bound}
\end{align}
where $\Delta=F(W_0)-F^*$, $r=\min(m,n)$ and $a-4b\sqrt r\gamma_1\ge3a/4$.
\end{theorem}

\begin{proof}[Proof of Theorem~\ref{thm:app-ns-plus}]
By Lemmas~\ref{lem:ns-descent}, \ref{lem:ns-plus-disagreement} and~\ref{lem:ns-plus-error} and~\eqref{eq:ns-remainders},
\begin{align*}
&a\frac1T\sum_{t=0}^{T-1}\E\normF{\nabla F(\bar W_t)} \le\frac{2\Delta}{\eta T}+\eta b^2rL+8\eta b^2\tau rL +4b\sqrt r\Biggl\{
2\sqrt2Lb\eta\tau\sqrt r+\sigma\beta\sqrt\tau\\
&\qquad+[4b\eta\tau L\sqrt r+\delta]
\frac1T\sum_{t=0}^{T-1}[1-(1-\beta)^{t-\lfloor t/\tau\rfloor\tau}] +2\gamma_2\tau\frac1{KT}\sum_{t=0}^{T-1}\sum_{k=1}^K\E\normF{M_t^{k,+}}\Biggr\}\\
&\quad+4b\sqrt r\Biggl\{\frac\sigma{\beta T\sqrt K}+\frac\sigma{\sqrt K}\sqrt{\frac\beta{2-\beta}}+\frac{3Lb\eta}{\sqrt K}\sqrt{\frac r{\beta(2-\beta)}} +\frac{(1-\beta)\gamma_2+\gamma_1}{\beta}\frac1{KT}\sum_{t=0}^{T-1}\sum_{k=1}^K\E\normF{M_t^{k,+}}\\
&\qquad+\gamma_1\frac1T\sum_{t=0}^{T-1}\E\normF{\nabla F(\bar W_t)} +\frac{\gamma_1}{\beta}\left(5Lb\eta\sqrt r+\frac{\beta(\delta+\sigma)}\tau+\frac{\sqrt{2L\Delta}+\delta+\sigma}T\right)\Biggr\} -a\frac1{KT}\sum_{t=0}^{T-1}\sum_{k=1}^K\E\normF{M_t^{k,+}}.
\end{align*}
Collecting terms gives
\begin{align}
&(a-4b\sqrt r\gamma_1)\frac1T\sum_{t=0}^{T-1}\E\normF{\nabla F(\bar W_t)} \le\frac{2\Delta}{\eta T}+\eta b^2rL
+8(1+\sqrt2)\eta b^2\tau rL+16\beta\eta b^2\tau^2rL\notag\\
&\quad+4b\sqrt r\delta \left(\frac1T\sum_{t=0}^{T-1}[1-(1-\beta)^{t-\lfloor t/\tau\rfloor\tau}]\right)+4b\sqrt r\sigma\beta\sqrt\tau\notag\\
&\quad+\frac{4b\sqrt r\gamma_1}{\beta}
\left[5L\eta b\sqrt r+\frac{\beta(\delta+\sigma)}\tau
+\frac{\sqrt{2L\Delta}+\delta+\sigma}T\right]\notag\\
&\quad+4b\sqrt r\left[\frac\sigma{\beta T\sqrt K}
+\frac\sigma{\sqrt K}\sqrt{\frac\beta{2-\beta}}
+\frac{3L\eta b}{\sqrt K}\sqrt{\frac r{\beta(2-\beta)}}\right] +\left(8b\sqrt r\gamma_2\tau
+\frac{4b\sqrt r[(1-\beta)\gamma_2+\gamma_1]}\beta-a\right)\notag\\
&\qquad\times\frac1{KT}\sum_{t=0}^{T-1}\sum_{k=1}^K\E\normF{M_t^{k,+}}.
\label{eq:ns-plus-absorption}
\end{align}

Since $\beta\tau\le1$ and $1-\beta\le1$, the positive momentum coefficient is at most
\begin{align*}
&
8b\sqrt r\gamma_2\tau
+\frac{4b\sqrt r[(1-\beta)\gamma_2+\gamma_1]}\beta \le\frac{12b\sqrt r\gamma_2+4b\sqrt r\gamma_1}\beta\\
&\le\frac{a}4+\frac{a}4=\frac{a}2.
\end{align*}
By~\eqref{eq:app-ns-plus-conditions},
\begin{align*}
&8b\sqrt r\gamma_2\tau
+\frac{4b\sqrt r[(1-\beta)\gamma_2+\gamma_1]}{\beta}-a \le\frac{a}{2}-a=-\frac{a}{2},
\end{align*}
and
\[
a-4b\sqrt r\gamma_1
\ge a(1-\beta/4)\ge3a/4>0.
\]
Dividing~\eqref{eq:ns-plus-absorption} by the positive coefficient yields~\eqref{eq:app-ns-plus-bound}.
\end{proof}

For $\eta=c_\eta K^{1/3}T^{-2/3}$, $\beta=c_\beta K^{1/3}T^{-2/3}$ and $\tau=\lfloor c_\tau T^{1/3}K^{-2/3}\rfloor$, take an integer horizon divisible by $\tau$. Sufficient conditions are
\begin{equation}\label{eq:ns-plus-horizon}
\begin{gathered}
T\ge c_\tau^{-3}K^2,\qquad T>c_\beta^{3/2}K^{1/2},\qquad
T\ge(c_\beta c_\tau)^3/K,\\
T\le\min\left\{
\left(\frac{c_\beta a K^{1/3}}{48b\sqrt r\gamma_2}\right)^{3/2},
\left(\frac{c_\beta a K^{1/3}}{16b\sqrt r\gamma_1}\right)^{3/2}
\right\}.
\end{gathered}
\end{equation}
The first three lower bounds ensure $\tau\ge1$, $\beta<1$ and $\beta\tau\le1$, respectively. The upper bounds follow by substituting the chosen $\beta$ into the compression conditions in~\eqref{eq:app-ns-plus-conditions}. A zero compression coefficient removes its corresponding upper bound. Select a nonempty interval containing an admissible integer horizon divisible by $\tau$.

For $T\ge c_\tau^{-3}K^2$,
\[
\frac{c_\tau}{2}T^{1/3}K^{-2/3}
\le\lfloor c_\tau T^{1/3}K^{-2/3}\rfloor=\tau
\le c_\tau T^{1/3}K^{-2/3}.
\]
Substituting the schedules gives
\begin{align}
&\frac1{\eta T}+\eta\tau+\beta\tau+\sqrt{\frac\beta K}+\frac\eta{\sqrt{K\beta}}
=\mathcal O((KT)^{-1/3}),\notag\\
&\eta+\beta\eta\tau^2+\beta\sqrt\tau+\frac1{\beta T\sqrt K} =\mathcal O\bigl(K^{1/3}T^{-2/3}+K^{-2/3}T^{-2/3}
+T^{-1/2}+K^{-5/6}T^{-1/3}\bigr)\notag\\
&\quad=\mathcal O((KT)^{-1/3}),
\label{eq:ns-plus-schedule-terms}
\end{align}
where the last equality uses $T\ge c_\tau^{-3}K^2$.
Also,
\[
2-\beta\ge1,\qquad
\frac1T\sum_{t=0}^{T-1}[1-(1-\beta)^{t-\lfloor t/\tau\rfloor\tau}]\le\beta\tau.
\]
By~\eqref{eq:app-ns-plus-conditions},
\[
\frac{4b\sqrt r\gamma_1}{\beta}\le\frac a4,
\qquad a,b\text{ are fixed}.
\]
Hence,
\begin{align*}
&\frac{4b\sqrt r\gamma_1}{\beta}
\left(5Lb\eta\sqrt r+\frac{\beta(\delta+\sigma)}\tau
+\frac{\sqrt{2L\Delta}+\delta+\sigma}T\right) =\mathcal O\left(\eta+\frac\beta\tau+\frac1T\right)\\
&=\mathcal O\bigl(K^{1/3}T^{-2/3}+KT^{-1}+T^{-1}\bigr)
=\mathcal O((KT)^{-1/3}).
\end{align*}
Substituting these estimates into~\eqref{eq:app-ns-plus-bound} and using
$a-4b\sqrt r\gamma_1\ge3a/4$, we obtain
\[
\frac1T\sum_{t=0}^{T-1}\E\normF{\nabla F(\bar W_t)}
\le\mathcal O((KT)^{-1/3}).
\]
The hidden constants may depend on the fixed $a,b$ and the problem and schedule constants, but not on $K,T,\varepsilon$.

For either polynomial in Lemma~\ref{lem:ns-direction}, taking $T=\Theta(1/(K\varepsilon^3))$ within~\eqref{eq:ns-plus-horizon} gives the randomized-output guarantee in Appendix~\ref{app:common}.
For an admissible integer $T=R\tau$, counting local gradient pairs, auxiliary gradient pairs and initial gradient evaluations gives
\begin{align*}
2T+2(R-1)\tau+1&\le4T+1
=\mathcal O\!\left(\frac1{K\varepsilon^3}\right),\\
R=\frac T\tau&=\mathcal O(\varepsilon^{-2}).
\end{align*}
For both NS algorithms, momentum communication per event remains $\mathcal O((m+n)(\hat r_1+\hat r_2))$ per worker, and model communication remains $\mathcal O(mn)$.
\endgroup

\section{Experimental Supplement}\label{app:exp_supp}
This appendix provides experimental settings, supplementary results, and rank sensitivity analyses.

\subsection{Experimental Setup}\label{app:setup}
Table~\ref{tab:setup_summary} summarizes the settings for the main experiments.
\begin{table}[!htbp]
\centering
\caption{Experimental settings.}\label{tab:setup_summary}
\begin{tabularx}{\linewidth}{@{}lXXX@{}}
\toprule
Setting & ViT & ResNet-18 & NanoGPT \\
\midrule
Dataset & CIFAR-10 & CIFAR-10 & Shakespeare \\
Architecture & 12 blocks, width 192, 3 heads, patch size 4 & ResNet-18 with GroupNorm & 4 layers, width 256, 8 heads \\
Clients & 16 & 8 & 12 \\
Communication rounds & 200 & 200 & 100 \\
Local steps & 16 & 32 & 16 \\
Batch size & 64 & 64 & 8 \\
Partition & Dirichlet ($\alpha=0.5$) & IID and Dirichlet ($\alpha=0.5$) & Dirichlet ($\alpha=0.2$) \\
Main-run seed & 42, 62 & 42, 62 & 42, 62 \\
\bottomrule
\end{tabularx}
\end{table}
We report test accuracy for CIFAR-10 classification and test perplexity for Shakespeare language modeling.
\FloatBarrier
\subsection{Hyperparameters}\label{app:implementation}
Table~\ref{tab:hp-lr} lists the learning rates for the nine methods compared across all three tasks. Table~\ref{tab:hp-cgluon} reports the settings for Compressed Gluon.

FedAvg, FedProx, FedAdam, and SCAFFOLD use local SGD without momentum. For ViT and ResNet-18, we set the FedProx proximal coefficient to $\mu=0.01$ and the FedAdam server learning rate and stabilizer to $0.01$ and $0.001$, respectively.

The three FedMuon variants use a momentum coefficient of $0.9$. For FedLiMuon and FedLiMuon$^+$, we use $\beta_0=0.95$, cosine learning-rate annealing, and RSVD oversampling with $s=5$. All five Muon-based methods use five Newton--Schulz iterations per update.
\begin{table}[!htbp]
\centering
\begin{minipage}[t]{0.485\linewidth}
\setlength{\tabcolsep}{3pt}
\centering
\caption{Learning rates across the three tasks.}\label{tab:hp-lr}
\begin{tabularx}{\linewidth}{@{}Xccc@{}}
\toprule
Method & ViT & ResNet-18 & NanoGPT \\
\midrule
FedAvg & 0.1 & 0.1 & 0.15 \\
FedProx & 0.03 & 0.03 & 0.15 \\
FedAdam & 0.1 & 0.1 & 0.15 \\
SCAFFOLD & 0.1 & 0.1 & 0.05 \\
\midrule
FedMuon (Zhang) & 0.02 & 0.03 & 0.02 \\
FedMuon (Liu) & 0.02 & 0.03 & 0.02 \\
FedMuon (Takezawa) & 0.02 & 0.03 & 0.02 \\
\midrule
FedLiMuon & 0.02 & 0.03 & 0.02 \\
FedLiMuon$^+$ & 0.02 & 0.03 & 0.02 \\
\bottomrule
\end{tabularx}
\end{minipage}\hfill
\begin{minipage}[t]{0.485\linewidth}
\setlength{\tabcolsep}{3pt}
\centering
\caption{Hyperparameters for Compressed Gluon.}\label{tab:hp-cgluon}
\begin{tabularx}{\linewidth}{@{}Xccc@{}}
\toprule
Setting & ViT & ResNet-18 & NanoGPT \\
\midrule
Compressor & \multicolumn{3}{c@{}}{TopK with EF} \\
Retained fraction & 11.26\% & 5\% & 10\% \\
Refresh probability $q$ & 0.05 & 0.7 & 0.2 \\
Learning rate & 0.02 & 0.01 & 0.003 \\
Momentum $\beta$ & 0.9 & 0.9 & 0.9 \\
NS steps & 5 & 5 & 5 \\
Communication rounds & 1640 & 1200 & 400 \\

\bottomrule
\end{tabularx}
\end{minipage}
\end{table}

Compressed Gluon uses TopK with error feedback~\citep{qian2026communication}. 
At each step, it transmits a full gradient with probability $q$ or a compressed gradient difference otherwise. 

\FloatBarrier
\subsection{Supplementary Training Curves}\label{app:full_results}\label{app:training_curves}
\subsubsection{ViT}
\begin{figure}[!htbp]
\centering
\includegraphics[width=\linewidth]{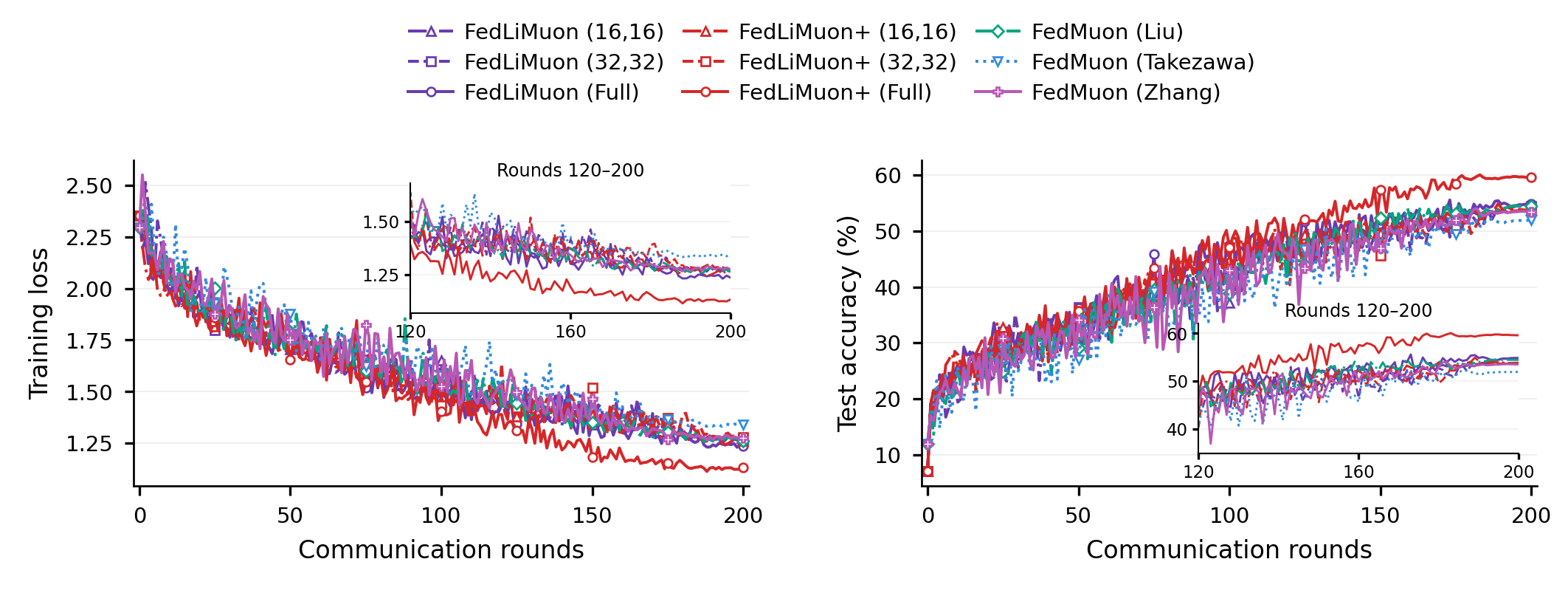}
\caption{Training loss and test accuracy on ViT. }
\label{fig:vit_complete}
\end{figure}
\FloatBarrier
\subsubsection{ResNet-18}
Figure~\ref{fig:resnet_main_communication} compares test accuracy at the cumulative communication budget of FedAvg under IID and Dirichlet partitions. Figure~\ref{fig:cifar10} reports training loss and test accuracy over communication rounds.\par
\begin{figure*}[!t]
\centering
\includegraphics[width=.96\linewidth]{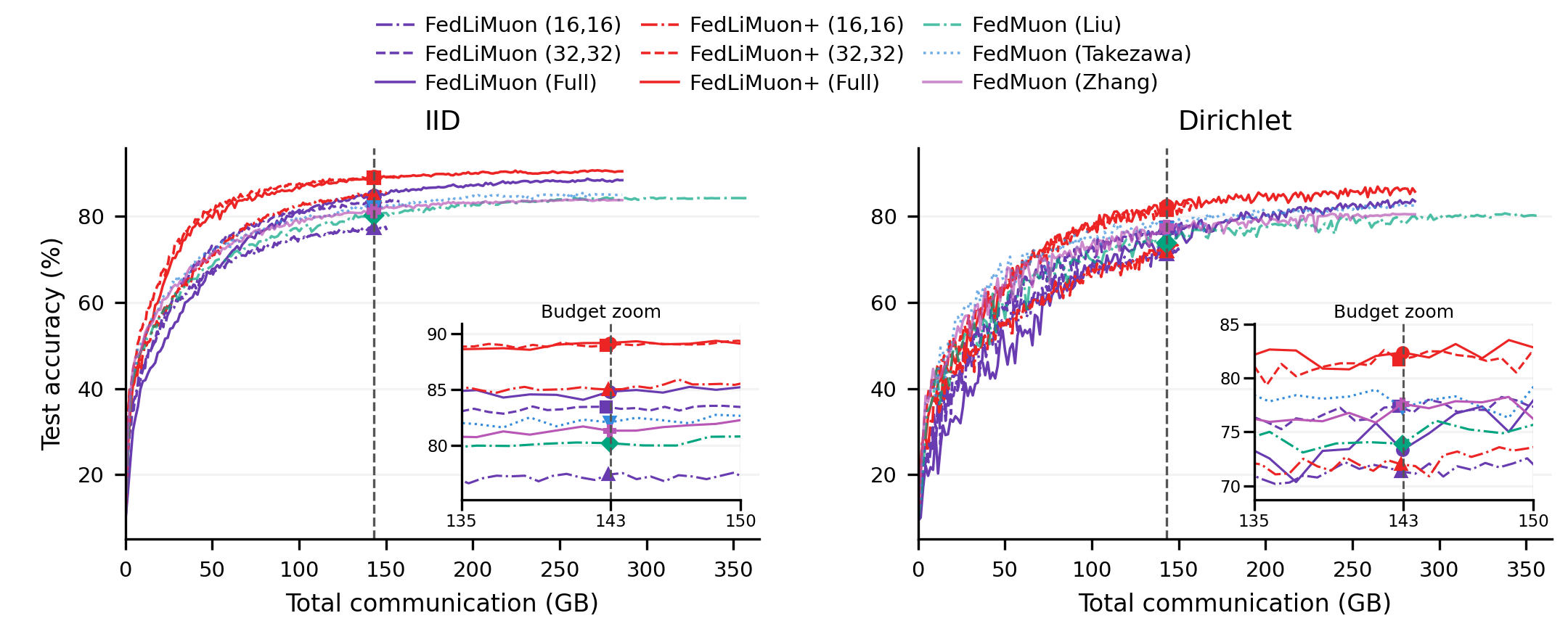}
\caption{Communication efficiency on ResNet-18.}
\label{fig:resnet_main_communication}
\par\smallskip
\includegraphics[width=.94\linewidth,trim=0 520bp 0 0,clip]{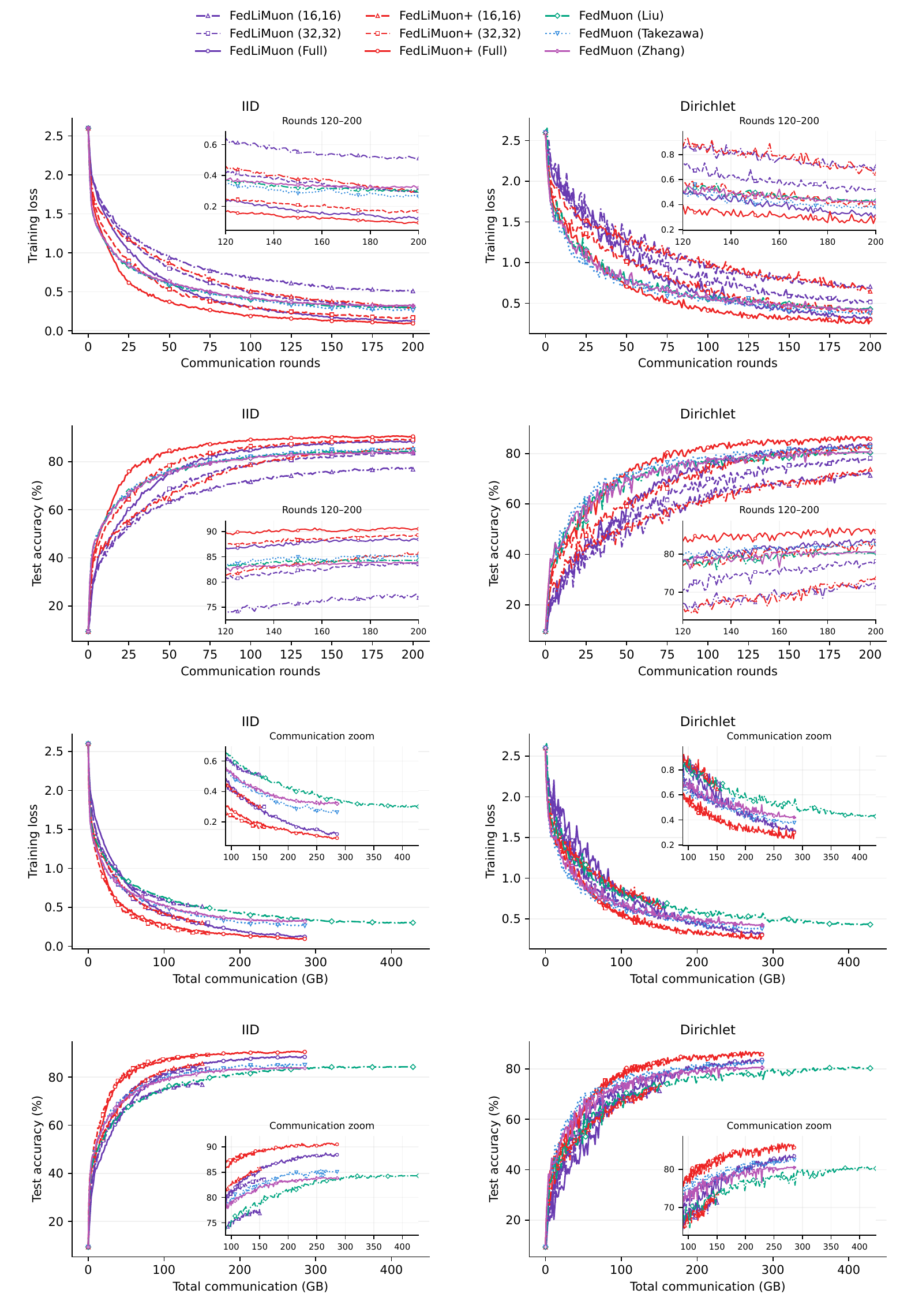}
\caption{Training loss and test accuracy over communication rounds on ResNet-18.}
\label{fig:cifar10}
\label{fig:resnet_communication}
\end{figure*}

\FloatBarrier
\subsubsection{NanoGPT}
\begin{figure}[!htbp]
\centering
\includegraphics[width=0.48\linewidth]{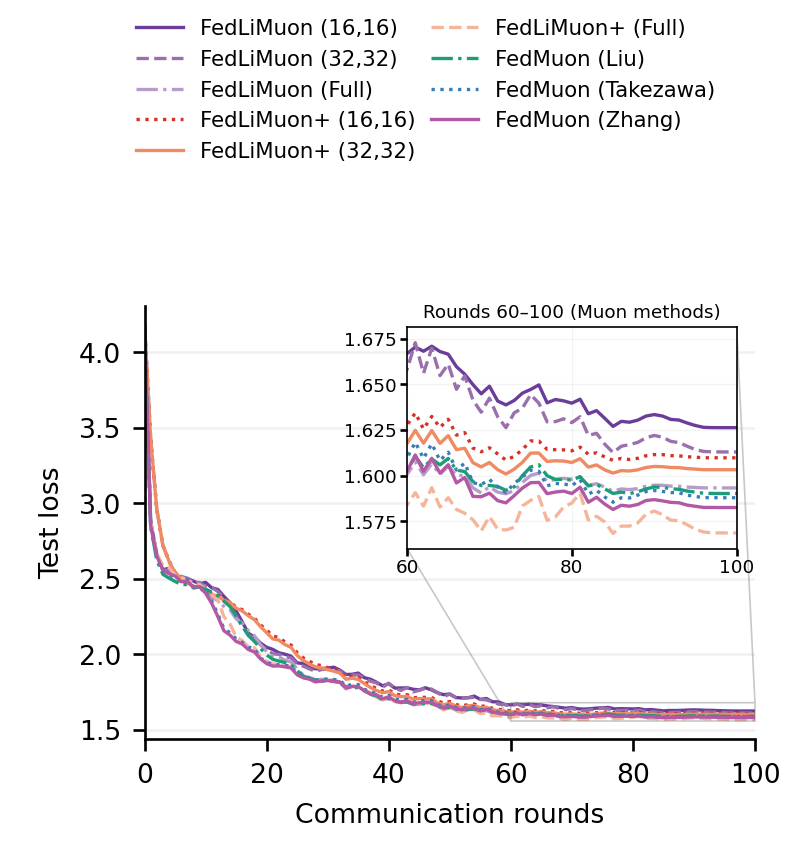}
\hfill
\includegraphics[width=0.48\linewidth]{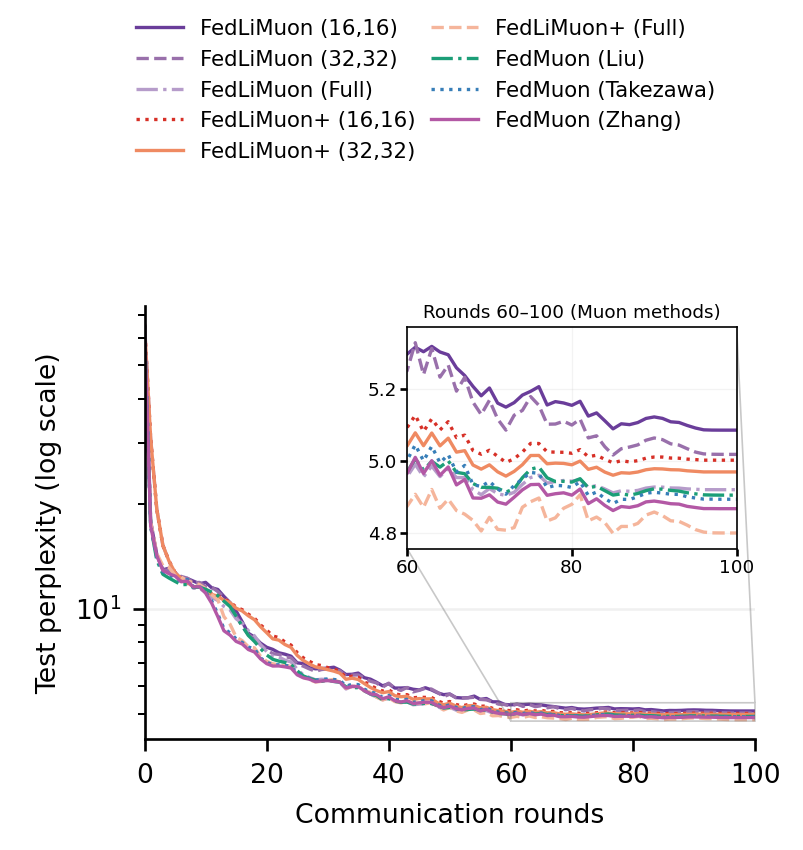}
\caption{Performance comparison on NanoGPT.}
\label{fig:nanogpt}
\end{figure}
Figure~\ref{fig:nanogpt_comm_new} shows test loss and perplexity against cumulative communication.
\begin{figure}[!htbp]
\centering
\includegraphics[width=0.48\linewidth]{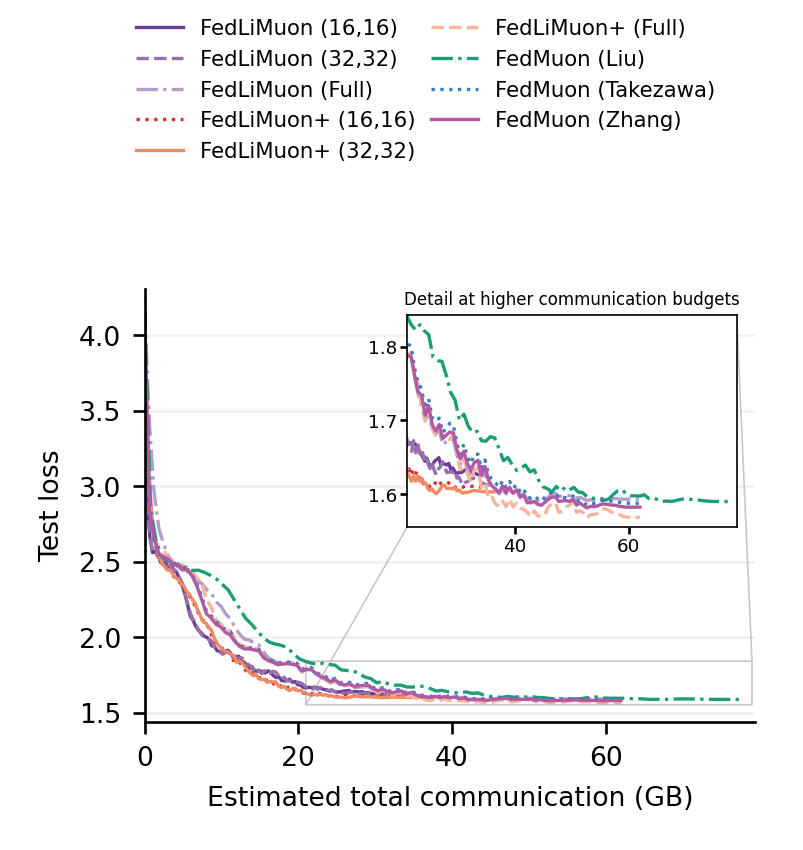}
\hfill
\includegraphics[width=0.48\linewidth]{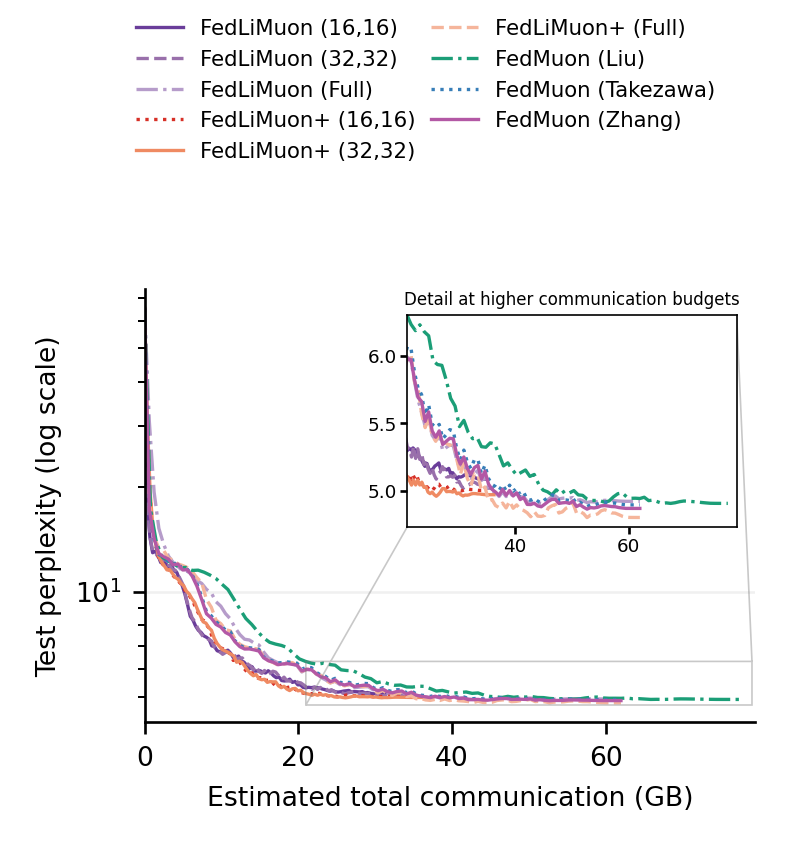}
\caption{Communication efficiency on NanoGPT. }
\label{fig:nanogpt_comm_new}
\end{figure}

\FloatBarrier
\subsection{Full Dual-Rank Analysis}\label{app:rr_curves}
We vary the global and local momentum ranks $\hat r_1$ and $\hat r_2$ over $\{\mathrm{Full},32,16,8\}$.
\subsubsection{ViT}

The shared communication column reports per-client upload and download per round, excluding initialization. 
Figures~\ref{fig:vit_rank_loss} and~\ref{fig:vit_rank} show the training curves.

\begin{figure}[!htbp]
\centering
\begin{minipage}[t]{0.48\linewidth}
\centering
\includegraphics[width=\linewidth]{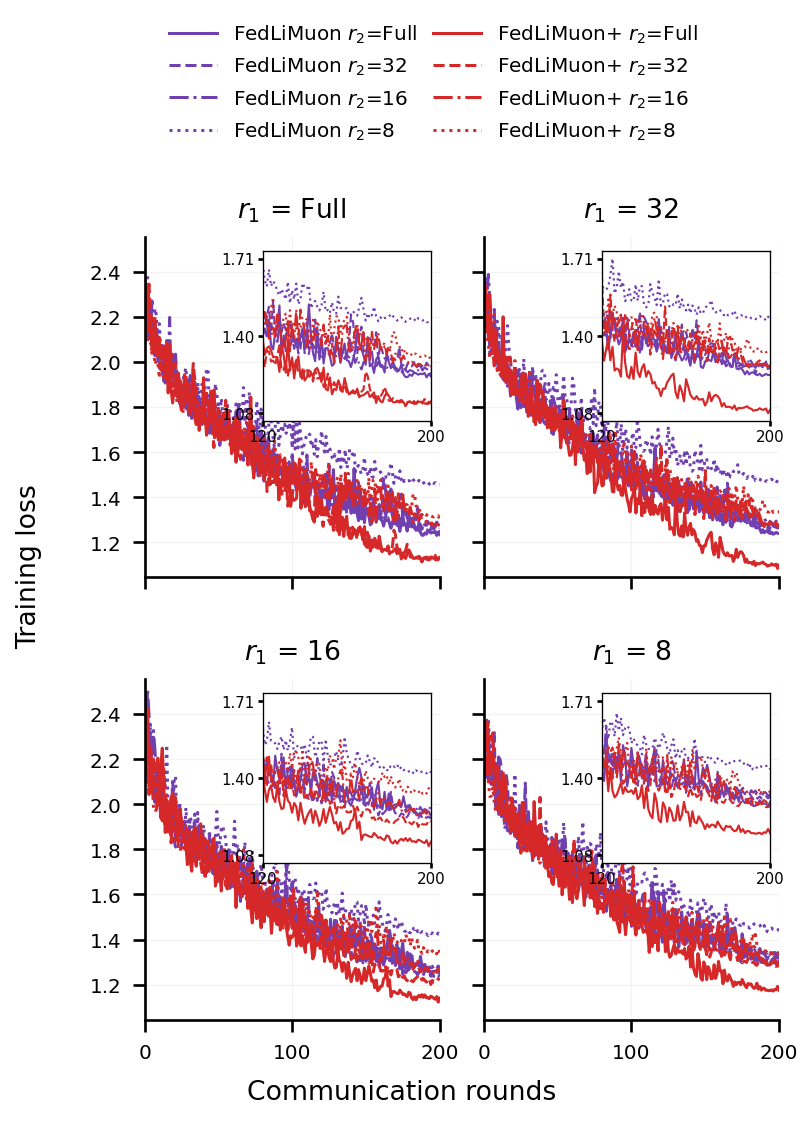}
\caption{Training loss under different ranks on ViT.}
\label{fig:vit_rank_loss}
\end{minipage}\hfill
\begin{minipage}[t]{0.48\linewidth}
\centering
\includegraphics[width=\linewidth]{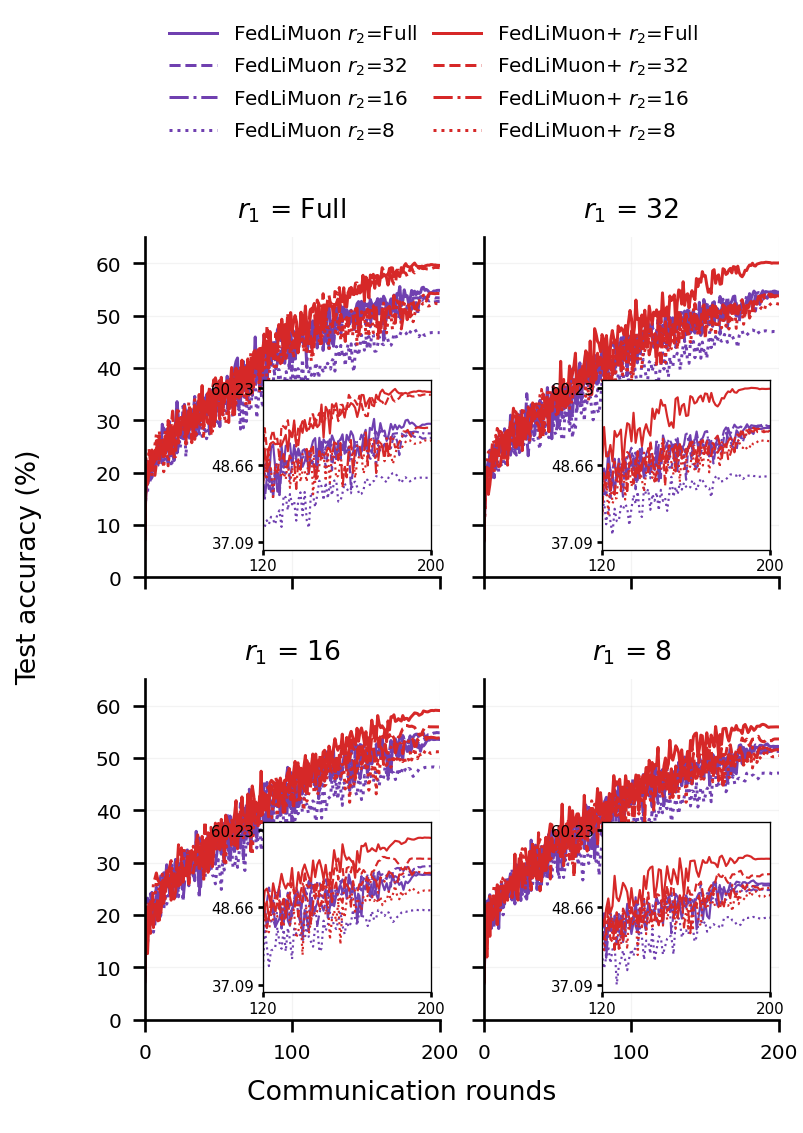}
\caption{Test accuracy under different ranks on ViT.}
\label{fig:vit_rank}
\end{minipage}
\end{figure}
\FloatBarrier
\subsubsection{NanoGPT}
\begin{figure}[!htbp]
\centering
\begin{minipage}[t]{0.48\linewidth}
\vspace{0pt}
\centering
\includegraphics[width=\linewidth]{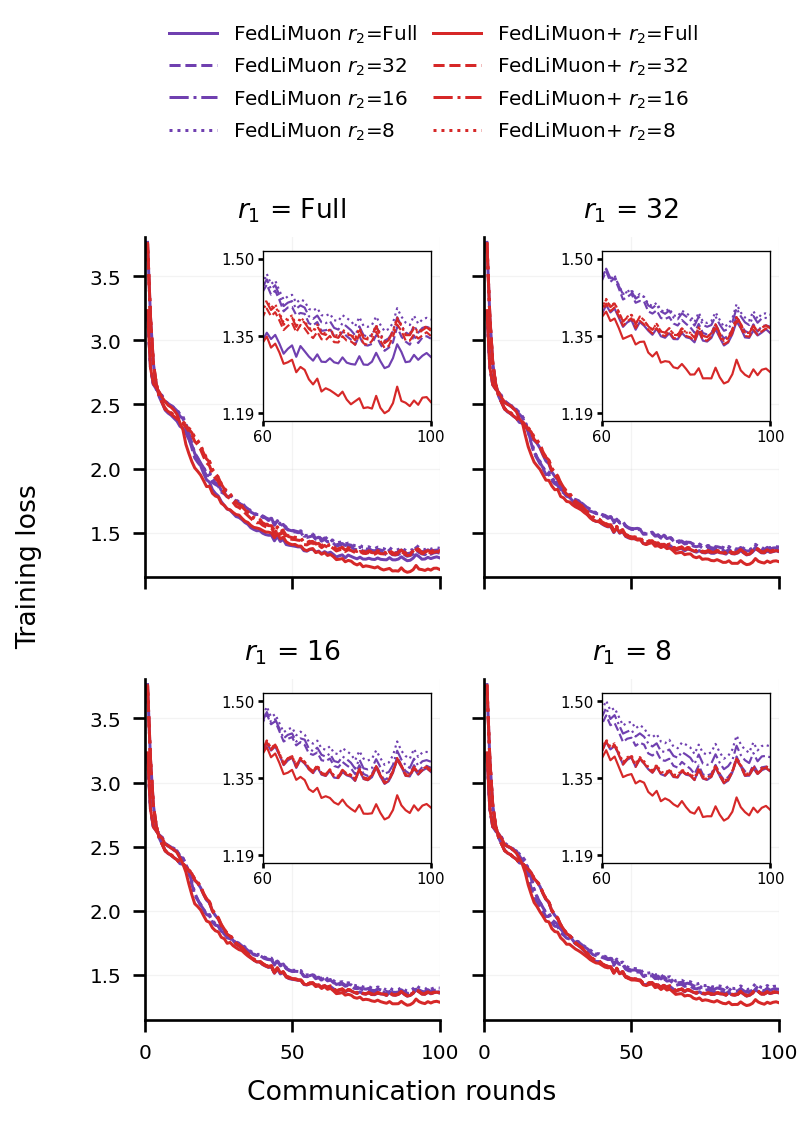}
\caption{Training loss under different ranks on NanoGPT.}
\label{fig:nanogpt_rank}
\end{minipage}
\hfill
\begin{minipage}[t]{0.48\linewidth}
\vspace{0pt}
\centering
\includegraphics[width=\linewidth]{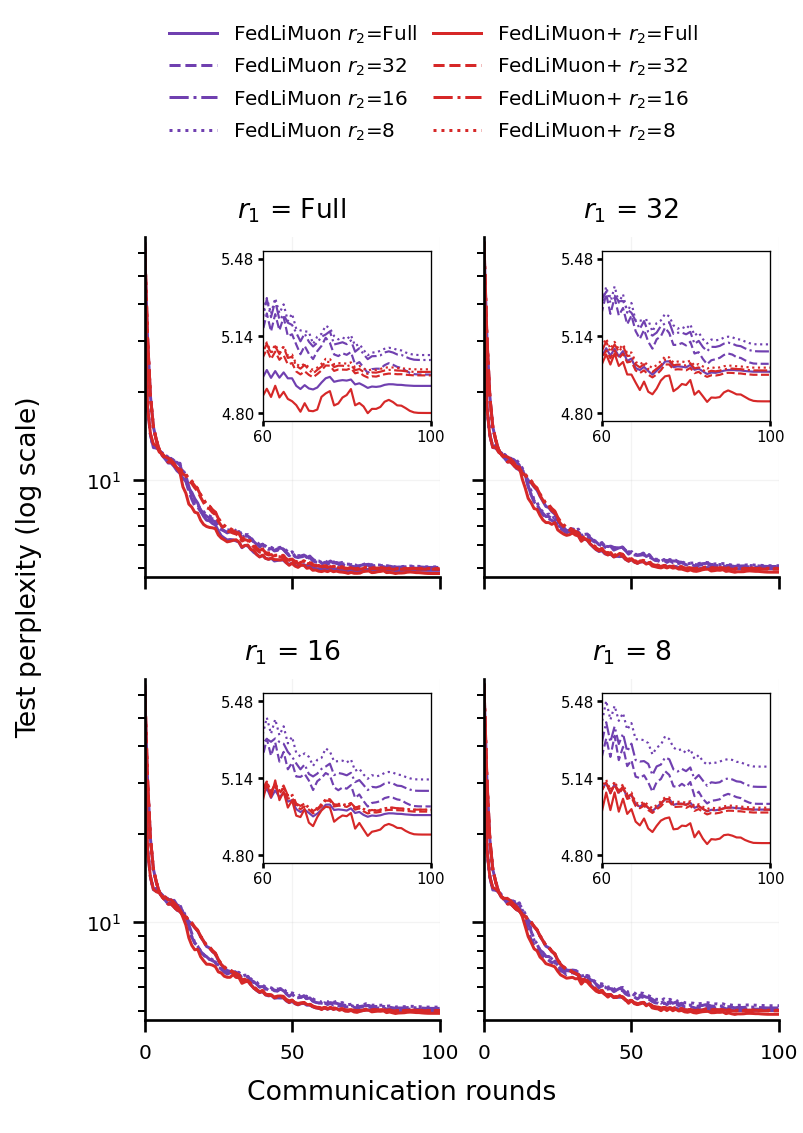}
\caption{Test perplexity under different ranks on NanoGPT.}
\label{fig:nanogpt_rank_ppl}
\end{minipage}
\end{figure}
\FloatBarrier

\fi
\end{document}